\documentclass[sigconf]{aamas}

\usepackage{balance}

\usepackage{mathtools}
\usepackage{mathrsfs}
\usepackage{bm}
\usepackage{amsthm}

\usepackage{multirow}
\usepackage{tabularx}
\usepackage{array}
\usepackage{ragged2e}
\usepackage{threeparttable}
\usepackage{siunitx}
\usepackage{subcaption}

\usepackage{algorithm}
\usepackage{algpseudocode}

\usepackage{tikz}
\usetikzlibrary{positioning,arrows.meta,fit,backgrounds,calc,shapes.geometric}
\usepackage{pgfplots}
\pgfplotsset{compat=1.18}

\definecolor{gridcol}{RGB}{196,78,82}
\definecolor{propcol}{RGB}{46,110,160}
\definecolor{headcol}{RGB}{70,150,110}
\definecolor{inkcol}{RGB}{50,50,55}

\AtEndPreamble{
  \theoremstyle{acmplain}
  
  \newtheorem{assumption}{Assumption}
  \theoremstyle{acmdefinition}
  \newtheorem{remark}{Remark}
}

\makeatletter
\gdef\@copyrightpermission{
  \begin{minipage}{0.2\columnwidth}
   \href{https://creativecommons.org/licenses/by/4.0/}{\includegraphics[width=0.90\textwidth]{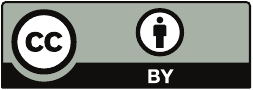}}
  \end{minipage}\hfill
  \begin{minipage}{0.8\columnwidth}
   \href{https://creativecommons.org/licenses/by/4.0/}{This work is licensed under a Creative Commons Attribution International 4.0 License.}
  \end{minipage}
  \vspace{5pt}
}
\makeatother

\setcopyright{ifaamas}
\acmConference[AAMAS 2027]{Proc.\@ of the 26th International Conference
on Autonomous Agents and Multiagent Systems (AAMAS 2027)}{3--7 May 2027}{Hanoi, Vietnam}{M.~Baldoni, F.~Fang, W.~Yeoh, N.~Yorke-Smith (eds.)}
\copyrightyear{2027}
\acmYear{2027}
\acmDOI{}
\acmISBN{}

\acmSubmissionID{1740}

\submissionType{Research Paper Track}

\title{Whole-Body Safety in Multiagent Manipulation via Reciprocal Barrier Allocation and Graph Neural Networks}

\author{Phuc Truong Hung Nguyen}
\authornote{Both authors contributed equally to this research and are co-first authors.}
\affiliation{
  \institution{Vietnamese-German University}
  \country{Vietnam}}
\email{102240004@student.vgu.edu.vn}

\author{Minh Duc Pham}
\authornotemark[1]
\affiliation{
  \institution{HCM University of Technology}
  \country{Vietnam}}
\email{duc.pham0609@hcmut.edu.vn}

\author{Phuc Truong Loc Nguyen}
\authornote{Corresponding author.}
\affiliation{
  \institution{FAU Erlangen-Nürnberg}
  \country{Germany}}
\email{loc.pt.nguyen@fau.de}

\author{Truong Thanh Hung Nguyen}
\affiliation{
  \institution{University of New Brunswick}
  \country{Canada}}
\email{hung.ntt@unb.ca}

\author{Hoang-Loc Cao}
\affiliation{
  \institution{University of New Brunswick}
  \country{Canada}}
\email{chloc22@clc.fitus.edu.vn}

\author{Khang Vo Thanh Nguyen}
\affiliation{
  \institution{FPT Software}
  \country{Vietnam}}
\email{khangnvt1@fpt.com}

\author{Truong Thinh Nguyen}
\affiliation{
  \institution{University of Science and Technology of Hanoi}
  \country{Vietnam}}
\email{thinhnt2410944@usth.edu.vn}

\author{Long Tran-Thanh}
\affiliation{
  \institution{University of Warwick}
  \country{United Kingdom}}
\email{long.tran-thanh@warwick.ac.uk}

\author{Hung Cao}
\affiliation{
  \institution{University of New Brunswick}
  \country{Canada}}
\email{hung.cao@unb.ca}

\begin{abstract}
Multiple robotic manipulators, each treated as an agent, operating in a confined and non-convex workspace typically face the following coupled safety problem: Maintaining separation depends on how neighboring agents move, while whole-body containment depends on the full geometry of each arm. Centralized coordination can handle these interactions but requires global information and shared computation, whereas our method avoids a central arbiter and online negotiation. In particular, we propose a distributed safety framework that uses reciprocal barrier allocation to assign complementary shares of each pairwise separation constraint to participating agents. Each agent enforces its share using locally available relative kinematics, while a physics-structured relational Graph Neural Network (GNN) captures interagent dynamics and provides a disturbance prior for robust safety filtering. We further introduce a differentiable whole-body containment metric that characterizes articulated-link geometry without requiring conservative bounds or computationally expensive distance-field queries over sampled workspace points. We use an online leakage-regularized correction and momentum observer to bound the remaining estimation error, which is incorporated into a high-order Control Barrier Function (CBF) quadratic program to enforce both inter-agent separation and whole-body containment. We prove forward invariance of the containment and pairwise separation sets under bilateral compliance and establish boundedness of the online estimator. Experiments with up to four manipulators demonstrate collision-free and contained operation across multiple disturbance conditions, including a cyclic hand-off scenario or when there is a non-complying agent.
\end{abstract}

\keywords{Multiagent coordination; whole-body containment; control barrier functions; graph neural networks}
\ccsdesc[500]{Computing methodologies~Multi-agent systems}
\ccsdesc[300]{Computer systems organization~Robotic control}

\newcommand{\BibTeX}{\rm B\kern-.05em{\sc i\kern-.025em b}\kern-.08em\TeX}

\begin{document}

\maketitle
\section{Introduction}

Industrial and laboratory workcells increasingly rely on multiple serial robotic manipulators to exchange parts, cross shared openings, and operate around the same equipment. Working in such close quarters improves flexibility, but it also makes safety a shared control problem. When two arms approach one another, the safe motion of either arm depends on how the other responds. Treating neighboring arms as stationary obstacles gives each controller a simple local problem, but ignores this response and often sacrifices useful clearance. A central coordinator can account for the coupling, yet its complexity grows with the fleet size and requires reliable communication within every control cycle \cite{ref_39}. The main challenge is therefore to distribute responsibility for each pairwise separation constraint \cite{ref_36,ref_37} while allowing every arm to act from locally available information without sacrificing clearance or formal safety guarantees. Control barrier functions (CBFs) offer a natural basis for this coordination by expressing safety as a pointwise constraint on the control input \cite{ref_11,ref_12,bu}. High-order CBFs extend this to relative-degree-two distance constraints \cite{ref_6,ref_12,ref_13} and have been used in manipulator control \cite{ref_1,ref_3,ref_4,ref_5,ref_19}, human-robot collaboration \cite{ref_2,ref_8,ref_10,ref_20}, and time-varying output constraints \cite{ref_6}.

A pairwise barrier condition, however, does not specify how the required correction should be divided between two independent controllers. Its guarantee also depends on an accurate description of the protected geometry and a valid bound on model error. We address both issues with a reciprocal allocation embedded in a three-layer framework (Fig.~\ref{fig:framework}). Each arm-controller pair is treated as an agent, with its torque as its action. For every interacting pair, two fixed shares summing to one divide the shared barrier condition. Each agent enforces its share using its own state and locally observed relative kinematics. This requires no online negotiation, shared decision variable, or central arbiter. The safety filter also exchanges no adaptation parameters or timing signals, although our experiments use time-indexed plans and synchronized sampling. A knowledge layer first learns and freezes a relational representation of the fleet. An inference layer uses this representation to estimate local disturbances and bound the remaining error. Finally, a decision layer incorporates both quantities into a high-order CBF quadratic program (QP) that enforces inter-agent separation and whole-body containment without primitive geometric approximations. Our contributions are as follows.

\textbf{(1) Reciprocal allocation of a coupled separation constraint.} We split each pairwise barrier condition into complementary local constraints evaluated from relative state observations. When both agents enforce their assigned shares, their actions jointly satisfy the original condition, and we prove that the separation set is forward invariant (Thm.~\ref{thm:reciprocal}). One agent can assume the full safety burden when its neighbor does not participate, but it must tighten its own constraint, which can be infeasible at small clearances (Rem.~\ref{rem:noncooperative}).

\textbf{(2) A physics-structured relational Graph Neural Network (GNN).} Forward and backward passes over each articulated tree mirror the recursions of the Recursive Newton-Euler Algorithm (RNEA), while edge-conditioned message passing captures interactions over the time-varying proximity graph. Since parameters are shared and aggregation is permutation invariant, the learned footprint does not grow with fleet size or link count, unlike per-agent radial basis function neural networks (RBFNN) \cite{ref_22,ref_23,ref_25,ref_26} and non-parametric priors \cite{ref_32}.

\textbf{(3) A bounded relational disturbance observer.} We combine a leakage-regularized adaptation law over the frozen relational basis with a passivity-based generalized momentum observer. The resulting estimator keeps its parameters uniformly ultimately bounded (Prop.~\ref{prop:uub}) and drives the estimation error exponentially toward a compact forward-invariant set. The bound on this set then enters the robust barrier condition directly (Lem.~\ref{lem:estimator}).

\textbf{(4) Differentiable whole-body safety metrics.} We combine plane-straddle and in-face tests into a smooth containment metric for a non-convex polyhedral workspace. Positivity of this metric certifies whole-body containment (Prop.~\ref{prop:containment}). We derive an inter-agent separation metric at the closest witness pair and differentiate it using Danskin's theorem. These metrics avoid primitive approximations in \cite{ref_1,ref_18,ref_19,ref_20} and sampled distance fields in \cite{ref_3,ref_5}.

We provide proofs for selected results in the paper and defer the others, together with additional numerical evaluations, to Appendices A-G.

\vspace{-0.5em}
\section{Related Work}
\label{Related_work}

\paragraph{Sharing responsibility for safety constraints} Collision avoidance is inherently multiagent when safety depends on how two agents move together. Reciprocal velocity obstacles introduced coordination without communication \cite{ref_36}. Each agent takes one share of the required change and assumes that its neighbor takes the rest. The generalized formulation allows any complementary split, $\nu_{ab}+\nu_{ba}=1$, while retaining collision-free and oscillation-free guarantees. Optimal reciprocal collision avoidance \cite{ref_37} uses an equal split and reduces the resulting intersection of half-planes to a low-dimensional linear program. Barrier-certificate methods extend this idea to forward invariance, ensuring that agents starting safe remain safe. Swarm certificates distribute braking responsibility by neighbor cooperativeness \cite{ref_38}, while others use actuation limits to allocate pairwise constraint rows independently of fleet size \cite{ref_39}. Normalized and variational equilibria instead fix ratios of agents' Lagrange multipliers to characterize their relative constraint responsibility \cite{ref_40,ref_41}. Our method instead assigns fixed shares of the recovery term on the constraint's right-hand side. This allocation is an equilibrium only when the neighbor's share is tight wherever the agent's own share binds (Appendix~G). Existing approaches divide known corrections among agents with exact dynamics. Our setting divides a constraint with an estimated robustness margin for articulated manipulators, not point or spherical models.
\vspace{-0.3em}
\paragraph{Geometry and uncertainty in whole-body safety} A barrier certificate requires both a faithful geometry model and a bound on unmodeled dynamics. End-effector barriers protect the tip but leave the other links exposed \cite{ref_6,ref_7}. Whole-body methods enclose links in volumetric primitives \cite{ref_1,ref_18,ref_19,ref_20}. However, a sphere around a slender link can waste the clearance needed in narrow passages. Planning with inflated obstacles has a similar limitation and usually offers no formal guarantee \cite{ref_9,ref_10,ref_15,ref_16,ref_17}. Sampled distance fields follow the true shape more closely \cite{ref_3,ref_5}, but require a perception system to answer dense distance queries at control rate and provide no analytic gradient. Even exact geometry does not remove uncertainty in the dynamics. Previous works have modeled the residual with Gaussian processes over the dynamics \cite{ref_7,ref_14} or a scalar barrier residual \cite{ref_35}, neural approximators \cite{ref_2,ref_24,ref_33}, and learned or online-validated gains \cite{ref_21,ref_34}. In multirobot systems, Gaussian processes fitted to each robot's own state have also tightened decentralized barriers \cite{GPCCA}. These approaches do not explicitly represent inter-agent coupling as a relational quantity. Here, the coupling weakens with separation and reaches each manipulator as a joint-space disturbance, so an agent cannot reconstruct it from its state alone. The benchmark disturbance in Sec.~\ref{sec:experiments} follows this structure. The closest approach to ours, \cite{ref_32}, models correlations between agents with an offline kernel. However, it relaxes its confidence ellipsoid to a bounding box, and its query cost grows quadratically with the training set. Our prior is also learned offline, but is frozen and evaluated at a cost independent of training-set size.
\vspace{-0.3em}
\paragraph{Learning relational dynamics} RBFNN with Lyapunov-derived adaptation laws have been paired with nonlinear disturbance observers \cite{ref_22,ref_25}, momentum observers that avoid acceleration measurements \cite{ref_23}, and cooperative learning based on consensus averaging \cite{ref_26}. Despite different observers, all share one limitation, hand-placed kernel grids grow with input dimension, and each agent stores a private copy. The cooperative method of \cite{ref_26} averages parameters across agents and freezes what it learns online. Yet shared parameters do not reveal how another agent's state changes the local disturbance, so the knowledge is not relational. Graph networks can represent such interactions \cite{ref_27,ref_28,ref_29,ref_30,ref_31}. The method of \cite{ref_30} adapts its graph weights online and never freezes them, so its learned footprint scales with the number of agents. It also has no safety layer. Reference \cite{ref_31} learns the safety certificate itself, which the authors note is difficult to verify formally. Our architecture separates relational representation from safety enforcement. The graph is learned offline, frozen, and shared, giving a parameter count independent of fleet size and link count. Online adaptation is limited to the disturbance estimate, while the geometric metrics and barrier conditions remain analytic. The invariance result in Sec.~\ref{sec:cbf_qp_filter} therefore depends on the estimation-error bound, not on network accuracy. Learning improves performance, but the safety argument does not rely on the network being exact.

\vspace{-0.6em}

\section{Agent Model and Nominal Controller}
\label{sec:model}

We consider the fleet $\mathcal{V}_A=\{1,\dots,M\}$, where each agent $a$ is an $n_a$-degree-of-freedom (DOF) serial manipulator with $N_a$ links and generalized coordinates $\mathbf{q}_a\in\mathbb{R}^{n_a}$. Its dynamics are
\vspace{-0.5em}
\begin{equation}
    \mathbf{M}_a(\mathbf{q}_a)\ddot{\mathbf{q}}_a
    + \mathbf{H}_{\mathrm{nom},a}(\mathbf{q}_a,\dot{\mathbf{q}}_a)
    = \mathbf{u}_a + \mathbf{d}_a .
    \label{eq:plant}
\end{equation}
Here, $\mathbf{M}_a\succ0$ is the symmetric inertia matrix, and $\mathbf{H}_{\mathrm{nom},a}=\mathbf{C}_a\dot{\mathbf{q}}_a+\mathbf{G}_a+\mathbf{K}_{v,a}\dot{\mathbf{q}}_a$ collects the nominal Coriolis, gravitational, and viscous terms. The disturbance $\mathbf{d}_a$ accounts for external forces, unmodelled dynamics, and coupling induced by other agents. We write its pairwise structure as
\vspace{-0.5em}
\begin{equation}
    \mathbf{d}_a
    = \mathbf{d}_{\mathrm{ego},a}(\mathbf{q}_a,\dot{\mathbf{q}}_a)
    + \sum_{b\neq a}\mathbf{d}_{\mathrm{cpl}}(\mathbf{x}_{ba})
    + \bm{\epsilon}_a ,
    \label{eq:dist_structure}
\end{equation}
with $\mathbf{x}_{ba}$ contains the relative end-effector position and velocity of agents $a$ and $b$, while $\bm{\epsilon}_a$ denotes unstructured process noise. This decomposition separates local disturbances from interagent coupling. Only the ego term is a function of local state. An estimator seeing only this state cannot recover the coupling term. This limitation motivates the relational architecture introduced next. Nominal model terms are known before deployment. The disturbance and its quantitative bound must therefore be estimated online, although $\mathbf{d}_a$ is assumed to be bounded. By construction, $\mathbf{C}_a$ uses the Christoffel symbols of $\mathbf{M}_a$, making $\dot{\mathbf{M}}_a-2\mathbf{C}_a$ skew symmetric. The torque satisfies $\mathbf{u}_{a,\min}\le\mathbf{u}_a\le\mathbf{u}_{a,\max}$. Each agent tracks a time-varying reference $\mathbf{q}_{d,a}(t)$ toward a goal configuration (Appendix~D). Agent $a$ combines inverse dynamics with proportional-derivative (PD) feedback on error $\tilde{\mathbf{q}}_a=\mathbf{q}_a-\mathbf{q}_{d,a}$ to yield the nominal control law
\begin{equation}
    \mathbf{u}_{\mathrm{nom},a}
    = \mathbf{M}_a\big(
        \ddot{\mathbf{q}}_{d,a}
        - \mathbf{K}_p\tilde{\mathbf{q}}_a
        - \mathbf{K}_d\dot{\tilde{\mathbf{q}}}_a
      \big)
      + \mathbf{H}_{\mathrm{nom},a}
      - \hat{\mathbf{d}}_a .
    \label{eq:u_nom}
\end{equation}
Here, $\hat{\mathbf{d}}_a$ is the disturbance estimate, the gains $\mathbf{K}_p,\mathbf{K}_d\succ0$ are diagonal, constant, and shared across agents. An exact estimate yields the exponentially stable error dynamics $\ddot{\tilde{\mathbf{q}}}_a+\mathbf{K}_d\dot{\tilde{\mathbf{q}}}_a+\mathbf{K}_p\tilde{\mathbf{q}}_a=\mathbf{0}$. Otherwise, the residual produces the steady-state offset
\vspace{-0.2em}
\begin{equation}
    \mathbf{e}_{ss,a}
    = \big(\mathbf{M}_a\mathbf{K}_p\big)^{-1}
      \big(\mathbf{d}_a-\hat{\mathbf{d}}_a\big),
    \label{eq:ess}
\end{equation}
so $\mathbf{M}_a^{-1}$ determines how that residual affects each joint.

\vspace{-0.1cm}
\section{Distributed Relational Disturbance Estimation}
\label{sec:system_architecture}

The disturbance acting on an agent depends partly on its neighbors' movement. Yet the agent does not observe its neighbors' explicit torques or dynamic models, so local state alone cannot recover this coupling. A central estimator would need every agent's state, torque and model at one node within each control cycle. Hence, we split the estimator in two parts. A hierarchical graph provides a relational prior learned offline, then frozen. A momentum-observer residual drives an online correction that is linear in its parameters and uses both ego-state features and locally observed interactions.
\vspace{-0.3em}
\subsection{Hierarchical Graph and Information Structure}
\label{sec:graph_topology}

Let $\mathcal{N}_a(t)$ contain the agents within the sensing radius of agent $a$. These proximity relations define the time-varying graph $\mathcal{G}_A(t)=(\mathcal{V}_A,\mathcal{E}_A(t))$, where $(b,a)\in\mathcal{E}_A(t)$ exactly when $b\in\mathcal{N}_a(t)$. Directed edges let each ordered pair carry a fixed reciprocal share. Mutual distance decides membership, and $h_{ab,ij}^{\mathrm{inter}}$ from Sec.~\ref{sec:safety_metrics} decides row activation. Both are symmetric in $(a,b)$, so $b\in\mathcal{N}_a(t)\Leftrightarrow a\in\mathcal{N}_b(t)$.

Agent $a$ observes neighbor $b$ through the relative end-effector displacement $\mathbf{p}_{ba}\triangleq\mathbf{p}_{\mathrm{ee},b}-\mathbf{p}_{\mathrm{ee},a}$ and velocity $\mathbf{v}_{ba}\triangleq\mathbf{J}_{\mathrm{ee},b}\dot{\mathbf{q}}_b-\mathbf{J}_{\mathrm{ee},a}\dot{\mathbf{q}}_a$, where $\mathbf{J}_{\mathrm{ee},\cdot}$ denotes the end-effector Jacobian. The edge descriptor $\mathbf{e}_{ba}(t)\triangleq[\,\mathbf{p}_{ba}^{\top},\mathbf{v}_{ba}^{\top},\lVert\mathbf{p}_{ba}\rVert_2\,]^{\top}\in\mathbb{R}^7$ collects them and includes an $SE(3)$-invariant distance. Agents exchange no gradients, parameters or adaptive states $\bm{\Theta}_b$. Evaluating the prior requires only the $16$-dimensional embedding $\mathbf{z}_b$ in \eqref{eq:agent_embedding} at the graph update rate. Neither channel transmits raw joint torques, inertial parameters, or adaptive states. The embedding $\mathbf{z}_b$ is a compressed $16$-dimensional summary of the neighbor's dynamics. The prior is therefore better informed than any basis agent $a$ can construct alone. Both channels feed only the estimator. The safety filter in Sec.~\ref{sec:safety_metrics} uses a separate channel for the poses and velocities of the neighboring links that form the witness pair in \eqref{eq:witness}. Since this pair need not include an end-effector, the third channel carries relative link kinematics. It carries no explicit torque, model parameter, or negotiated variable, except under the literal fallback in Rem.~\ref{rem:noncooperative}.

We model each arm as a directed tree $\mathcal{G}_a^{\mathrm{body}}=(\mathcal{V}_a,\mathcal{E}_{\mathrm{fwd},a},\mathcal{E}_{\mathrm{bwd},a})$ over links $\mathcal{V}_a=\{v_{a,1},\ldots,v_{a,N_a}\}$, with parent map $p(\cdot)$ and child sets $\mathcal{C}_a(\cdot)$. Each link is indexed by its driving joint, which gives $N_a=n_a$. In the experiments, the base-yaw joint drives a zero-length link at the fixed base inside $\mathcal{P}$. Its containment and separation rows are trivial and therefore omitted. Forward edges propagate kinematic information, while backward edges propagate wrench information. These directions mirror the two recursions of the RNEA. Denavit-Hartenberg tuples $\mathbf{a}_{p(i),i}\in\mathbb{R}^3$ encode the link geometry.

\vspace{-0.5em}
\subsection{Physics-Structured Message Passing}
\label{sec:gnn_representation}

The prior mirrors the two recursions of the RNEA within each arm and adds one round of messages between neighboring arms, so an agent's estimate can depend on how its neighbors move. Link node $v_{a,i}$ carries $\mathbf{h}_{a,i}(t)\triangleq[q_{a,i},\dot q_{a,i},u_{\mathrm{safe},a,i}(t-\Delta t)]^{\top}$, where $\mathbf{u}_{\mathrm{safe},a}$ is the torque applied at the previous step (Sec.~\ref{ssec:qp}), so estimation does not depend on the current control. Forward and backward sweeps over $\mathcal{G}_a^{\mathrm{body}}$ and one sweep over $\mathcal{G}_A(t)$ use the MLPs $\mathcal{F}_{\mathrm{fwd}}$, $\mathcal{F}_{\mathrm{bwd}}$ and $\phi_{\mathrm{inter}}$ and the pooling map $\phi_{\mathrm{pool}}$:
\vspace{-0.3em}
\begin{align}
    \mathbf{m}_{\mathrm{fwd},a,i}
    &=\mathcal{F}_{\mathrm{fwd}}\!\left(
        \mathbf{h}_{a,i},
        \mathbf{h}_{a,p(i)},
        \mathbf{m}_{\mathrm{fwd},a,p(i)},
        \mathbf{a}_{p(i),i}
      \right),
      \label{eq:m_fwd}\\
    \mathbf{m}_{\mathrm{bwd},a,i}
    &=\mathcal{F}_{\mathrm{bwd}}\!\left(
        \mathbf{h}_{a,i},
        \mathbf{m}_{\mathrm{fwd},a,i},
        \textstyle\sum_{j\in\mathcal{C}_a(i)}
        \mathbf{m}_{\mathrm{bwd},a,j},
        \mathbf{a}_{p(i),i}
      \right),
      \label{eq:m_bwd}\\
    \bar{\mathbf{m}}_{\mathrm{inter},a}
    &=\textstyle\sum_{b\in\mathcal{N}_a(t)}
      \phi_{\mathrm{inter}}\!\left(
        \mathbf{z}_b,
        \mathbf{z}_a,
        \mathbf{e}_{ba}
      \right),
      \label{eq:inter_agg}\\
    \bm{\xi}_{a,i}
    &=\left[
        \mathbf{h}_{a,i}^{\top},
        \mathbf{m}_{\mathrm{fwd},a,i}^{\top},
        \mathbf{m}_{\mathrm{bwd},a,i}^{\top}
      \right]^{\top},
      \quad
    \mathbf{z}_a
    =\phi_{\mathrm{pool}}\!\left(
        \tfrac{1}{N_a}\textstyle\sum_i\bm{\xi}_{a,i}
      \right).
      \label{eq:agent_embedding}
\end{align}
The forward recursion starts from $\mathbf{m}_{\mathrm{fwd},a,1}=\mathbf{0}$ and the backward recursion from a linear map of the tip node. Mean pooling makes $\mathbf{z}_a$ invariant to link indexing, and sum aggregation makes $\bar{\mathbf{m}}_{\mathrm{inter},a}$ invariant to neighbor order and defined for any neighborhood size. A two-layer regressor maps $\bm{\zeta}_{a,i}\triangleq[\bm{\xi}_{a,i}^{\top},\bar{\mathbf{m}}_{\mathrm{inter},a}^{\top}]^{\top}$ to the frozen prior, $\mathbf{f}_{a,i}=\operatorname{ReLU}(\mathbf{W}_{\mathrm{reg}}^{(1)}\bm{\zeta}_{a,i}+\mathbf{b}_{\mathrm{reg}}^{(1)})$ and $\hat d_{\mathrm{static},a,i}=\mathbf{W}_{\mathrm{reg}}^{(2)}\mathbf{f}_{a,i}+b_{\mathrm{reg}}^{(2)}$. All agents share one set of weights, so the parameter count does not depend on fleet size or link count, and each agent's cost per cycle is $\mathcal{O}(N_a+|\mathcal{N}_a|)$.

\vspace{-0.3cm}
\subsection{Online Correction and Momentum Observer}
\label{sec:phase2_gnn_ado_ma}

The frozen prior cannot follow disturbances that change after training. Two online parts therefore refine it: a correction that adapts a linear model over fixed features, and a momentum observer whose residual drives that adaptation,
\vspace{-0.3em}
\begin{equation}
    \hat{\mathbf{d}}_{\mathrm{model},a}
    =\hat{\mathbf{d}}_{\mathrm{static},a}
    +\bm{\Theta}_a\bm{\phi}_a,
    \qquad
    \hat{\mathbf{d}}_a
    =\hat{\mathbf{d}}_{\mathrm{model},a}
    +\hat{\mathbf{d}}_{\mathrm{res},a}.
    \label{eq:d_model_def}
\end{equation}
The fixed basis $\bm{\phi}_a$ has two blocks: random Fourier features of the ego state, $\bm{\phi}_{\mathrm{ego}}:\mathbb{R}^{2N_a}\!\to\!\mathbb{R}^{32}$, and a relational block built from the edge descriptors agent $a$ already observes,
\vspace{-0.3em}
\begin{equation}
    \label{eq:phi_blocks}
    \begin{aligned}
        \mathbf{s}_a
        &=\textstyle\sum_{b\in\mathcal{N}_a(t)}
          w_g\!\left(\lVert\mathbf{p}_{ba}\rVert_2\right)
          \bm{\psi}_{\mathrm{rf}}(\mathbf{e}_{ba}),
          \quad
        \bm{\phi}_{\mathrm{rel},a}
        =\frac{\mathbf{s}_a}
        {\max\{1,\lVert\mathbf{s}_a\rVert_2\}},\\[2pt]
        \bm{\phi}_a
        &=\tfrac{1}{\sqrt{2}}
          \left[
            \bm{\phi}_{\mathrm{ego}}^{\top},
            \bm{\phi}_{\mathrm{rel},a}^{\top}
          \right]^{\top}.
    \end{aligned}
\end{equation}
Here $\bm{\psi}_{\mathrm{rf}}:\mathbb{R}^7\!\to\!\mathbb{R}^{32}$ is the random Fourier embedding $\bm{\psi}_{\mathrm{rf}}(\cdot)=\sqrt{2/D}[\cos(\bm{\omega}_j^{\top}\!\cdot+b_j),\sin(\bm{\omega}_j^{\top}\!\cdot+b_j)]_{j=1}^{D/2}$ with $D=32$, random frequencies $\bm{\omega}_j$ and phases $b_j$. The ego block has the same form with independent frequencies and phases. The $C^1$ gate $w_g$ vanishes at the sensing radius, so $\bm{\phi}_{\mathrm{rel},a}$ stays continuous as neighbors enter or leave $\mathcal{N}_a(t)$ and is invariant to their order. The ego block has unit norm by construction and the relational block norm at most one, so $\lVert\bm{\phi}_a\rVert_2\le1$ for every state and neighborhood. They are drawn once from a fixed seed and shared across all methods, so the correction adds no method-specific tuning.

The residual comes from a momentum observer. By \eqref{eq:plant}, the generalized momentum $\bm{\rho}_a\triangleq\mathbf{M}_a\dot{\mathbf{q}}_a$ satisfies $\dot{\bm{\rho}}_a=\mathbf{u}_{\mathrm{safe},a}+\mathbf{d}_a+\bm{\tau}_{\mathrm{pass},a}$, where $\bm{\tau}_{\mathrm{pass},a}\triangleq\mathbf{C}_a^{\top}\dot{\mathbf{q}}_a-\mathbf{G}_a-\mathbf{K}_{v,a}\dot{\mathbf{q}}_a$ is acceleration-free and $\mathbf{G}_a$ is the gravity vector. The observer is
\vspace{-0.3em}
\begin{align}
    \hat{\mathbf{d}}_{\mathrm{res},a}
    &=\mathbf{K}_{\mathrm{obs}}
      \left[
        \mathbf{M}_a(\mathbf{q}_a)\dot{\mathbf{q}}_{m,a}
        -\bm{\eta}_a
      \right],
      \label{eq:d_res_def}\\
    \dot{\bm{\eta}}_a
    &=\mathbf{u}_{\mathrm{safe},a}
      +\hat{\mathbf{d}}_{\mathrm{model},a}
      +\bm{\tau}_{\mathrm{pass},a}
      +\hat{\mathbf{d}}_{\mathrm{res},a}.
      \label{eq:z_dot_exact}
\end{align}
The measured velocity is $\dot{\mathbf{q}}_{m,a}=\dot{\mathbf{q}}_a+\bm{\nu}_a$, with momentum-scaled noise $\mathbf{n}_a\triangleq\mathbf{M}_a\bm{\nu}_a$. The noise $\bm{\nu}_a$ is unrelated to the reciprocal weight $\nu_{ab}$. With the momentum error $\tilde{\bm{\rho}}_a\triangleq\bm{\rho}_a-\bm{\eta}_a$ and the gain $\mathbf{K}_{\mathrm{obs}}=k\mathbf{I}$, $\hat{\mathbf{d}}_{\mathrm{res},a}=k(\tilde{\bm{\rho}}_a+\mathbf{n}_a)$. Each block of $\bm{\Theta}_a=[\bm{\Theta}_{\mathrm{ego},a},\bm{\Theta}_{\mathrm{rel},a}]$ adapts at its own rate under $\sigma$-modification,
\vspace{-0.3em}
\begin{equation}
\dot{\bm{\Theta}}_{\bullet,a}
    =\gamma_{\bullet}
      \left(
        \tfrac{1}{\sqrt{2}}
        \hat{\mathbf{d}}_{\mathrm{res},a}
        \bm{\phi}_{\bullet}^{\top}
        -\sigma_{\bullet}\bm{\Theta}_{\bullet,a}
      \right),
    \qquad
    \bullet\in\{\mathrm{ego},\mathrm{rel}\},
    \label{eq:gnn_ado_adaptation_ma}
\end{equation}
followed by element-wise saturation at $\pm\bar\Theta_{\mathrm{sat}}$. The analysis imposes no relation between $\gamma_{\mathrm{ego}}$ and $\gamma_{\mathrm{rel}}$, and Sec.~\ref{ssec:ladder} supports equal rates.

The prior and the correction play complementary roles. Through \eqref{eq:inter_agg} the prior conditions on $\mathbf{z}_b$ and $\mathbf{e}_{ba}$ and responds immediately. The correction sees only $\mathbf{e}_{ba}$ and must readapt whenever a neighbor enters or leaves $\mathcal{N}_a(t)$. We therefore expect the correction to refine the prior rather than replace it, which Sec.~\ref{ssec:ladder} tests.
\vspace{-0.4em}
\begin{proposition}[Uniform ultimate boundedness of the correction]
\label{prop:uub}
Let $\lVert\hat{\mathbf{d}}_{\mathrm{res},a}\rVert_2\leq\bar r$ and $\bar\Theta_{\mathrm{sat}}>\bar r/(\sqrt{2}\sigma_{\bullet})$. Then, for every excitation profile, including trajectories without persistent excitation, and independently of the learned weights, every trajectory satisfies $\limsup_{t\to\infty}\lVert\bm{\Theta}_{\bullet,a}(t)\rVert_F\leq\bar r/(\sqrt{2}\sigma_{\bullet})$ for each block, and every ball of larger radius is entered in finite time and never left.
\end{proposition}
\vspace{-0.4em}

Intuitively, the leakage term $-\sigma_\bullet\bm{\Theta}_{\bullet,a}$ in \eqref{eq:gnn_ado_adaptation_ma} pulls the parameters toward zero harder the larger they grow, while the residual's push stays bounded, so the online correction cannot drift even without persistent excitation.

\vspace{-0.3em}
\begin{assumption}[Representation error]
\label{asm:repr}
Let $\mathcal{X}_a$ be the compact set of estimator inputs reachable under the closed loop. There exist a target $\bm{\Theta}^{\star}_a$ and $\bar\varepsilon_a>0$ such that the representation error $\bm{\varepsilon}_a\triangleq\mathbf{d}_a-\hat{\mathbf{d}}_{\mathrm{static},a}-\bm{\Theta}^{\star}_a\bm{\phi}_a$ satisfies $\lVert\bm{\varepsilon}_a\rVert_2\leq\bar\varepsilon_a$ on $\mathcal{X}_a$, with $\lVert\bm{\Theta}^{\star}_{\bullet,a}\rVert_{\infty}\leq\bar\Theta_{\mathrm{sat}}$ so saturation never excludes the target, and $\lVert\mathbf{M}_a\bm{\nu}_a\rVert_2\leq\bar n_a$ always. The representation error $\bm{\varepsilon}_a$ differs from the process noise $\bm{\epsilon}_a$ in \eqref{eq:dist_structure}.
\end{assumption}
\vspace{-0.5em}

\begin{lemma}[Estimation error bound]
\label{lem:estimator}
Let Assumption~\ref{asm:repr} hold, $\mathbf{K}_{\mathrm{obs}}=k\mathbf{I}\succ0$, and $\tilde{\bm{\Theta}}_{\bullet,a}\triangleq\bm{\Theta}_{\bullet,a}-\bm{\Theta}^{\star}_{\bullet,a}$. Then $V_a=\tfrac12\lVert\tilde{\bm{\rho}}_a\rVert_2^2+\tfrac{1}{2k}\sum_{\bullet}\gamma_{\bullet}^{-1}\lVert\tilde{\bm{\Theta}}_{\bullet,a}\rVert_F^2$ satisfies $\dot V_a\leq-\alpha_aV_a+c_a$, with $\alpha_a=\min\{k,$ $\sigma_{\mathrm{ego}}\gamma_{\mathrm{ego}}/2,\sigma_{\mathrm{rel}}\gamma_{\mathrm{rel}}/2\}$ and a constant $c_a\ge0$ set by $\bar\varepsilon_a$, $\bar n_a$ and the leakage bias $\sigma_\bullet\lVert\bm\Theta^\star_{\bullet,a}\rVert_F^2$. Hence $\Omega_a=\{V_a\leq c_a/\alpha_a\}$ is compact, forward invariant and approached exponentially at rate $\alpha_a$, and on $\Omega_a$, with $\gamma_{\max}=\max_{\bullet}\gamma_{\bullet}$,
\vspace{-0.3em}
\begin{equation}
    \lVert\mathbf{d}_a-\hat{\mathbf{d}}_a\rVert_2
    \leq
    \bar\varepsilon_a+k\bar n_a
    +\left(k+\sqrt{\gamma_{\max}k}\right)
     \sqrt{2c_a/\alpha_a}
    \triangleq\bar d_a,
    \label{eq:dbar}
\end{equation}
for every excitation profile and independently of the learned weights.
\end{lemma}

Lem.~\ref{lem:estimator} closes the loop with the momentum observer and gives the error bound $\bar d_a$ in \eqref{eq:dbar}, the margin by which Sec.~\ref{sec:cbf_qp_filter} tightens every barrier row. Appendix~B proves Prop.~\ref{prop:uub} and Lem.~\ref{lem:estimator}, gives $c_a$ explicitly, and shows that \eqref{eq:dbar} holds from initialization and supplies the residual bound $\bar r$ of Prop.~\ref{prop:uub}.
\vspace{-0.5em}

\section{Reciprocal Barrier Filtering and the Multiagent Control Architecture}
\label{sec:safety_metrics}
\label{sec:cbf_qp_filter}

Each agent must protect its entire body from two hazards: the fixed boundary of the workspace and the moving bodies of neighboring agents. We describe both hazards with differentiable geometric metrics, tighten the corresponding barrier conditions using the estimation-error bound from Sec.~\ref{sec:system_architecture}, and enforce the resulting rows through a strictly convex QP solved locally at every control cycle. Let $\mathcal{H}=\{H_k\}_{k=1}^{K}$, with $H_k=\{\mathbf{x}\mid \mathbf{n}_k^{\top}\mathbf{x}=c_k\}$, denote the bounding planes of the admissible region $\mathcal{P}\subset\mathbb{R}^3$. Its faces are $F_k=H_k\cap\partial\mathcal{P}$, with edges $\mathbf{a}_{kj}\mathbf{b}_{kj}$, $j=1,\ldots,J_k$. Link $i$ of agent $a$, denoted by $\mathbf{l}_{a,i}$, is the segment joining $\mathbf{p}_{a,i-1}$ and $\mathbf{p}_{a,i}$, both determined by $\mathbf{q}_a$.
\vspace{-0.2em}
\begin{assumption}[Workspace]
\label{ass:workspace}
(i) The agents share a known compact region $\mathcal{P}$, specified by its vertices and planar faces. (ii) Every face is a convex polygon. A non-convex face may instead be represented by a finite convex partition in the same plane $H_k$. (iii) Initially, every link lies in the admissible region, so $\mathbf{l}_{a,i}|_{t=0}\subset\mathcal{P}$ for all $a,i$.
\end{assumption}
\vspace{-0.5em}
The partition in Assumption~\ref{ass:workspace}(ii) accommodates cutouts and reentrant corners, with one metric assigned to each convex piece. The links are represented by line segments, so $\mathcal{P}$ is understood as the free space contracted inward by at least the link thickness.
\vspace{-0.3em}
\subsection{Whole-Body Containment Metrics}
\label{ssec:containment}

\begin{figure}[tb]
    \centering
    \includegraphics[width=0.5\linewidth]{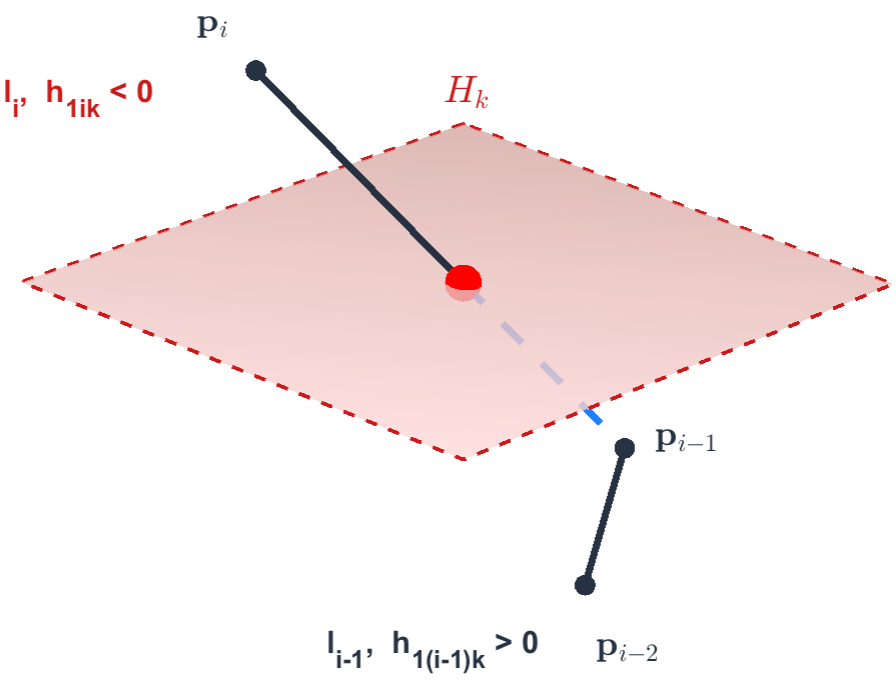}\hfill
    \includegraphics[width=0.35\linewidth]{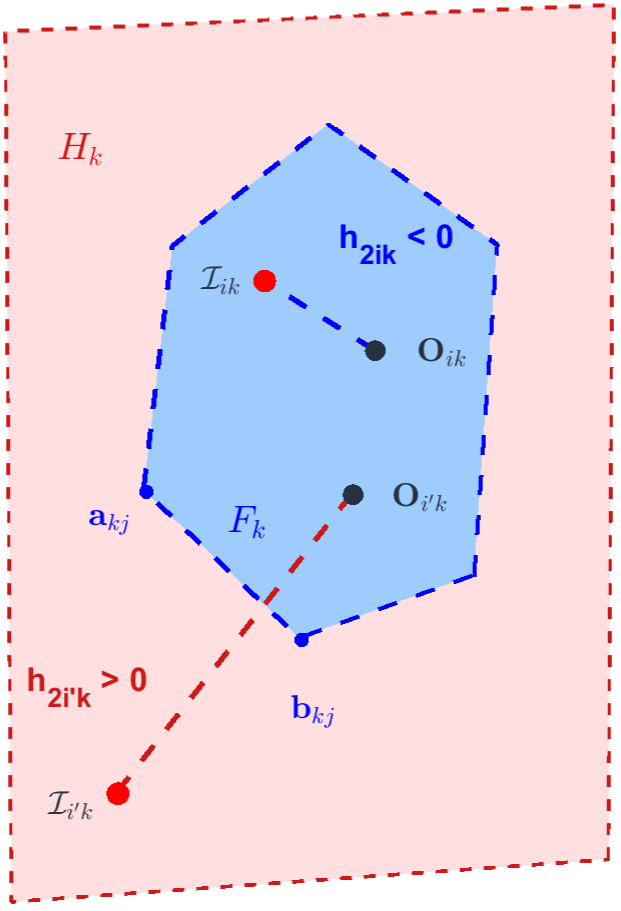}
    \caption{Signs of the two component metrics. Left: $\mathbf{l}_i$ straddles $H_k$, giving $h_{1ik}<0$, while $\mathbf{l}_{i-1}$ remains on one side and gives $h_{1(i-1)k}>0$. Right: a crossing point inside $F_k$ gives $h_{2ik}<0$, whereas a point in $H_k\setminus F_k$ gives $h_{2i'k}>0$. A boundary crossing therefore requires both components to be negative.} \Description{Two diagrams showing when each component metric changes sign. The left diagram shows a bounding plane drawn as a line, with two straight link segments near it. One segment has its two endpoints on opposite sides of the plane, so its straddle metric is negative. The neighboring segment has both endpoints on the inward side, so its straddle metric is positive. The right diagram shows one face of the workspace boundary as a shaded polygon lying inside its plane. One crossing point is marked inside the polygon, where the in-face metric is negative, and a second crossing point is marked in the same plane but outside the polygon's edges, where the in-face metric is positive. Together, the two panels illustrate that a link leaves the admissible region only when both metrics are negative at once.}
    \label{fig:safe_metric_1}
\end{figure}

We first consider a single agent and suppress its index until Sec.~\ref{ssec:barrier_rows}. A link $\mathbf{l}_i$ leaves $\mathcal{P}$ through face $F_k$ only if its endpoints lie on opposite sides of $H_k$ and its crossing point falls within that face. These are binary tests, but a barrier certificate must be differentiable along trajectories. We therefore replace each sign by $\psi(z)=\tanh(\alpha_\psi z)$, where $\alpha_\psi>0$, and define the smooth straddle metric
\vspace{-0.3em}
\begin{align}
    h_{1ik}
    =\psi\!\left(\mathbf{n}_k^{\top}\mathbf{p}_{i-1}-c_k\right)
     \psi\!\left(\mathbf{n}_k^{\top}\mathbf{p}_{i}-c_k\right)
    \in(-1,1).
    \label{eq:h_1ik}
\end{align}
It is negative when the endpoints straddle $H_k$, as illustrated in Fig.~\ref{fig:safe_metric_1} (left). Let $\mathrm{den}_{ik}=\mathbf{n}_k^{\top}(\mathbf{p}_i-\mathbf{p}_{i-1})$. The regularized crossing point is
\begin{align}
    \boldsymbol{\mathcal I}_{ik}
    =\mathbf{p}_i-
    \frac{(\mathbf{n}_k^{\top}\mathbf{p}_i-c_k)\,\mathrm{den}_{ik}}
         {\mathrm{den}_{ik}^{2}+s_{\mathrm{reg}}^{2}}
    (\mathbf{p}_i-\mathbf{p}_{i-1}),
    \qquad s_{\mathrm{reg}}>0,
    \label{eq:intersection_reg}
\end{align}
which is smooth in $\mathbf{q}$, and is first-order when $|\mathrm{den}_{ik}|\gg s_{\mathrm{reg}}$. As a link becomes parallel to the plane, $\mathrm{den}_{ik}\to0$ and $\boldsymbol{\mathcal I}_{ik}$ approaches $\mathbf{p}_i$ continuously. This case is harmless since $h_{1ik}>0$. Appendix~A bounds the regularization error.

A second smooth metric tests whether $\boldsymbol{\mathcal I}_{ik}$ lies inside $F_k$, $ h_{2ik}=\psi\!\left(c_{2ik}-\sum_{j=1}^{J_k}\psi\!\left(d_{kj}(\boldsymbol{\mathcal{I}}_{ik})\right)\psi\!\left(d_{kj}(\mathbf{O}_{ik})\right)\right),
    \label{eq:h_2ik}
$ where $d_{kj}$ is the signed distance to edge $j$ in the plane of $F_k$, and $c_{2ik}=J_k-1$ places the inside and outside arguments of $\psi$ at $\mp1$ symmetrically. The second factor supplies edge orientation from a fixed reference point $\mathbf O_{ik}\in F_k$, so the normals need no consistent inward ordering, and $\mathbf O_{ik}$, being constant in $\mathbf q_a$, drops out of the gradients. One expression aggregates all $J_k$ edge tests, so the row count is independent of the edges per face. Therefore, $h_{2ik}<0$ when $\boldsymbol{\mathcal I}_{ik}$ lies inward of every edge of the face $F_k$ (Fig.~\ref{fig:safe_metric_1}, right). Combining the two tests gives the smooth containment metric
\vspace{-0.3em}
\begin{align}
    h_{ik}^{\mathrm{wall}}
    =c+h_{1ik}+h_{2ik},
    \qquad 0<c<1,
    \label{eq:h_ik}
\end{align}
for every link-face pair $(\mathbf{l}_i,F_k)$. The two component metrics are themselves not CBF. They are used only to construct $h_{ik}^{\mathrm{wall}}$, of which positivity certifies containment.

\vspace{-0.5em}

\begin{proposition}[Containment]
\label{prop:containment}
Under Assumption~\ref{ass:workspace}, let $0<c<1$ and $\epsilon_{\mathrm{sat}}\in(0,\min\{c,(2-c)/2\})$. (i) If both components are saturated, $|h_{1ik}|,|h_{2ik}|\ge1-\epsilon_{\mathrm{sat}}$, then $h_{ik}^{\mathrm{wall}}<0$ if and only if $h_{1ik}<0$ and $h_{2ik}<0$. (ii) If saturation holds along the trajectory and $h_{ik}^{\mathrm{wall}}(t)>0\ \forall i,k,t$, then $\mathbf{l}_i(t)\subset\mathcal{P}\ \forall i,t$.
\end{proposition}

Prop.~\ref{prop:containment} is proven in Appendix A. Saturation holds outside a layer of width $\mathcal{O}(1/\alpha_\psi)$, so $\alpha_\psi$ trades sign accuracy against gradient magnitude. The bound $c<1$ puts the zero level set strictly inside $\mathcal{P}$: at either contact mode one component tends to zero and the other to $-1$, so $h_{ik}^{\mathrm{wall}}\to c-1<0$ before contact, whereas $c\ge1$ could certify a penetrating configuration.
\vspace{-0.5em}
\begin{remark}[Scope]
\label{rem:containment_scope}
The metric certifies containment in $\mathcal{P}$, but not avoidance of freestanding obstacles, since the straddle test acts only on the boundary planes. Sec.~\ref{sec:experiments} tests this metric by requiring the arms not to cut through a thin panel, which is therefore modelled as an extended face of $\partial\mathcal{P}$ (described in Appendix~A).
\end{remark}
\vspace{-0.8em}
\subsection{Interagent Separation Metric}
\label{ssec:interagent}
We next define separation on the directed proximity graph $\mathcal{G}_A(t)=(\mathcal{V}_A,\mathcal{E}_A(t))$. Agent $a$ obtains the required relative link kinematics from the third channel of Sec.~\ref{sec:graph_topology}. Parameterize link $i$ of agent $a$ by $\boldsymbol{\ell}_{a,i}(s)=(1-s)\mathbf{p}_{a,i-1}+s\mathbf{p}_{a,i}$, $s\in[0,1]$. For links $\boldsymbol{\ell}_{a,i}$ and $\boldsymbol{\ell}_{b,j}$ belonging to different agents, their closest witness pair is
\vspace{-0.2em}
\begin{equation}
    (s^\star,w^\star)
    =\operatorname*{arg\,min}_{(s,w)\in[0,1]^2}
    \left\|\boldsymbol{\ell}_{a,i}(s)-\boldsymbol{\ell}_{b,j}(w)\right\|_2^2,
    \label{eq:witness}
\end{equation}
which has a closed-form projection solution. Define $\boldsymbol{\Delta}_{ab,ij}=\boldsymbol{\ell}_{a,i}(s^\star)-\boldsymbol{\ell}_{b,j}(w^\star)$ and $r_{ab,ij}=r_{a,i}+r_{b,j}+d_{\mathrm{safe}}$, with capsule radii $r_{a,i},r_{b,j}$ covering link thickness and clearance $d_{\mathrm{safe}}\ge0$. The pair is safe if
\begin{equation}
    h_{ab,ij}^{\mathrm{inter}}
    =\|\boldsymbol{\Delta}_{ab,ij}\|_2^2-r_{ab,ij}^2
    \ge0.
    \label{eq:h_inter}
\end{equation}
Unlike the containment construction, this metric needs no gate because the distance between two volumetric bodies already has physical units and a natural zero. We instantiate it for edges in $\mathcal{E}_A(t)$ and for link pairs whose reachable regions overlap.
\vspace{-0.5em}
\subsection{Robust Barrier Rows and Reciprocal Allocation}
\label{ssec:barrier_rows}
The barrier condition for a pair couples both agents' torques, so neither can enforce it alone. We split it rather than its decision variables. Each agent takes a fixed share of the required recovery and meets that share using only its own torque, so no agent ever needs the other's decision. The containment metric is smooth by construction, and the separation metric is smooth wherever \eqref{eq:witness} has a unique witness. Both have relative degree two in the torque. For containment, define $\mathbf{G}_{a,ik}^{\mathrm{wall}}=\partial h_{a,ik}^{\mathrm{wall}}/\partial\mathbf{q}_a$. Danskin's theorem~\cite{danskin1966theory} gives the separation gradients $\mathbf{G}_{a,ij}^{\mathrm{inter}}=2\boldsymbol{\Delta}_{ab,ij}^{\top}\mathbf{J}_{a,i}(s^\star)$ and $\mathbf{G}_{b,ij}^{\mathrm{inter}}=-2\boldsymbol{\Delta}_{ab,ij}^{\top}\mathbf{J}_{b,j}(w^\star)$ without differentiating the optimizing witness, where $\mathbf{J}_{a,i}(s)$ is the Jacobian of $\boldsymbol{\ell}_{a,i}(s)$ with respect to $\mathbf{q}_a$. For $h$ in \eqref{eq:h_ik} and \eqref{eq:h_inter}, set $\phi_0=h$ and $\phi_1=\dot\phi_0+\gamma_1\phi_0$. Requiring $\dot\phi_1+\gamma_2\phi_1\ge0$, with fixed $\gamma_1,\gamma_2>0$, yields the torque-affine high-order CBF
\vspace{-0.3em}
\begin{equation}
    \ddot h+\gamma_{12}\dot h+\gamma_\Pi h\ge0,
    \qquad
    \gamma_{12}=\gamma_1+\gamma_2,
    \quad
    \gamma_\Pi=\gamma_1\gamma_2.
    \label{eq:hocbf_condition}
\end{equation}

Lemma~\ref{lem:estimator} provides $\|\mathbf{d}_a-\hat{\mathbf{d}}_a\|_2\le\bar d_a$. Let $\mathbf{a}_{\mathrm{drift},a}=\mathbf{M}_a^{-1}(\hat{\mathbf{d}}_a-\mathbf{H}_{\mathrm{nom},a})$ and $\Lambda_{a,\bullet}=\|\mathbf{G}_{a,\bullet}\mathbf{M}_a^{-1}\|_2\bar d_a$, which is the robust tightening for either metric family. With $\mathcal{B}_{a,ik}^{\mathrm{wall}}=\dot{\mathbf{G}}_{a,ik}^{\mathrm{wall}}\dot{\mathbf{q}}_a+\gamma_{12}\dot h_{a,ik}^{\mathrm{wall}}+\gamma_\Pi h_{a,ik}^{\mathrm{wall}}$, containment requires only agent $a$'s variables
\vspace{-0.6em}

\begin{align}
    \mathbf{G}_{a,ik}^{\mathrm{wall}}
    \left(\mathbf{M}_a^{-1}\mathbf{u}_a+\mathbf{a}_{\mathrm{drift},a}\right)
    -\Lambda_{a,ik}^{\mathrm{wall}}
    +\mathcal{B}_{a,ik}^{\mathrm{wall}}
    \ge0.
    \label{eq:robust_wall}
\end{align}
Separation depends on both agents. From their shared relative state, agents $a$ and $b$ evaluate the input-independent recovery term
\vspace{-0.2em}
\begin{equation}
    \mathcal{B}_{ab,ij}^{\mathrm{req}}
    =\gamma_{12}\dot h_{ab,ij}^{\mathrm{inter}}
    +\gamma_\Pi h_{ab,ij}^{\mathrm{inter}}
    +g_{\mathrm{geom},ab,ij},
    \label{eq:B_req}
\end{equation}
where $g_{\mathrm{geom},ab,ij}$ collects the torque-independent terms in $\ddot h_{ab,ij}^{\mathrm{inter}}$. Appendix~G bounds the mismatch caused by noisy velocity measurements when the two agents compute \eqref{eq:B_req} separately. Before deployment, each cooperating pair receives weights $\nu_{ab},\nu_{ba}\in[0,1]$ satisfying $\nu_{ab}+\nu_{ba}=1$. These weights divide responsibility without run-time negotiation. Agent $a$ enforces
\vspace{-0.2em}
\begin{equation}
    \mathbf{G}_{a,ij}^{\mathrm{inter}}
    \left(\mathbf{M}_a^{-1}\mathbf{u}_a+\mathbf{a}_{\mathrm{drift},a}\right)
    -\Lambda_{a,ij}^{\mathrm{inter}}
    \ge-\nu_{ab}\mathcal{B}_{ab,ij}^{\mathrm{req}},
    \label{eq:local_reciprocal}
\end{equation}
while $b$ enforces the mirrored row with $\nu_{ba}$. Because both $h_{ab,ij}^{\mathrm{inter}}$ and its activation threshold are symmetric in $(a,b)$, agent $b$ creates the mirror whenever agent $a$ creates \eqref{eq:local_reciprocal}, as specified in Sec.~\ref{sec:graph_topology}.
\vspace{-0.3em}
\begin{theorem}[Reciprocal separation]
\label{thm:reciprocal}
Let both agents follow the scheme and let each active link pair satisfy \eqref{eq:local_reciprocal} and its mirror, with $\nu_{ab}+\nu_{ba}=1$. Suppose that the two agents compute the same $\mathcal{B}_{ab,ij}^{\mathrm{req}}$ of \eqref{eq:B_req}, that their disturbance bounds hold, and that $h_{ab,ij}^{\mathrm{inter}}(t_0)\ge0$ and $\dot h_{ab,ij}^{\mathrm{inter}}(t_0)\ge-\gamma_1h_{ab,ij}^{\mathrm{inter}}(t_0)$. Then $h_{ab,ij}^{\mathrm{inter}}(t)\ge0\ \forall t\ge t_0$.
\end{theorem}

\begin{proof}
The disturbance bound and Cauchy-Schwarz inequality imply that each agent's realized contribution to $\ddot h_{ab,ij}^{\mathrm{inter}}$ dominates the robustified left-hand side of its local row. Adding \eqref{eq:local_reciprocal} to its mirror combines the two complementary shares, giving $\mathbf{G}_{a,ij}^{\mathrm{inter}}\ddot{\mathbf{q}}_a+\mathbf{G}_{b,ij}^{\mathrm{inter}}\ddot{\mathbf{q}}_b\ge-\mathcal{B}_{ab,ij}^{\mathrm{req}}$. The second derivative $\ddot h_{ab,ij}^{\mathrm{inter}}$ equals this sum plus $g_{\mathrm{geom},ab,ij}$, which is already included in $\mathcal{B}_{ab,ij}^{\mathrm{req}}$. Hence \eqref{eq:hocbf_condition} holds for the separation metric. Applying the comparison lemma first to $\dot\phi_1\ge-\gamma_2\phi_1$ and then to $\dot h_{ab,ij}^{\mathrm{inter}}\ge-\gamma_1h_{ab,ij}^{\mathrm{inter}}$ proves the result.
\end{proof}

\vspace{-0.3em}
Intuitively speaking, Theorem~\ref{thm:reciprocal} means that each agent promises less than it delivers. The tightening $\Lambda$ makes an agent's realized acceleration dominate the row it enforced, so the two complementary promises add up to the whole requirement without either agent inspecting the other's row.

\vspace{-0.5em}

\begin{remark}[Non-cooperating neighbor]
\label{rem:noncooperative}
Reciprocity is the strategic hypothesis. The behaviour of the neighbor is assumed, not derived. If agent $b$ does not run the scheme, agent $a$ sets $\nu_{ab}=1$ and predicts $b$'s acceleration as $\hat{\ddot{\mathbf{q}}}_b=\mathbf{M}_b^{-1}(\mathbf{u}_{\mathrm{nom},b}-\mathbf{H}_{\mathrm{nom},b})$, with $\|\ddot{\mathbf{q}}_b-\hat{\ddot{\mathbf{q}}}_b\|_2\le\bar a_b^{\mathrm{err}}$. This is an acceleration-prediction bound, not the representation error $\bar\varepsilon_b$ from Assumption~\ref{asm:repr}. Agent $a$ adds $\mathbf{G}_{b,ij}^{\mathrm{inter}}\hat{\ddot{\mathbf{q}}}_b$ to the left-hand side of \eqref{eq:local_reciprocal} and replaces $\Lambda_{a,ij}^{\mathrm{inter}}$ with $\Lambda_{a,ij}^{\mathrm{inter}}+\|\mathbf{G}_{b,ij}^{\mathrm{inter}}\|_2\bar a_b^{\mathrm{err}}$. Thm.~\ref{thm:reciprocal} then applies with the full obligation assigned to $a$, although the tighter row may become infeasible at small clearances. This literal fallback requires $\mathbf{u}_{\mathrm{nom},b}$ and $\mathbf{H}_{\mathrm{nom},b}$, neither of which agent $a$ observes under Sec.~\ref{sec:graph_topology}. Without them, $a$ instead assumes $\|\ddot{\mathbf{q}}_b\|_2\le\bar a_b$, omits the predicted-acceleration term, and enforces
\vspace{-0.2em}
\begin{equation}
    \mathbf{G}_{a,ij}^{\mathrm{inter}}
    \left(\mathbf{M}_a^{-1}\mathbf{u}_a+\mathbf{a}_{\mathrm{drift},a}\right)
    -\Lambda_{a,ij}^{\mathrm{inter}}
    -\|\mathbf{G}_{b,ij}^{\mathrm{inter}}\|_2\bar a_b
    \ge-\mathcal{B}_{ab,ij}^{\mathrm{req}}.
    \label{eq:local_reciprocal_uninformed}
\end{equation}
This is more conservative since $\bar a_b$ bounds $b$'s entire acceleration rather than a prediction error. Section~\ref{ssec:partial} evaluates this bound.
\end{remark}
\vspace{-0.5em}

\begin{remark}[Reciprocal weights and the centralized optimum]
\label{rem:nu_star}
A complementary split $\nu_{ab}+\nu_{ba}=1$ reproduces the centralized minimum-deviation program only if one decomposed row is active for both agents and the share $\nu_{ab}^{\star}$ that $a$'s row carries at the centralized optimum lies in $[0,1]$. Neither condition is observable to the agents at run time. Appendix~C derives $\nu_{ab}^{\star}$ from the Karush-Kuhn-Tucker (KKT) conditions, and Sec.~\ref{ssec:partial} tests both requirements.
\end{remark}
\vspace{-0.2em}
\subsection{Quadratic Program and Safety Guarantee}
\label{ssec:qp}

\begin{figure*}[ht]
    \centering
    \includegraphics[width=0.85\textwidth]{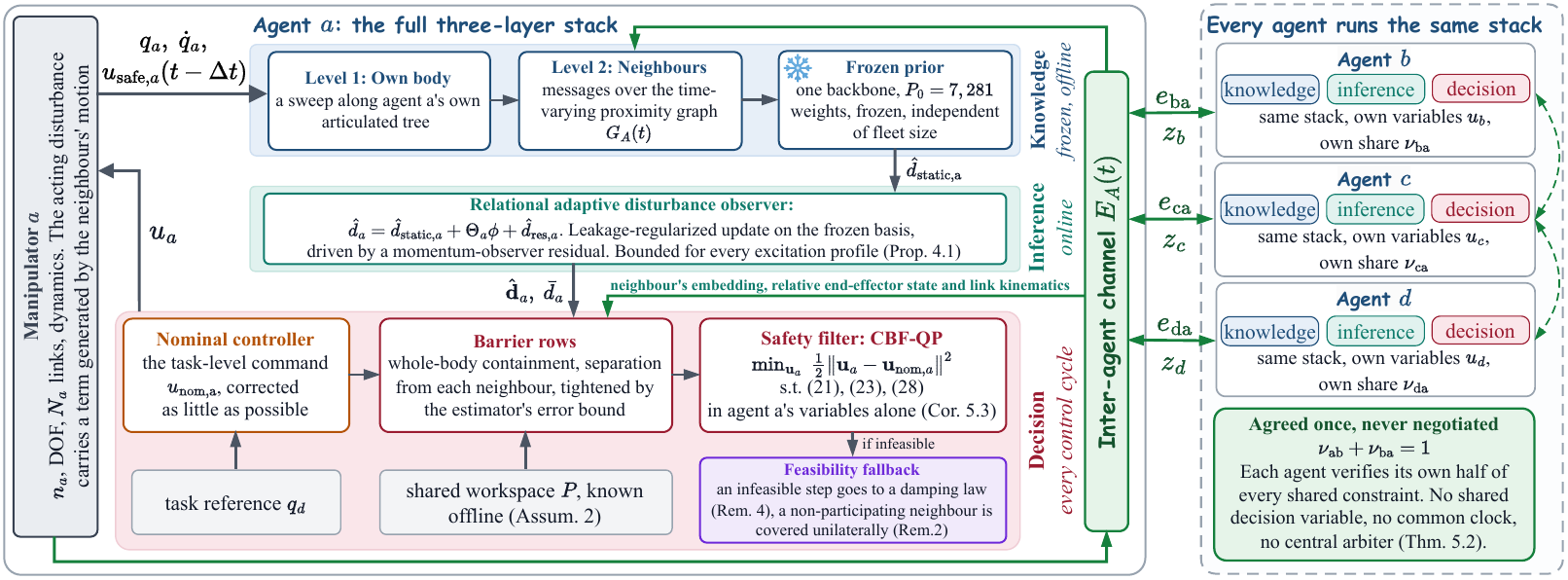}
    \caption{Agent architecture and interagent information flow. Agent $a$ is shown full, with neighbors condensed on the right. Knowledge layer holds the frozen relational prior, inference layer adds the adaptive observer, and decision layer joins the nominal controller to the CBF-QP. Green marks the quantities crossing among agents, $\mathbf{e}_{ba}(t)$, $\mathbf{z}_b$, and relative link kinematics. } \Description{Block diagram of one agent's control stack, with three neighboring agents shown in condensed form to its right. The stack has three layers. The knowledge layer holds the frozen relational prior, one backbone of learned weights whose size does not grow with the fleet, trained offline and shared by every agent. The inference layer holds the relational adaptive disturbance observer, which runs locally on each agent and updates a leakage-regularized correction on that frozen basis from a momentum-observer residual, exchanging no parameters or gradients with any neighbor. The decision layer holds the nominal controller and the barrier rows, whole-body containment against the shared workspace and separation from each neighbor, assembled into a quadratic-program safety filter that each agent solves in its own torque variables alone, with a braking fallback if that program is infeasible. Two highlighted channels run between agents: relative end-effector state and a compact learned embedding feed the inference layer, and relative link kinematics, the positions and velocities the separation metric needs, feed the decision layer. When a neighbor cooperates, neither channel carries a torque, a model parameter, or a decision variable. Only when a neighbor does not run the scheme does the surviving agent additionally draw on that neighbor's nominal command and inertial model to bound its own fallback obligation. No shared decision variable or clock crosses either channel. Each agent enforces only its own share of every shared separation constraint, the two shares of an ordered pair summing to one and fixed before deployment, so the arrangement needs no central arbiter and no run-time negotiation.}
    \label{fig:framework}
\end{figure*}

To keep each local program small, agent $a$ retains only the active sets $\mathcal{A}_a^{\mathrm{wall}}(t)=\{(i,k)\mid h_{a,ik}^{\mathrm{wall}}\le H_{\mathrm{ON}}\}$ and $\mathcal{A}_{ab}^{\mathrm{inter}}(t)=\{(i,j)\mid h_{ab,ij}^{\mathrm{inter}}\le H_{\mathrm{ON,I}}\}$, with thresholds $H_{\mathrm{ON}},H_{\mathrm{ON,I}}>0$. The thresholds were large enough that no metric crossed zero between consecutive evaluations in Sec.~\ref{sec:experiments}, although a containment metric can still pass $H_{\mathrm{ON}}$ within one cycle (Appendix~G). At each step, agent $a$ solves
\vspace{-0.2em}
\begin{align}
    \min_{\mathbf{u}_a \in \mathbb{R}^{n_a}}\ \
    & \tfrac{1}{2}\big\|\mathbf{u}_a - \mathbf{u}_{\mathrm{nom},a}(t)\big\|_2^2
      \label{eq:qp_objective} \\
    \text{s.t.}\ \
    & \eqref{eq:robust_wall}, \quad \forall\,(i,k) \in \mathcal{A}_a^{\mathrm{wall}}(t),
      \label{eq:qp_wall} \\
    & \eqref{eq:local_reciprocal}, \quad \forall\,(i,j) \in \mathcal{A}_{ab}^{\mathrm{inter}}(t), \ b \in \mathcal{N}_a(t),
      \label{eq:qp_inter} \\
    & \mathbf{u}_{a,\min} \le \mathbf{u}_a \le \mathbf{u}_{a,\max},
      \label{eq:qp_torque}
\end{align}
A strictly convex objective with affine constraints makes the solution unique whenever the QP is feasible. The QP contains $n_a$ variables and $\mathcal{O}(|\mathcal{A}_a^{\mathrm{wall}}|+\sum_b|\mathcal{A}_{ab}^{\mathrm{inter}}|+n_a)$ rows, but no variable belonging to another agent. The fleet therefore consists of $M$ such programs running concurrently, and the whole architecture is shown in Fig.~\ref{fig:framework}. The global result in Corollary~\ref{thm:safety} follows by composing pairwise obligations rather than solving a centralized program.
\vspace{-0.5em}
\begin{corollary}
\label{thm:safety}
Under Assumption~\ref{ass:workspace}, suppose that positivity of the containment metrics implies containment, that every disturbance bound holds, and that every local QP remains feasible for all $t\ge0$. Suppose also that both agents enforce their reciprocal shares, under the hypotheses of Thm.~\ref{thm:reciprocal}, for every link pair with $h^{\mathrm{inter}}_{ab,ij}\le H_{\mathrm{ON,I}}$. If every row satisfies $\dot h\ge-\gamma_1h$ whenever it enters its active set, include $t=0$, and $h^{\mathrm{wall}}_{a,ik}(0)>0$, then every containment metric remains positive and every separation metric remains non-negative. Consequently, all links stay inside $\mathcal{P}$, and links of different agents are at least $r_{ab,ij}$ apart.
\end{corollary}

\vspace{-1.1em}
\begin{proof}[Proof sketch]
For each containment row, the Cauchy-Schwarz inequality and the disturbance bound ensure that \eqref{eq:robust_wall} implies \eqref{eq:hocbf_condition}. With $\dot h\ge-\gamma_1h$ at $t=0$ or at the last activation, \eqref{eq:hocbf_condition} keeps the metric positive. An inactive row has $h_{a,ik}^{\mathrm{wall}}>H_{\mathrm{ON}}>0$ and, by continuity, must re-enter the active set before it can reach zero. Positivity of $h_{a,ik}^{\mathrm{wall}}$ then gives whole-body containment. For each active inter-agent pair, the hypotheses of Thm.~\ref{thm:reciprocal} give $h^{\mathrm{inter}}_{ab,ij}\ge0$. Appendix~A provides the detailed proof.
\end{proof}
\vspace{-0.7em}
Intuitively speaking, Corollary~\ref{thm:safety} states that no link leaves $\mathcal{P}$ and no two links of different agents come closer than their safe distance. Each metric is positive while the link is inside, and the filter limits how fast it falls, so a valid disturbance bound, a feasible QP and a timely activation keep it from reaching zero. Reciprocal allocation splits each interagent constraint, and bilateral enforcement preserves the required separation under the same conditions.

\vspace{-0.4em}
\begin{remark}[Feasibility]
\label{rem:feasibility}
Feasibility is assumed, not guaranteed, even where the centralized program is feasible (Prop.~G.6 in Appendix G), and an infeasible step falls back to a damping law that bounds joint velocity but certifies no safety (Appendix~F).
\end{remark}
\vspace{-1.3em}

\section{Simulation Study}
\label{sec:experiments}

We test the framework in two closed-loop settings. In the \textbf{Aperture Swap}, two $3$-DOF arms exchange sides through the only opening in an interior panel, creating a non-convex admissible region. In the \textbf{Cyclic Hand-off}, four arms generate six pairwise conflicts, so each arm shares separation responsibility with three neighbors. A separate \textbf{Fleet Scaling} study tests estimation at $M\in\{2,4,6\}$. We compare the graph estimator with the ego-state GP of Hu et al.~\cite{GPCCA} (\textsc{gpcca}), the concatenated-joint GP of Cheng et al.~\cite{ref_32} (\textsc{cheng}), and a controller with no disturbance estimate (\textsc{none}).

Both settings use the arm and controller of \eqref{eq:plant}, with $L_1=L_2=\SI{0.9}{m}$ and link radius $R_{\mathrm{link}}=\SI{0.12}{m}$, so two links require $R_\Sigma=\SI{0.24}{m}$ of separation. Containment uses \eqref{eq:h_ik} with $\alpha_\psi=30$ and $c=0.8$ on the region available to link centerlines, and the aperture panel extends from floor to ceiling (Appendices~A and~D). Results use ten evaluation-noise seeds at fixed estimator weights, so seed variation does not measure retraining sensitivity, and held-out seeds give the same results (Appendix~D). The columns of Table \ref{tab:closedloop} are defined as follows. "Safe" counts seeds with no violation. "Clear." is the smallest distance between link centerlines of different arms, in \si{m}. "Body" and "Panel" are positive when contained, and are the smallest distances from any link capsule to the enclosure walls and to the aperture panel, all in \si{m}. "Goal" is the worst agent's terminal error in \si{rad}. "Err." is the mean per-joint error $|\mathbf{d}-\hat{\mathbf{d}}|$ in \si{N.m}, as in Table~\ref{tab:ladder}, and "Inf." is the mean infeasible QP steps per run (Rem.~\ref{rem:feasibility}). "Distances" and "Goal" are worst-case across seeds.

The simulated disturbance contains an ego-state term and a coupling caused by neighboring arms in the form
\vspace{-0.8em}

\begin{equation}
\begin{aligned}
\mathbf{d}_a
={}& \underbrace{c_e\sin(\mathbf{q}_a)+2\dot{\mathbf{q}}_a}_{\text{ego}}
+\bm{\epsilon}_a
+\underbrace{\sum_{b\in\mathcal{N}_a}
\kappa_w e^{-r_{ab}/\ell}
\frac{(\mathbf{v}_b-\mathbf{v}_a)^{\top}\Delta\mathbf{x}_{ab}}{r_{ab}}
\,\mathbf{1}}_{\text{coupling}},
\end{aligned}
\label{eq:dist}
\end{equation}
where $\Delta\mathbf{x}_{ab}$ is the relative end-effector position, $r_{ab}=\lVert\Delta\mathbf{x}_{ab}\rVert_2$, $\mathbf{v}_a$ is agent $a$'s end-effector velocity, and $\mathbf{1}$ is the all-ones vector. Appendix~D gives the gains $c_e,\kappa_w$ and decay length $\ell$. The coupling depends on relative Cartesian state, which the graph edge descriptor $\mathbf{e}_{ba}$ encodes. \textsc{gpcca} has no explicit input for this interaction while \textsc{cheng} must infer it from joint vectors.

\begin{figure}[t]
\centering
\includegraphics[width=\linewidth]{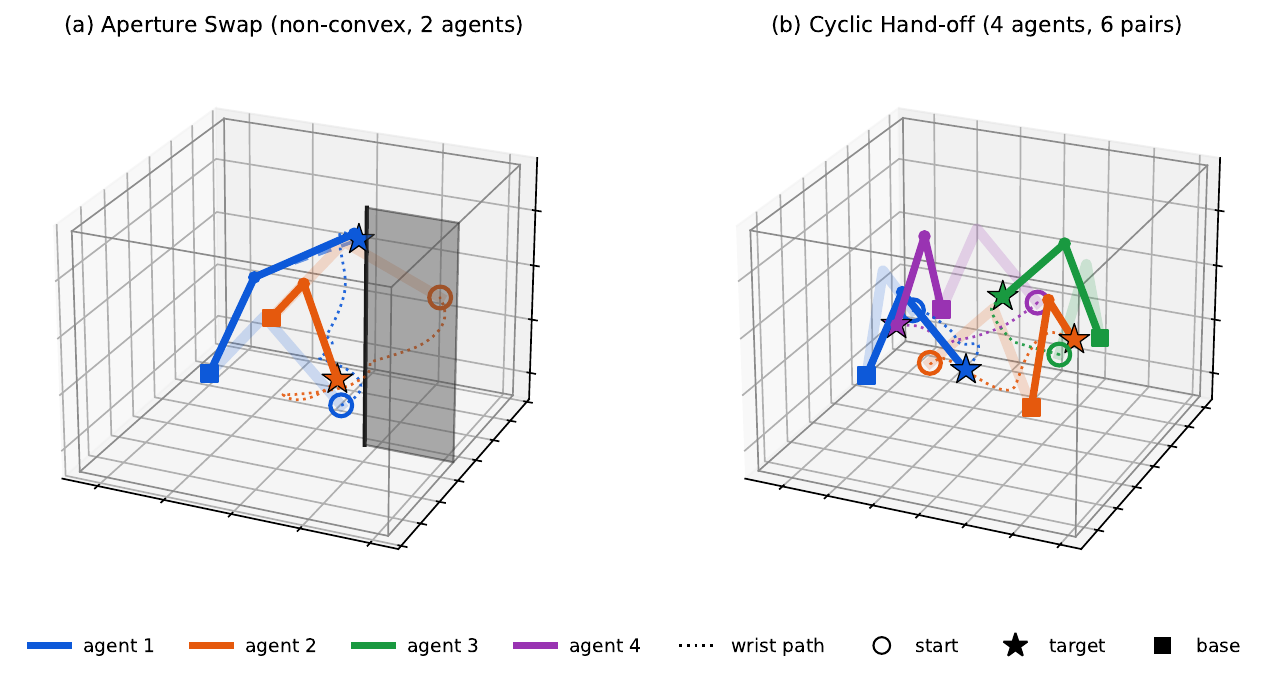}
\caption{Terminal configurations under the proposed controller. The wireframe shows the containment envelope. The shaded slab forms the aperture in (a). In (b), four arms enforce reciprocal separation across six pairs.} \Description{Two three-dimensional plots of manipulator configurations at the end of a run, side by side. In each panel a wireframe box marks the containment envelope; square markers give the arm bases, circles the starting end-effector poses, stars the targets, and dotted curves the wrist paths from start to target. Panel (a) shows the single-aperture case, with a shaded floor-to-ceiling panel whose gap the arms pass through; all wrist paths stay inside the envelope and clear of the panel. Panel (b) shows the six-pair case, where the dotted paths bend away from one another near the centre of the workspace so that no two wrists approach closer than the required separation.}
\label{fig:configs}
\end{figure}
\vspace{-0.6em}

\subsection{Closed-Loop Safety and Task Completion}
\label{ssec:closedloop}

\begin{table}[t]
\centering
\caption{Closed-loop results with the estimator alone, ten seeds. \textsc{gnn}/-- is the proposed prior with the observer and online correction disabled. Bold marks the best per column.}
\label{tab:closedloop}
\scriptsize
\setlength{\tabcolsep}{1.4pt}
\begin{tabular}{llccccccc}
\toprule
& Method & Safe & Clear. & Body & Panel & Err. & Goal & Inf. \\
\midrule
\multirow{4}{*}{Apert.}
 & \textsc{none}  & $10/10$ & $0.3732$ & $\mathbf{+0.1495}$ & $\mathbf{+0.0558}$ & $4.165$ & $0.528$ & $13.2$ \\
 & \textsc{gpcca} & $10/10$ & $0.4359$ & $+0.1420$ & $+0.0428$ & $1.179$ & $0.430$ & $171.7$ \\
 & \textsc{cheng} & $10/10$ & $0.4778$ & $+0.1163$ & $+0.0237$ & $0.416$ & $\mathbf{0.056}$ & $12.8$ \\
 & \textsc{gnn}/-- & $10/10$ & $\mathbf{0.5034}$ & $+0.1494$ & $+0.0298$ & $\mathbf{0.359}$ & $0.079$ & $\mathbf{0.2}$ \\
\cmidrule(lr){1-9}
\multirow{4}{*}{Hand-off}
 & \textsc{none}  & $10/10$ & $\mathbf{0.5252}$ & $+0.4742$ & --- & $4.099$ & $0.170$ & $\mathbf{0.0}$ \\
 & \textsc{gpcca} & $10/10$ & $0.4660$ & $+0.4309$ & --- & $1.257$ & $0.053$ & $8.0$ \\
 & \textsc{cheng} & $10/10$ & $0.3279$ & $+0.4604$ & --- & $0.870$ & $0.035$ & $\mathbf{0.0}$ \\
 & \textsc{gnn}/-- & $10/10$ & $0.4041$ & $\mathbf{+0.4841}$ & --- & $\mathbf{0.382}$ & $\mathbf{0.011}$ & $\mathbf{0.0}$ \\
\bottomrule
\end{tabular}
\end{table}

Table~\ref{tab:closedloop} reports results with each estimator alone, without the observer or adaptive correction. This is an ablation, so our framework runs with its online stage switched off and is labelled \textsc{gnn}/-- rather than "proposed", the dash marking the absent correction. Sec.~\ref{ssec:ladder} evaluates the full configuration. Every arm remained contained and every pair maintained separation on all ten seeds. To see what the filter contributes, we also run the nominal controller of \eqref{eq:u_nom} on the same plans without estimation or filtering. In the Aperture Swap, the nominal reference keeps the arms $\SI{0.5219}{m}$ apart but drives a forearm $\SI{0.0660}{m}$ through the panel. Filtering gives a minimum panel margin of $+\SI{0.0298}{m}$. In the Cyclic Hand-off, the nominal reference leaves only $\SI{0.0123}{m}$ of the required $\SI{0.240}{m}$ separation. The filter maintains separation across all six pairs (Fig.~\ref{fig:configs}(b)).

\textsc{cheng}'s estimation error is $1.16\times$ that of \textsc{gnn}/-- in the Aperture Swap and $2.28\times$ that in the Hand-off. \textsc{gnn}/-- also gives the smallest worst-agent terminal error in the Hand-off, $\SI{0.011}{rad}$. The Aperture Swap shows a different trade-off, since \textsc{cheng} has the smallest terminal error, $\SI{0.056}{rad}$, despite that larger estimation error, which is consistent with the inverse-inertia weighting in \eqref{eq:ess}. It reaches that error with the smallest body margin in the setting, so its accuracy comes at reduced clearance. But clearance alone does not establish task success. In the Hand-off, \textsc{none} has both the largest clearance and terminal error, consistent with drift from the planned path. The Inf.\ column counts mean infeasible QP steps. \textsc{gnn}/-- has the fewest in both settings, $0.2$ per run in the Aperture Swap where \textsc{cheng} has $12.8$. Safety at those steps is empirical because forward invariance assumes feasibility (Rem.~\ref{rem:feasibility}). Containment where an activation fails the proof's condition rests on the measured margins.
\vspace{-1em}
\subsection{Component Ablation}
\label{ssec:ladder}
\vspace{-0.3em}
\begin{table}[t]
\centering
\caption{Estimation ablations after the disturbance step at $t_{\mathrm{sw}}$. Mean, Fast, and Peak are per-joint errors $|\mathbf{d}-\hat{\mathbf{d}}|$ in \si{N.m}, Fast over the decile of fastest-changing residual. Recov.\ is the time in \si{s} to settle within $10\%$ of the step's excess. Base is the prior, wrapper the online stage with observer D, adaptive correction A, and feature blocks ego/rel of \eqref{eq:phi_blocks}. Proposed is \textsc{gnn} / D$+$A ego$+$rel. Mean and Recov.\ are mean$_{\pm\text{SE}}$, others seed means with SE below $1\%$. Inf.\ is as in Table~\ref{tab:closedloop}. Bold marks the best per column.}
\label{tab:ladder}
\scriptsize
\setlength{\tabcolsep}{2.2pt}
\begin{tabular}{llccccc}
\toprule
& Base / wrapper & Mean & Fast & Peak & Recov. & Inf. \\
\midrule
\multirow{6}{*}{Apert.}
 & \textsc{none} / D          & $0.1886_{\pm0.0002}$ & $0.7488$ & $3.802$ & $0.736_{\pm0.003}$ & $120.7$ \\
 & \textsc{none} / D$+$A rel  & $0.1163_{\pm0.0001}$ & $0.5839$ & $3.802$ & $0.235_{\pm0.013}$ & $123.4$ \\
 & \textsc{gpcca} / D$+$A     & $0.0985_{\pm0.0005}$ & $0.4250$ & $3.343$ & $0.422_{\pm0.034}$ & $14.6$ \\
 & \textsc{cheng} / D$+$A     & $\mathbf{0.0622}_{\pm0.0012}$ & $\mathbf{0.2428}$ & $3.242$ & $0.403_{\pm0.075}$ & $9.6$ \\
 & \textsc{gnn} / D           & $0.0920_{\pm0.0001}$ & $0.3995$ & $\mathbf{3.239}$ & $0.380_{\pm0.091}$ & $5.1$ \\
 & Proposed                   & $0.0633_{\pm0.0001}$ & $0.2612$ & $3.244$ & $\mathbf{0.064}_{\pm0.000}$ & $1.3$ \\
\cmidrule(lr){1-7}
\multirow{4}{*}{Hand-off}
 & \textsc{none} / D$+$A rel  & $0.2445_{\pm0.0001}$ & $1.2831$ & $4.092$ & $0.146_{\pm0.001}$ & $0.0$ \\
 & \textsc{gpcca} / D$+$A     & $0.1715_{\pm0.0004}$ & $0.8485$ & $3.399$ & $0.123_{\pm0.000}$ & $14.5$ \\
 & \textsc{cheng} / D$+$A     & $0.4824_{\pm0.0019}$ & $0.6222$ & $\mathbf{2.983}$ & $3.965_{\pm0.008}$ & $1.0$ \\
 & Proposed                   & $\mathbf{0.0986}_{\pm0.0001}$ & $\mathbf{0.4876}$ & $3.155$ & $\mathbf{0.064}_{\pm0.000}$ & $0.0$ \\
\bottomrule
\end{tabular}
\end{table}

Table~\ref{tab:ladder} applies a step in $c_e$ and $\kappa_w$ at $t_{\mathrm{sw}}$ to test the response to changing dynamics (Appendix~D). The frozen prior alone leaves a terminal residual, as Table~\ref{tab:closedloop} shows. The observer without the prior reduces error, but its mean error is $2.05\times$ that of the prior with observer (\textsc{gnn}/D), and its recovery takes $1.94\times$ as long. The prior supplies an immediate relational estimate, while the observer corrects its remaining error, as anticipated in Sec.~\ref{sec:phase2_gnn_ado_ma}.

The online relational correction does not fully replace the frozen prior. Without the prior, \textsc{none}/D$+$A rel has a higher error than every network row of Table~2 and about $123$ infeasible steps per Aperture Swap run. Equal block rates perform at least as well as the unequal rates tested, beyond seed noise in mean error, so the full method uses $\gamma_{\mathrm{rel}}=\gamma_{\mathrm{ego}}$ (Table~D.1 in Appendix~D). Dropping the relational block raises Hand-off error by $21\%$ (Table~D.1).

We choose the empirical margin $\bar d$ by checking whether the barrier tightening covers the realized estimation error on logged rows with nonzero gradient. Every margin in the calibration sweep, even $\bar d=0$, produced a safe trajectory, as face extension and pre-contact standoff supplied a geometric buffer (Appendices~A and~D). The smallest tested margin meeting the $1-\delta=95\%$ coverage target is $\bar d=1.5$, with $\delta=0.05$ as in \textsc{cheng}'s chance constraint. It covers $97.9\%$ of \textsc{gnn}/--'s nonzero-gradient rows, compared with $96.7\%$ for \textsc{cheng} (Table~D.2 in Appendix D). This empirical choice is not the analytic bound of \eqref{eq:dbar}: the tightening falls short on $2.1\%$ of those rows. Containment and separation nevertheless held on every seed, consistent with the shortfall bound in Appendix~G. For the full method, whose residual is up to $5.7\times$ smaller, the same margin leaves $0.13\%$ to $0.23\%$ of \emph{all logged rows} uncovered (Appendix~D). Without an uncertainty model, \textsc{none}/D and \textsc{none}/D$+$A rel clear the panel by only $16$ and $\SI{15}{mm}$ and incur about 120 infeasible steps per run (Table~D.3 in Appendix D).

The largest performance difference occurs in the four-agent setting. With two agents, \textsc{cheng}/D$+$A has $2\%$ lower mean error and $7\%$ lower fast-decile error than the proposed method, but takes $6.3\times$ as long to recover. In the Hand-off, \textsc{cheng} takes $\SI{3.97}{s}$ to recover, and one arm finishes $\SI{2.49}{rad}$ from its goal (Table~D.3 in Appendix D), while the proposed method brings all four arms to their goals. The settings also differ in workspace, plan, joint limits, and horizon. The result is therefore consistent with an effect of simultaneous coupling, but does not isolate the number of couplings as its cause.
\vspace{-0.5em}
\subsection{Allocation and Participation}
\label{ssec:partial}

We compare the fixed reciprocal weights with those reproducing the centralized solution, under the conditions of Rem.~\ref{rem:nu_star}. In the Aperture Swap, a single active row occurs rarely because panel rows are active whenever separation tightens. Where the condition holds, the required weight $\nu^\star_{ab}$ lies in $[1.79,2.08]$, outside the permitted share interval. In the Hand-off, it holds for two of six pairs. One has $\nu^\star_{ab}\in[0.46,0.63]$, close to the fixed half-share while the other has $\nu^\star_{ab}\in[-1.14,-0.50]$. The fixed split maintained separation but generally did not reproduce the centralized allocation. Among rows where at least one agent's share binds, the other share is slack in $82.5\%$ of cases, pooled across settings. The same split also leaves some local steps infeasible where the centralized program remains feasible, though Appendix~G records none for a graph-based row.

We then test partial participation in the Hand-off, relaxing the bilateral-compliance premise of Thm.~\ref{thm:reciprocal}. One arm follows its nominal law without an estimate or safety filter. Its neighbors, told offline which arm deviates, take the full share $\nu_{ab}=1$ using \eqref{eq:local_reciprocal_uninformed}, which requires relative state and a bound $\bar a_b$ on that arm's acceleration. Separation held on every seed for each tested $\bar a_b\in\{0,6,12,22\}$, with no infeasible step and worst-case clearance rose with $\bar a_b$ (Table~D.4 in Appendix D). The added caution degrades the task performance. At $\bar a_b=22$, the largest observed nominal acceleration norm, the compliant arm crossed by the deviator climbs toward the ceiling. Its containment margin falls from $+0.48$ to $+\SI{0.13}{m}$, and it ends $\SI{2.36}{rad}$ short of its goal. Both barriers remained non-negative in these runs. The formal fallback guarantee requires $\bar a_b\ge\lVert\ddot{\mathbf q}_b\rVert_2$, so outcomes at smaller choices, including zero, are empirical.
\vspace{-0.9em}
\subsection{Fleet Size and Cost}
\label{ssec:scaling}

Fleet Scaling evaluates estimation in free space on a waypoint plan different from training (Appendix~E), with the network refitted at each $M$. On this plan, \textsc{cheng}'s error is $2.05$, $2.14$ and $2.79\times$ the network's at $M=2,4,6$. The network's error falls from $1.258$ to $1.031$, while both GPs stay between $1.79$ and $3.26$. With one fit per setting, this is an observed trend, not an estimated scaling rate. Reusing the unrefitted $M=2$ network degrades it at $M=6$ ($6.98$), and on the training plan the ordering reverses (Appendix~E). Timed on one vCPU of a $\SI{2.1}{GHz}$ Xeon with single-threaded libraries, a network query costs about as much as \textsc{cheng}, so we claim no latency advantage. A full control step takes $3.1$ to $\SI{3.9}{ms}$ per agent, $1.0$ to $1.3\times$ the $\SI{3}{ms}$ period in Python, mostly for finite-difference barrier rows. It grows with $|\mathcal N_a|$, not with the training-set size.

\vspace{-0.8em}

\section{Conclusion}
\label{sec:conclusion}

We address whole-body safety for manipulators in a confined, non-convex workspace. Reciprocal weights fixed before deployment assign each arm a share of pairwise separation, and bilateral compliance preserves separation (Thm.~\ref{thm:reciprocal}). A frozen graph prior and an online momentum observer supply each agent's safety filter with a disturbance estimate and a bound on its error. All agents stayed contained and separated across ten seeds in both configurations, including a four-arm hand-off whose unfiltered reference fell far below the required clearance, and separation held even with one arm unfiltered. However, the saturation makes the containment metric nearly flat over broad regions and steep between them, so a row can activate far from contact with the metric already falling faster than the barrier condition permits. Future work will address recursive feasibility of the decomposition, detection of non-participating neighbors, and online share allocation with provable incentives.

\bibliographystyle{ACM-Reference-Format}
\bibliography{sample}

\appendix
\counterwithin{equation}{section}
\counterwithin{table}{section}
\counterwithin{remark}{section}
\section*{Overview of the Appendices}

These appendices contain the proofs omitted from the paper, extensions of its results, the remaining experimental parameters, and further measurements.

\paragraph{Which parts of the paper and how they are supported in these appendices.}
\begin{description}
\item[Sec.~4.3.] The proofs of Proposition~4.1 and Lemma~4.2, a version of (14) valid from initialization (Corollary~\ref{cor:global_bound}), and a fleet-level closure that replaces the reachable set of Assumption~1 by a fixed compact set and is uniform in $M$ (Proposition~\ref{prop:fleet_closure}) are in Appendix~\ref{app:estimator_proofs}.
\item[Sec.~5.1.] The proof of Proposition~5.1, error bounds for the regularized crossing point (16), the construction of the in-face test, and a containment result without the saturation hypothesis (Proposition~\ref{prop:no_saturation}) are in Appendix~\ref{app:containment_proofs}.
\item[Secs.~5.3 and~5.4.] The full proof of Corollary~5.3 is in Appendix~\ref{app:containment_proofs}. The closed form of the centralized weight $\nu^\star_{ab}$ behind Remark~3 is in Appendix~\ref{app:nu_star}. Mismatched copies of (22), sampled enforcement and incomplete coverage of the estimation error are treated as bounded shortfalls of (20) in Appendix~\ref{app:degradation}, which also examines the activation condition of Corollary~5.3 (Remark~\ref{rem:activation}). When the fixed split is an equilibrium, stated informally in Sec.~2, is characterized in Appendix~\ref{app:equilibrium}. When decomposing costs feasibility, and what the fallback does on an infeasible step, both behind Remark~4, are in Appendices~\ref{app:split_feasibility} and~\ref{app:braking}.
\item[Sec.~6.] The remaining parameters, workspace, plans and training recipe, the ablation rows cut from Table~2, the calibration of $\bar d$ used in Sec.~6.2, the margins behind Table~2, and the partial-participation runs of Sec.~6.3 are in Appendix~\ref{app:parameters}. The timing and Fleet Scaling results of Sec.~6.4 are documented in Appendix~\ref{app:timing}. The choice of $\alpha_\psi$ and the face extension, and the property that carries containment in closed loop, are in Appendix~\ref{app:containment_proofs}. The centralized-allocation data of Sec.~6.3 are in Appendix~\ref{app:nu_star}, with the equilibrium and feasibility counts in Appendices~\ref{app:equilibrium} and~\ref{app:split_feasibility}.
\end{description}

\paragraph{Structure of the appendices.} Appendix~\ref{app:containment_proofs} proves Proposition~5.1 and Corollary~5.3, bounds the error of the regularized crossing point, and records how the aperture panel and the face extension are enforced in the experiments. It then proves Proposition~\ref{prop:no_saturation}, which replaces the saturation hypothesis of Proposition~5.1 by a transversality condition, and replays the runs of Table~1 to show that this is the property that carries containment near the boundary. Appendix~\ref{app:estimator_proofs} proves Proposition~4.1 and Lemma~4.2, gives an estimation bound valid from initialization, and proves the fleet-level closure of Proposition~\ref{prop:fleet_closure}. Remark~\ref{rem:fleet_conservatism} explains why that bound certifies the logic of the argument rather than the margin used in the experiments. Appendix~\ref{app:nu_star} derives the weight that would reproduce the centralized allocation from the KKT conditions, states the two conditions under which a fixed split can match it, and reports where they hold in the experiments. Appendix~\ref{app:parameters} lists the remaining experimental parameters, the workspace and plans, the implementation of the correction and of the infeasibility fallback, and the training recipe, and reports the ablation, calibration, margin and partial-participation tables. Appendix~\ref{app:timing} documents the machine, software and timing instrumentation, and the setup and protocols of the Fleet Scaling study. Appendix~\ref{app:braking} bounds the joint velocity under the braking fallback used on infeasible steps, which certifies no safety. Appendix~\ref{app:split_guarantees} bounds how far a barrier can dip when its condition holds only up to a shortfall, characterizes when the fixed split is a generalized Nash equilibrium, and states exactly when splitting a shared row costs feasibility, with an accounting of every infeasible step in the experiments.

\paragraph{Hypotheses checked rather than guaranteed.} Where a result rests on a hypothesis that the experiments check rather than guarantee, the appendices report the check: saturation and transversality in Appendix~\ref{app:containment_proofs}, the activation condition after Remark~\ref{rem:activation}, and coverage of the estimation error in Appendices~\ref{app:parameters} and~\ref{app:degradation}.

\paragraph{Conventions.} Every reference to the main paper is marked as such where it appears, for example (21) in the paper, Theorem~5.2 in the paper or reference~[9] in the paper. Objects defined in the appendices carry their appendix letter, such as Proposition~\ref{prop:no_saturation}, Remark~\ref{rem:activation} or Table~\ref{tab:ladder_margins}.

\section{Proofs for Section 5}
\label{app:containment_proofs}

This appendix supports Sec.~5.1 and Corollary~5.3 in the paper. Appendix~\ref{app:proof_prop51} proves Proposition~5.1 in the paper. Appendix~\ref{app:reg_error} bounds the error of the regularized crossing point (16) in the paper. Appendices~\ref{app:thin_obstacles} to~\ref{app:face_extension} explain how the aperture panel is modeled and how the metric is enforced in the experiments, including the face extension. Appendix~\ref{app:closed_loop_safety} shows from the logged runs that the saturation hypothesis of Proposition~5.1 in the paper fails where rows bind, and Appendix~\ref{app:no_saturation_sec} proves Proposition~\ref{prop:no_saturation}, which replaces that hypothesis by a transversality condition. Appendix~\ref{app:proof_cor53} proves Corollary~5.3 in the paper.

\subsection{Proof of Proposition 5.1}
\label{app:proof_prop51}

\begin{proof}[Proof of Proposition~5.1]
(i) If both components are at most $-(1-\epsilon_{\mathrm{sat}})$ then $h_{ik}^{\mathrm{wall}} \le c-2+2\epsilon_{\mathrm{sat}}<0$, as $\epsilon_{\mathrm{sat}}<(2-c)/2$. If exactly one is at least $1-\epsilon_{\mathrm{sat}}$, the other exceeding $-1$ gives $h_{ik}^{\mathrm{wall}} \ge c-\epsilon_{\mathrm{sat}}>0$, since $\epsilon_{\mathrm{sat}}<c$. If both are, $h_{ik}^{\mathrm{wall}} \ge c+2-2\epsilon_{\mathrm{sat}}>0$. (ii) By part (i), positivity excludes $h_{1ik}<0$ and $h_{2ik}<0$ together, which is exactly $\mathbf{l}_i \cap F_k \ne \emptyset$. Since $\partial\mathcal{P} = \bigcup_k F_k$, no link meets the boundary. Each $\mathbf{l}_i(t)$ is connected and moves continuously, so it cannot leave $\mathcal{P}$ without meeting $\partial\mathcal{P}$, and Assumption~2(iii) in the paper with $c<1$ starts it in the interior.
\end{proof}

\subsection{Regularized Crossing-Point Error}
\label{app:reg_error}

Sec.~5.1 in the paper takes the crossing point $\mathbf{p}_i - \frac{(\mathbf n_k^T\mathbf p_i - c_k)\,\mathrm{den}_{ik}}{\mathrm{den}_{ik}^2+s_{\mathrm{reg}}^2}(\mathbf p_i-\mathbf p_{i-1})$, $s_{\mathrm{reg}}>0$, in place of the true intersection $\mathbf{I}^{\mathrm{true}}_{ik}$, smooth in $\mathbf{q}$ everywhere and first-order exact when $|\mathrm{den}_{ik}|\gg s_{\mathrm{reg}}$. In the parallel case $\mathrm{den}_{ik}\to0$ it returns $\mathbf{p}_i$ continuously. This is benign: such a link does not straddle $H_k$, so it cannot be crossing $F_k$, and whatever $h_{2ik}$ reads cannot hide a crossing. Under the saturation hypothesis of Proposition~5.1(i) in the paper, $|h_{1ik}|\ge1-\epsilon_{\mathrm{sat}}$ and each factor of $h_{1ik}$ having modulus at most $1$ force each endpoint distance $d_i\triangleq\mathbf n_k^T\mathbf p_i-c_k$ to satisfy $|d_i|\ge\mu_1\triangleq\operatorname{artanh}(1-\epsilon_{\mathrm{sat}})/\alpha_\psi$, so a straddling link has $|\mathrm{den}_{ik}|=|d_i|+|d_{i-1}|\ge2\mu_1$, and the regularized crossing point obeys
\begin{equation}
\|\boldsymbol{\mathcal I}_{ik}-\mathbf I^{\mathrm{true}}_{ik}\|_2
\;\le\; \frac{L_i^2 s_{\mathrm{reg}}^2}{2\mu_1(4\mu_1^2+s_{\mathrm{reg}}^2)} \approx \frac{L_i^2 s_{\mathrm{reg}}^2}{8\mu_1^3},
\label{eq:reg_error}
\end{equation}
$L_i\triangleq\|\mathbf p_i-\mathbf p_{i-1}\|_2$, a quantified error rather than an unbounded approximation: Proposition~5.1(i) in the paper is stated for the true crossing point, and \eqref{eq:reg_error} says how much smaller $c_{2ik}$ (equivalently, how much larger the in-face margin) must be chosen to absorb using $\boldsymbol{\mathcal I}_{ik}$ in its place. Without the saturation hypothesis the same computation gives, for any straddling link,
\begin{equation}
\|\boldsymbol{\mathcal I}_{ik}-\mathbf I^{\mathrm{true}}_{ik}\|_2
=\frac{|d_i|\,s_{\mathrm{reg}}^2L_i}{|\mathrm{den}_{ik}|(\mathrm{den}_{ik}^2+s_{\mathrm{reg}}^2)}
\;\le\;\frac{L_i\,s_{\mathrm{reg}}^2}{\mathrm{den}_{ik}^2+s_{\mathrm{reg}}^2},
\label{eq:reg_error_general}
\end{equation}
since $|d_i|\le|\mathrm{den}_{ik}|$ when the endpoints straddle $H_k$.

\subsection{Scope: Thin Freestanding Obstacles}
\label{app:thin_obstacles}

The straddle test detects a centerline crossing of $H_k$, not proximity to a face, so no choice of $\alpha_\psi$ lets it see a capsule that grazes a thin freestanding obstacle without ever crossing the obstacle's supporting plane (Remark~1 in the paper): shrinking the saturation layer $\mathcal{O}(1/\alpha_\psi)$ narrows the region where the metric is ambiguous but does not remove that gap. The remedy is geometric, not a sharper $\psi$: inflate the obstacle by the link radius and make it part of $\partial\mathcal{P}$, attached to the boundary so that reaching it requires crossing one of its faces. Sec.~6 in the paper does exactly this for the aperture panel, as Appendices~\ref{app:gated_enforced} and~\ref{app:face_extension} describe.

\subsection{The Gated Metric as Enforced in the Experiments}
\label{app:gated_enforced}

Every containment row in the experiments is the containment metric (17) in the paper, gated by $\psi$, with $\alpha_\psi=30$, $c=0.8$, $s_{\mathrm{reg}}=0.02$ and $c_{2ik}=J_k-1=3$, gradients by central differences. The admissible set $\mathcal{P}$ is the region the link centerlines may occupy: the box shrunk by $R_{\mathrm{link}}$, minus the aperture panel inflated by $R_{\mathrm{link}}$ into a slab. The panel spans floor to ceiling and meets the side wall, so the slab is part of $\partial\mathcal{P}$ and any violation must cross one of its three exposed faces. $\mathcal{P}$ is therefore a non-convex polyhedron, the setting of Assumption~2 and Proposition~5.1 in the paper, and the thin-obstacle gap of Remark~1 in the paper does not arise. Its boundary is enforced as nine rectangles: the three exposed slab faces and the six box faces. The floor, the ceiling and the wall at $x=\SI{1.60}{m}$, which the slab meets, are taken whole, including the area the slab covers. The true faces of $\mathcal{P}$ there are these rectangles minus the slab's footprint, so taking them whole is conservative: it can only reject more configurations. Proposition~5.1 in the paper and Proposition~\ref{prop:no_saturation} are unaffected, since replacing a face by a convex superset in the same plane only strengthens the condition that positivity excludes. Inflating the slab as a box contains the ball inflation, so a centerline in $\mathcal{P}$ keeps the capsule off the panel. Rows enter the program at $h_{ik}^{\mathrm{wall}}\le1.25$. The exact margins (capsule to wall, capsule to panel) are kept for measurement only, and these are what Table~1 in the paper and Table~\ref{tab:ladder_margins} report.

\subsection{Face Extension}
\label{app:face_extension}

Each face is enlarged by $\delta=\SI{0.10}{m}$ beyond its true edges. This is sound: crossing the true face implies crossing the enlarged one, so positivity of the enlarged metric still excludes $\mathbf{l}_i\cap F_k\neq\emptyset$ and the proof of Proposition~5.1 in the paper is unchanged. The cost is a margin of $\delta$ around the slab's free edge. It is necessary. Near a face's edges the in-face test $h_{2ik}$ does not saturate, and for a narrow face the centroid factor $\psi(d_{kj}(\mathbf{O}_{ik}))$ does not either, so a crossing point there can read $h_{2ik}>0$ and the metric can be positive at contact, the configuration that the hypothesis of Proposition~5.1(i) in the paper excludes. Threading the aperture drives trajectories into exactly that region. With $\alpha_\psi=10$ and no extension (Table~\ref{tab:gated_design}), the forearm entered the slab by up to $\SI{5.5}{cm}$ at $\bar d\ge1$ with only two infeasible steps, while the metric read $+0.43$: its crossing point lay $\SI{2}{cm}$ inside the edge of the $\SI{0.24}{m}$-wide end face, where neither in-face factor was near $1$. With $\alpha_\psi\delta=3$ the true edges sit in the saturated interior of the enlarged faces. $\alpha_\psi=30$, $\delta=\SI{0.10}{m}$ is safe at every $\bar d$ and, from $\bar d=1.5$, free of infeasible steps on the pilot seed. The setting $\alpha_\psi=50$, $\delta=\SI{0.06}{m}$ is also safe, but its steeper gradients leave $13$ to $55$ infeasible steps per run.

\subsection{What Carries Safety in Closed Loop}
\label{app:closed_loop_safety}

Over the ten Aperture Swap runs of the \textsc{gnn}/-- row of Table~1 in the paper (replayed, reproducing every run's logged margins exactly), $95.4\%$ of the gated rows entering the program have both components saturated ($|h_{1ik}|,|h_{2ik}|\ge0.95$), but none of the $549$ rows within $0.25$ of the metric's zero do. The metric itself stays positive (minimum $+0.040$). Safety near the boundary therefore does not come from the saturation hypothesis of Proposition~5.1 in the paper, which fails exactly where a row binds, but from the property stated after Proposition~5.1 in the paper: approaching a face, the far endpoint saturates and $h_{2ik}\to-1$, so the metric vanishes at endpoint distance $d^\star=\operatorname{artanh}(1-c)/\alpha_\psi=\SI{6.8}{mm}$, before contact with the enlarged face. On the Hand-off no containment row comes within $0.25$ of zero (minimum $+0.80$ on both the \textsc{gnn}/-- row of Table~1 and the Proposed row of Table~2 in the paper). Proposition~\ref{prop:no_saturation} below turns this observation into a sufficient condition for containment that uses no saturation of the straddle test.

\subsection{Containment without Saturation of the Straddle Test}
\label{app:no_saturation_sec}

Fix a face $F_k$ enlarged by $\delta$, with edges $j=1,\dots,J_k$, signed edge distances $d_{kj}$ (positive inward), centroid $\mathbf{O}_{ik}$ and $\rho_O\triangleq\min_j d_{kj}(\mathbf{O}_{ik})>0$. For $\rho\ge0$ write $F_k^{(\rho)}\triangleq\{\mathbf{x}:d_{kj}(\mathbf{x})\ge\rho\ \forall j\}$ for the points at least $\rho$ inside every enlarged edge, so the true face lies in $F_k^{(\delta)}$.

\begin{lemma}[In-face margin]
\label{lem:inface_margin}
Let $c_{2ik}=J_k-1$ and
\begin{equation}
J_k\tanh(\alpha_\psi\rho)\tanh(\alpha_\psi\rho_O)\;\ge\;
J_k-1+\operatorname{artanh}(c)/\alpha_\psi .
\label{eq:inface_condition}
\end{equation}
Then $h_{2ik}\le-c$ whenever $\boldsymbol{\mathcal I}_{ik}\in F_k^{(\rho)}$.
\end{lemma}

\begin{proof}
On $F_k^{(\rho)}$, each of the $J_k$ edge terms summed in $h_{2ik}$ (Sec.~5.1 in the paper) is at least the product of the two $\tanh$ factors in \eqref{eq:inface_condition}, so the sum is at least
\[
J_k\tanh(\alpha_\psi\rho)\tanh(\alpha_\psi\rho_O)
\;\ge\;J_k-1+\operatorname{artanh}(c)/\alpha_\psi .
\]
The argument of the outer $\psi$ is therefore at most $-\operatorname{artanh}(c)/\alpha_\psi$, and
\[
h_{2ik}\le\tanh\big(-\operatorname{artanh}c\big)=-c. \qedhere
\]
\end{proof}

\begin{proposition}[Containment without saturation]
\label{prop:no_saturation}
Let Assumption~2 in the paper hold with every face enlarged by $\delta$, let \eqref{eq:inface_condition} hold for some $\rho\in[0,\delta)$ on every face, and suppose (\emph{transversality}) that whenever $\mathbf{l}_i$ meets a true face $F_k$, $\operatorname{dist}(\boldsymbol{\mathcal I}_{ik},\mathbf{l}_i\cap F_k)\le\delta-\rho$. Then $h_{ik}^{\mathrm{wall}}(t)>0$ for all $i,k,t$ implies $\mathbf{l}_i(t)\subset\mathcal{P}$ for all $i,t$.
\end{proposition}

\begin{proof}
Suppose $\mathbf{l}_i$ meets $F_k$. Its endpoints then lie on opposite closed sides of $H_k$, so $h_{1ik}\le0$. Each $d_{kj}$ is $1$-Lipschitz, so transversality and $\mathbf{l}_i\cap F_k\subset F_k^{(\delta)}$ give $\boldsymbol{\mathcal I}_{ik}\in F_k^{(\rho)}$, and Lemma~\ref{lem:inface_margin} gives $h_{2ik}\le-c$. Hence $h_{ik}^{\mathrm{wall}}=c+h_{1ik}+h_{2ik}\le h_{1ik}\le0$, contradicting positivity. No link meets $\partial\mathcal{P}$, and the connectedness argument of Proposition~5.1 in the paper concludes.
\end{proof}

Unlike Proposition~5.1 in the paper, this needs no saturation of $h_{1ik}$, the component that fails to saturate at every binding row. For the parameters of Sec.~6 in the paper ($\alpha_\psi=30$, $c=0.8$, $J_k=4$, $\delta=\SI{0.10}{m}$, and $\rho_O\ge\SI{0.22}{m}$, the half-width of the narrowest enlarged face), \eqref{eq:inface_condition} holds for $\rho\ge\SI{0.033}{m}$, so crossing points up to $\SI{0.067}{m}$ from the true one still read $h_{2ik}\le-c$. By \eqref{eq:reg_error_general}, transversality then holds whenever $|\mathrm{den}_{ik}|\ge s_{\mathrm{reg}}\sqrt{L_i/(\delta-\rho)-1}=\SI{0.071}{m}$ at contact, i.e.\ whenever a link meets a face at more than about $4.5^\circ$ from parallel. It also holds exactly when the contact is at the distal endpoint $\mathbf{p}_i$, where $\boldsymbol{\mathcal I}_{ik}=\mathbf{p}_i$. On the $549$ containment rows within $0.25$ of zero in the ten Aperture Swap runs of the \textsc{gnn}/-- row of Table~1 in the paper, $|\mathrm{den}_{ik}|\ge\SI{0.680}{m}$, roughly ten times the $\SI{0.071}{m}$ that transversality requires, so the links approaching the boundary are far from parallel. All $549$ of those rows are agent~$1$'s forearm threading the gap, its near endpoint $7$ to $\SI{16}{mm}$ from the plane of the slab face at $y=0.75+R_{\mathrm{link}}$ and its crossing point in the face extension beyond the slab's free edge, its far endpoint $\SI{0.70}{m}$ inside. These binding rows are the extension's conservatism at work, the margin of $\delta$ around the slab's free edge that Appendix~\ref{app:face_extension} prices in, not proximity to the panel itself. On the full method of Table~2 in the paper the gated metric stays at or above $+0.378$ (Aperture Swap) and $+0.800$ (Hand-off), far from zero. Containment itself is shown by the exact margins of Table~\ref{tab:ladder_margins}. The metric's minimum arises the same way, agent~$1$'s forearm in the gap with its tip $\SI{21.5}{mm}$ from the extended face's plane, where the exact panel margin is still $\SI{0.135}{m}$. At each run's closest approach to the panel, agent~$2$'s forearm $\SI{30}{mm}$ from the slab face, the metric reads about $+0.51$ under both methods.

\begin{table}[h]
\centering
\caption{Choosing $\alpha_\psi$ and the face extension $\delta$, Aperture Swap, plant-noise seed $0$, $c=0.8$, otherwise as the \textsc{gnn}/-- row of Table~1 in the paper. Each cell is the exact panel margin in \si{m}, with the number of infeasible steps in parentheses. Negative values indicate penetration.}
\label{tab:gated_design}
\scriptsize
\setlength{\tabcolsep}{0.9pt}
\begin{tabular}{lcccc}
\toprule
Setting & $\bar d=0.5$ & $\bar d=1$ & $\bar d=1.5$ & $\bar d=2$ \\
\midrule
$\alpha_\psi{=}10$, $\delta{=}0$ & $+0.0302$ (2) & $-0.0547$ (2) & $-0.0449$ (2) & $-0.0406$ (2) \\
$\alpha_\psi{=}30$, $\delta{=}0.1$ & $+0.0173$ (12) & $+0.0250$ (3) & $+0.0299$ (0) & $+0.0338$ (0) \\
$\alpha_\psi{=}50$, $\delta{=}0.06$ & $+0.0118$ (55) & $+0.0185$ (34) & $+0.0223$ (25) & $+0.0246$ (13) \\
\bottomrule
\end{tabular}
\end{table}

\subsection{Proof of Corollary 5.3}
\label{app:proof_cor53}

\begin{proof}[Proof of Corollary~5.3]
Fix agent $a$ and a link--face pair $(i,k)$, and write $h=h^{\mathrm{wall}}_{a,ik}$, $\mathbf G=\mathbf G^{\mathrm{wall}}_{a,ik}$ and $\mathcal B=\mathcal B^{\mathrm{wall}}_{a,ik}$. The metric is smooth in $\mathbf q_a$ and $\ddot{\mathbf q}_a$ exists almost everywhere along closed-loop solutions, so $h$ is $C^1$ and $\dot h$ is absolutely continuous.

\emph{Step 1: an active row enforces the high-order condition.} Since $\dot h=\mathbf G\dot{\mathbf q}_a$, we have $\ddot h=\mathbf G\ddot{\mathbf q}_a+\dot{\mathbf G}\dot{\mathbf q}_a$, and by the definition of $\mathcal B$,
\[
\ddot h+\gamma_{12}\dot h+\gamma_\Pi h=\mathbf G\ddot{\mathbf q}_a+\mathcal B .
\]
By (1) in the paper, $\ddot{\mathbf q}_a=\mathbf M_a^{-1}\mathbf u_a+\mathbf a_{\mathrm{drift},a}+\mathbf M_a^{-1}(\mathbf d_a-\hat{\mathbf d}_a)$. The Cauchy--Schwarz inequality and Lemma~4.2 in the paper give $\mathbf G\mathbf M_a^{-1}(\mathbf d_a-\hat{\mathbf d}_a)\ge-\lVert\mathbf G\mathbf M_a^{-1}\rVert_2\bar d_a=-\Lambda^{\mathrm{wall}}_{a,ik}$. Hence, almost everywhere on any interval where $(i,k)\in\mathcal A^{\mathrm{wall}}_a(t)$,
\[
\ddot h+\gamma_{12}\dot h+\gamma_\Pi h
\;\ge\;\mathbf G\big(\mathbf M_a^{-1}\mathbf u_a+\mathbf a_{\mathrm{drift},a}\big)-\Lambda^{\mathrm{wall}}_{a,ik}+\mathcal B\;\ge\;0,
\]
the last inequality being (21) in the paper, which the applied input satisfies because the program is feasible.

\emph{Step 2: an active interval preserves positivity.} Let $(i,k)$ be active on $[t_0,t_1]$ with $h(t_0)>0$ and $\dot h(t_0)\ge-\gamma_1h(t_0)$. Then $\phi_1\triangleq\dot h+\gamma_1h$ satisfies $\dot\phi_1+\gamma_2\phi_1\ge0$ almost everywhere, so the comparison lemma gives $\phi_1(t)\ge e^{-\gamma_2(t-t_0)}\phi_1(t_0)\ge0$. Thus $\dot h\ge-\gamma_1h$ on $[t_0,t_1]$, and a second application gives $h(t)\ge e^{-\gamma_1(t-t_0)}h(t_0)>0$.

\emph{Step 3: switching of the active set.} Suppose $h(t^\ast)\le0$ for some $t^\ast>0$. If $h(s)\ge H_{\mathrm{ON}}$ for some $s\in[0,t^\ast]$, let $t_0$ be the largest such $s$; it exists by continuity, satisfies $t_0<t^\ast$, and has $h(t_0)=H_{\mathrm{ON}}>0$ with $h<H_{\mathrm{ON}}$ on $(t_0,t^\ast]$. Otherwise let $t_0=0$, so $h<H_{\mathrm{ON}}$ on $[0,t^\ast]$ and $h(0)>0$. In both cases the row is active on $[t_0,t^\ast]$ and enters the active set at $t_0$, so the activation hypothesis, which covers $t_0=0$, gives $\dot h(t_0)\ge-\gamma_1h(t_0)$. Step~2 then gives $h(t^\ast)>0$, a contradiction. Hence $h^{\mathrm{wall}}_{a,ik}(t)>0$ for all $t\ge0$ and all $a,i,k$.

\emph{Step 4: containment.} Strict positivity of every containment metric for all $t$ is the hypothesis of Proposition~5.1(ii) in the paper, under its saturation condition, or of Proposition~\ref{prop:no_saturation}, under its transversality condition. Either gives $\mathbf l_{a,i}(t)\subset\mathcal P$ for all $a$, $i$ and $t\ge0$.

\emph{Step 5: separation.} Fix agents $a,b$ and links $(i,j)$, and write $h=h^{\mathrm{inter}}_{ab,ij}$. By hypothesis, whenever $h\le H_{\mathrm{ON,I}}$, agent $a$ enforces (23) in the paper and agent $b$ enforces the mirror row, under the hypotheses of Theorem~5.2 in the paper. The dominance step in the proof of Theorem~5.2 in the paper replaces Step~1 and gives (20) in the paper for $h$ almost everywhere on every active interval. Steps~2 and~3, with $H_{\mathrm{ON,I}}$ in place of $H_{\mathrm{ON}}$ and non-strict inequalities, give $h(t)\ge0$ for all $t\ge0$, that is, $\lVert\bm\Delta_{ab,ij}\rVert_2\ge r_{ab,ij}$: links of different agents remain at least their combined capsule radii plus $d_{\mathrm{safe}}$ apart.
\end{proof}

\section{Proofs for Section 4.3}
\label{app:estimator_proofs}

This appendix supports Sec.~4.3 in the paper. Appendices~\ref{app:proof_prop41} to~\ref{app:proof_lem42} prove Proposition~4.1 and Lemma~4.2 in the paper and give a settling time that does not depend on the initial parameters. Appendix~\ref{app:init_bound} extends (14) in the paper to hold from initialization and uses it to supply the hypothesis of Proposition~4.1 in the paper. Appendix~\ref{app:fleet_closure_sec} replaces the reachable set of Assumption~1 in the paper by a set fixed before deployment, proves a fleet-level closure whose bound is uniform in $M$ (Proposition~\ref{prop:fleet_closure}), and discusses what that costs.

\subsection{Proof of Proposition 4.1}
\label{app:proof_prop41}

\begin{proof}[Proof of Proposition~4.1]
The blocks are decoupled in (13) in the paper, so argue per block. With $V_\bullet = \lVert\bm{\Theta}_{\bullet,a}\rVert_F^2/2\gamma_\bullet$, Cauchy-Schwarz and $\lVert\bm{\phi}_\bullet\rVert_2\le1$ bound the indefinite term of $\dot V_\bullet$ by $(\bar r/\sqrt2)\lVert\bm{\Theta}_{\bullet,a}\rVert_F$ against $-\sigma_\bullet\lVert\bm{\Theta}_{\bullet,a}\rVert_F^2$, so $\dot V_\bullet<0$ outside the ball of radius $\rho:=\bar r/(\sqrt2\sigma_\bullet)$, which is forward invariant. Outside any strictly larger ball of radius $\rho'>\rho$, $\dot V_\bullet$ is bounded away from zero, so that ball is entered in finite time. The ball of radius $\rho$ itself is guaranteed to be approached only as $t\to\infty$, which is the $\limsup$ in the statement. The element-wise saturation is a projection onto a box containing the origin, so it never increases $\lVert\bm{\Theta}_{\bullet,a}\rVert_F$ and the bound on $\dot V_\bullet$ holds throughout. With $\bm{\Theta}_{\bullet,a}(0)=\mathbf 0$, the trajectory starts in the ball of radius $\rho$ and stays there, and since $\rho<\bar\Theta_{\mathrm{sat}}$ the saturation never acts.

The finite time in the statement is explicit. Fix $\rho'>\rho$. The function $g(x)=(\bar r/\sqrt2)x-\sigma_\bullet x^2$ bounding $\dot V_\bullet$ is decreasing for $x>\bar r/(2\sqrt2\sigma_\bullet)$, so on $\lVert\bm{\Theta}_{\bullet,a}\rVert_F\ge\rho'$ it gives $\dot V_\bullet\le g(\rho')=-\rho'(\sigma_\bullet\rho'-\bar r/\sqrt2) \triangleq-\kappa<0$. Since $V_\bullet=\rho'^2/2\gamma_\bullet$ on the boundary of the ball of radius $\rho'$,
\begin{equation}
T\;\le\;\max\Big\{0,\;\frac{\lVert\bm{\Theta}_{\bullet,a}(0)\rVert_F^2-\rho'^2}{2\gamma_\bullet\kappa}\Big\},
\label{eq:T_explicit}
\end{equation}
and that ball is forward invariant because $\dot V_\bullet<0$ on its boundary.
\end{proof}

\subsection{A Settling Time Independent of the Initial Parameters}
\label{app:settling}

The dependence of \eqref{eq:T_explicit} on $\bm{\Theta}_{\bullet,a}(0)$ is removed by the saturation. With $\bm{\Theta}_{\bullet,a}\in\mathbb{R}^{n_a\times D}$, every trajectory lies in the box $[-\bar\Theta_{\mathrm{sat}},\bar\Theta_{\mathrm{sat}}]^{n_a\times D}$ once the saturation has acted, so $\lVert\bm{\Theta}_{\bullet,a}\rVert_F\le\Theta_{\mathrm{box}}\triangleq\sqrt{n_aD}\,\bar\Theta_{\mathrm{sat}}$, and projection onto a convex set containing the origin never increases $\lVert\cdot\rVert_F$, so it cannot slow the decrease above. Hence, for every initial condition in the box,
\[
T\;\le\;\max\Big\{0,\;\frac{n_aD\,\bar\Theta_{\mathrm{sat}}^2-\rho'^2}{2\gamma_\bullet\,\rho'\,(\sigma_\bullet\rho'-\bar r/\sqrt2)}\Big\},
\]
a bound fixed by the gains, $\bar r$ and $\bar\Theta_{\mathrm{sat}}$ alone. With $\bm{\Theta}_{\bullet,a}(0)=\mathbf{0}$, the initialization of Sec.~6 in the paper, the trajectory starts inside every such ball and $T=0$.

\subsection{Proof of Lemma 4.2}
\label{app:proof_lem42}

\begin{proof}[Proof of Lemma~4.2]
With $\tilde{\bm\Theta}_a=\bm\Theta_a-\bm\Theta^\star_a$, (11) and (12) in the paper give $\dot{\tilde{\bm\rho}}_a=\bm\varepsilon_a-\tilde{\bm\Theta}_a\bm\phi_a-k\tilde{\bm\rho}_a-k\mathbf n_a=\mathbf d_a-\hat{\mathbf d}_a$, so the estimation error is the momentum-error rate. Write $\tilde{\bm\Theta}_a\bm\phi_a=\tfrac{1}{\sqrt2}\sum_\bullet\tilde{\bm\Theta}_{\bullet,a}\bm\phi_\bullet$. Then
\[
\tfrac{d}{dt}\tfrac12\lVert\tilde{\bm\rho}_a\rVert_2^2
=-k\lVert\tilde{\bm\rho}_a\rVert_2^2+\tilde{\bm\rho}_a^\top(\bm\varepsilon_a-k\mathbf n_a)
-\tfrac{1}{\sqrt2}\textstyle\sum_\bullet\tilde{\bm\rho}_a^\top\tilde{\bm\Theta}_{\bullet,a}\bm\phi_\bullet .
\]
By (13) in the paper with $\hat{\mathbf d}_{\mathrm{res},a}=k(\tilde{\bm\rho}_a+\mathbf n_a)$,
\[
\tfrac{d}{dt}\tfrac{1}{2k\gamma_\bullet}\lVert\tilde{\bm\Theta}_{\bullet,a}\rVert_F^2
\le\tfrac{1}{\sqrt2}(\tilde{\bm\rho}_a+\mathbf n_a)^\top\tilde{\bm\Theta}_{\bullet,a}\bm\phi_\bullet
-\tfrac{\sigma_\bullet}{k}\langle\tilde{\bm\Theta}_{\bullet,a},\tilde{\bm\Theta}_{\bullet,a}+\bm\Theta^\star_{\bullet,a}\rangle ,
\]
where the inequality accounts for the saturation, a projection onto a box that contains $\bm\Theta^\star_{\bullet,a}$ by Assumption~1 in the paper and therefore never increases $\lVert\tilde{\bm\Theta}_{\bullet,a}\rVert_F$. The terms $\tilde{\bm\rho}_a^\top\tilde{\bm\Theta}_{\bullet,a}\bm\phi_\bullet$ cancel block by block, so no relation between $\gamma_\bullet$ and $k$ is needed. Young's inequality and $\lVert\bm\phi_\bullet\rVert_2\le1$ give $\tilde{\bm\rho}_a^\top(\bm\varepsilon_a-k\mathbf n_a)\le\tfrac k2\lVert\tilde{\bm\rho}_a\rVert_2^2+(\bar\varepsilon_a+k\bar n_a)^2/(2k)$, $\tfrac{1}{\sqrt2}\mathbf n_a^\top\tilde{\bm\Theta}_{\bullet,a}\bm\phi_\bullet\le\tfrac{\sigma_\bullet}{4k}\lVert\tilde{\bm\Theta}_{\bullet,a}\rVert_F^2+k\bar n_a^2/(2\sigma_\bullet)$, and $-\tfrac{\sigma_\bullet}{k}\langle\tilde{\bm\Theta}_{\bullet,a},\tilde{\bm\Theta}_{\bullet,a}+\bm\Theta^\star_{\bullet,a}\rangle\le-\tfrac{\sigma_\bullet}{2k}\lVert\tilde{\bm\Theta}_{\bullet,a}\rVert_F^2+\tfrac{\sigma_\bullet}{2k}\lVert\bm\Theta^\star_{\bullet,a}\rVert_F^2$. Summing, $\dot V_a\le-\tfrac k2\lVert\tilde{\bm\rho}_a\rVert_2^2-\sum_\bullet\tfrac{\sigma_\bullet}{4k}\lVert\tilde{\bm\Theta}_{\bullet,a}\rVert_F^2+c_a\le-\alpha_aV_a+c_a$, with $c_a=(\bar\varepsilon_a+k\bar n_a)^2/(2k)+k\bar n_a^2/\sigma_{\min}+\sum_\bullet\sigma_\bullet\lVert\bm\Theta^\star_{\bullet,a}\rVert_F^2/(2k)$ and $\sigma_{\min}=\min_\bullet\sigma_\bullet$, since the noise terms of the two blocks sum to at most $k\bar n_a^2/\sigma_{\min}$. The comparison lemma gives $V_a(t)\le e^{-\alpha_at}V_a(0)+(1-e^{-\alpha_at})c_a/\alpha_a$, so $\Omega_a$ is forward invariant and approached exponentially, and every strictly larger level set is reached in finite time. On $\Omega_a$, $\lVert\tilde{\bm\rho}_a\rVert_2\le\sqrt{2c_a/\alpha_a}$ and $\sum_\bullet\lVert\tilde{\bm\Theta}_{\bullet,a}\rVert_F^2\le2k\gamma_{\max}c_a/\alpha_a$, so
\begin{align*}
    \lVert\tilde{\bm\Theta}_a\bm\phi_a\rVert_2\le\tfrac1{\sqrt2}\sum_\bullet\lVert\tilde{\bm\Theta}_{\bullet,a}\rVert_F\le\sqrt{\gamma_{\max}k}\,\sqrt{2c_a/\alpha_a}.
    \end{align*}
Bounding $\dot{\tilde{\bm\rho}}_a$ termwise gives (14) in the paper.
\end{proof}

\subsection{A Bound Valid from Initialization}
\label{app:init_bound}

\begin{corollary}[Bound valid from initialization]
\label{cor:global_bound}
Let $\bm{\Theta}_a(0)=\mathbf{0}$ and $\bm{\eta}_a(0)=\mathbf{M}_a(\mathbf{q}_a(0))\dot{\mathbf{q}}_{m,a}(0)$. Then $\tilde{\bm{\rho}}_a(0)=-\mathbf{M}_a(\mathbf{q}_a(0))\bm{\nu}_a(0)$ and $\tilde{\bm{\Theta}}_{\bullet,a}(0)=-\bm{\Theta}^\star_{\bullet,a}$, so
\[
V_a(0)\le\tfrac12\bar n_a^2
+\tfrac{1}{2k}\textstyle\sum_\bullet\gamma_\bullet^{-1}\|\bm{\Theta}^\star_{\bullet,a}\|_F^2
\triangleq \bar V_a(0),
\]
a quantity fixed before deployment and independent of the trajectory. The comparison lemma then gives $V_a(t)\le\max\{\bar V_a(0),\,c_a/\alpha_a\}$ for all $t\ge0$, so (14) in the paper holds for every $t\ge0$ with $c_a/\alpha_a$ replaced by $\max\{\bar V_a(0),c_a/\alpha_a\}$ under the radical, rather than only after $\Omega_a$ is reached. This is the initialization used in every experiment of Sec.~6 in the paper.
\end{corollary}

Lemma~4.2 in the paper, whose proof does not use Proposition~4.1 in the paper, also supplies that proposition's hypothesis: by Corollary~\ref{cor:global_bound}, for all $t\ge0$,
\[
\begin{aligned}
\lVert\hat{\mathbf{d}}_{\mathrm{res},a}\rVert_2&=k\lVert\tilde{\bm{\rho}}_a+\mathbf{n}_a\rVert_2\\
&\le k\big(\sqrt{2\max\{\bar V_a(0),\,c_a/\alpha_a\}}+\bar n_a\big)\triangleq\bar r.
\end{aligned}
\]
With the gains of Appendix~\ref{app:parameters} ($k=15$, $\sigma_\bullet=0.5$, $\bar\Theta_{\mathrm{sat}}=50$), Proposition~4.1 in the paper requires
\[
\sqrt{2\max\{\bar V_a(0),c_a/\alpha_a\}}+\bar n_a<2.36 .
\]
Here $\bar V_a(0)$ contains $\lVert\bm{\Theta}^\star\rVert_F$ and $c_a$ also $\bar\varepsilon_a$, neither of which we compute, so, like (14) in the paper (Remark~\ref{rem:fleet_conservatism}), the proposition is not instantiated at these gains.

\begin{remark}
\label{rem:fleet_interconnection}
Enlarging the basis lowers $\bar{\varepsilon}_a$ but raises the leakage bias $\sum_\bullet\sigma_\bullet\|\boldsymbol{\Theta}^\star_{\bullet,a}\|_F^2/2k$, so improving $\bar{d}_a$ may require a block-wise choice of $\sigma_\bullet$, and $\alpha_a$ is set by the slower block. Lemma~4.2 in the paper is also stated on the reachable set $\mathcal{X}_a$ of Assumption~1 in the paper, which depends on neighbor motion generated under the neighbors' own estimates, and Corollary~5.3 in the paper in turn assumes the bound that Lemma~4.2 in the paper supplies only on that set. Proposition~\ref{prop:fleet_closure} removes both dependences by a continuation argument over a fixed compact set, at the price of a worst-case $\bar{\varepsilon}_a$. A less conservative fleet bound, evaluated on the reachable set, would need a small-gain condition relating the coupling gain, the in-degree of $\mathcal{G}_A$ and $\gamma_{\mathrm{rel}}$ to the observer bandwidth $k$, which we do not establish. Slowing the relational block would be the natural way to keep that loop slow, and Sec.~6.2 in the paper finds it costs accuracy to do so.
\end{remark}

\subsection{Fleet-Level Closure over a Fixed Set}
\label{app:fleet_closure_sec}

Write $\bar d_a(\bar\varepsilon,\bm{\Theta}^\star)$ for the right side of (14) in the paper, with $c_a/\alpha_a$ replaced by $\max\{\bar V_a(0),c_a/\alpha_a\}$ as in Corollary~\ref{cor:global_bound}, viewed as a function of the representation-error bound and of the target it is measured against. For $\varpi\ge0$ let $\mathcal{K}^\varpi$ be the set of fleet states in which every containment metric, every separation metric and every joint position and velocity row function of every agent is at least $-\varpi$, each in its own units. Each is continuous in the fleet state, so $\mathcal{K}^\varpi$ is closed. The joint limits bound the configurations and the velocity rows the velocities, so it is compact, and $\mathcal{K}^0\subset\operatorname{int}\mathcal{K}^\varpi$ for $\varpi>0$. For $\varpi<R_\Sigma^2$, the separation rows keep any two end-effectors, as points of distinct links, at least $\varrho_\varpi\triangleq\sqrt{R_\Sigma^2-\varpi}>0$ apart. Disjoint balls of radius $\varrho_\varpi/2$ around the end-effectors within $r_{\mathrm{sense}}$ of agent $a$ then bound its number of neighbors by
\begin{equation}
\bar N\triangleq\big((2r_{\mathrm{sense}}+\varrho_\varpi)/\varrho_\varpi\big)^{3},
\label{eq:packing}
\end{equation}
independently of $M$. Define the worst-case representation error and the bound it yields,
\begin{equation}
\begin{aligned}
\bar\varepsilon_a^{\varpi}(\bm{\Theta}^\star)&\triangleq
\sup_{\mathcal{K}^\varpi}\big\|\mathbf{d}_a-\hat{\mathbf{d}}_{\mathrm{static},a}
-\bm{\Theta}^\star\bm{\phi}_a\big\|_2,\\
\bar d_a^{\,\varpi}&\triangleq\inf_{\bm{\Theta}^\star}
\bar d_a\big(\bar\varepsilon_a^{\varpi}(\bm{\Theta}^\star),\bm{\Theta}^\star\big),
\end{aligned}
\label{eq:eps_K}
\end{equation}
the supremum taken also over the process and measurement noise within their bounds and over previous torques within the limits (28) in the paper, and the infimum over $\lVert\bm{\Theta}^\star_\bullet\rVert_\infty\le\bar\Theta_{\mathrm{sat}}$.

\begin{proposition}[Fleet-level closure]
\label{prop:fleet_closure}
Fix $\varpi\in(0,R_\Sigma^2)$ and suppose the following. (i) Closed-loop solutions exist and are absolutely continuous, and every agent's program is feasible for all $t\ge0$. (ii) The disturbance has the structure (29) in the paper, and the process and velocity noise are bounded, $\lVert\bm{\epsilon}_a\rVert_2\le\bar\epsilon$ and $\lVert\mathbf{M}_a\bm{\nu}_a\rVert_2\le\bar n_a$. (iii) Every row of every agent's program, joint position and velocity rows included, is tightened with $\bar d_a^{\,\varpi}$ as in (21) and (23) in the paper. (iv) Every link pair of distinct agents whose separation metric is at or below its activation threshold belongs to a pair with $b\in\mathcal{N}_a(t)$. (v) Positivity of the containment metrics implies containment (Proposition~5.1 in the paper or Proposition~\ref{prop:no_saturation}), every interacting pair satisfies the hypotheses of Theorem~5.2 in the paper other than the disturbance bound, and every row satisfies the activation condition of Corollary~5.3 in the paper. (vi) The fleet starts in $\mathcal{K}^0$ with the initial conditions of Corollary~5.3 and Theorem~5.2 in the paper and of Corollary~\ref{cor:global_bound}. Then $\bar d_a^{\,\varpi}<\infty$, the fleet state stays in $\mathcal{K}^0$ for all $t\ge0$, so containment, separation and the joint limits hold for every agent, and $\lVert\mathbf{d}_a(t)-\hat{\mathbf{d}}_a(t)\rVert_2\le\bar d_a^{\,\varpi}$ for all $t\ge0$ and every $a$. Moreover, $\bar d_a^{\,\varpi}$ is bounded by a quantity that depends on the fleet only through $\bar N$ of \eqref{eq:packing}, hence uniformly in $M$.
\end{proposition}

\begin{proof}
Write $x(t)$ for the fleet state, all agents' joint positions and velocities, and call the containment, separation, joint-position and joint-velocity row functions of all agents the \emph{barrier functions}, so that $\mathcal K^\varpi$ is the set where every barrier function is at least $-\varpi$. By (i), $x$ is continuous and no step is infeasible, so every applied torque is a solution of an agent's program and lies in the box (28) in the paper.

\emph{Step 1: local dependence.} For agent $a$, the quantity inside the supremum of \eqref{eq:eps_K} depends only on agent $a$'s state, previous torque and noise, and on the state and previous torque of each $b\in\mathcal N_a(t)$. Indeed, $\mathbf d_a$ in (29) in the paper sums over $\mathcal N_a(t)$. The prior $\hat{\mathbf d}_{\mathrm{static},a}$ depends on $a$'s link nodes, on the edge descriptors $\mathbf e_{ba}$, and on the embeddings $\mathbf z_b$, each computed by (8) in the paper from $b$'s own link nodes alone. The basis $\bm\phi_a$ depends on $a$'s ego state and on $\mathbf e_{ba}$.

\emph{Step 2: neighbor count.} On $\mathcal K^\varpi$ every separation metric is at least $-\varpi$, so any two end-effectors of distinct agents are at least $\varrho_\varpi$ apart. The balls of radius $\varrho_\varpi/2$ around the end-effectors of the agents in $\mathcal N_a(t)$ are then disjoint and lie in the ball of radius $r_{\mathrm{sense}}+\varrho_\varpi/2$ around agent $a$'s end-effector, so comparing volumes gives $|\mathcal N_a(t)|\le\bar N$.

\emph{Step 3: finiteness.} Let $\mathcal L^\varpi$ be the set of local configurations consisting of agent $a$ and at most $\bar N$ neighbors, each with joint positions and velocities satisfying its own joint rows to within $\varpi$, end-effectors pairwise at least $\varrho_\varpi$ apart, the neighbors' end-effectors within $r_{\mathrm{sense}}$ of $a$'s, previous torques in the box (28) in the paper, and process and measurement noise within the bounds of (ii). For each neighbor count this set is compact. On it, the ego term of (29) in the paper is bounded by the joint position and velocity bounds, the noise by (ii), and each coupling term by $\kappa_w\lVert\mathbf v_b-\mathbf v_a\rVert_2\sqrt{n_a}$, since $\Delta\mathbf x_{ab}/r_{ab}$ is a unit vector, $e^{-r_{ab}/\ell}\le1$ and $r_{ab}\ge\varrho_\varpi>0$; the end-effector velocities are bounded because the joint velocities and Jacobians are. Hence $\mathbf d_a$ is bounded. The node features and the maps $\mathcal F_{\mathrm{fwd}}$, $\mathcal F_{\mathrm{bwd}}$, $\phi_{\mathrm{pool}}$ and $\phi_{\mathrm{inter}}$ are continuous on compact inputs, so each summand of (7) in the paper is bounded and their sum, with at most $\bar N$ terms, lies in a compact set; the regressor is continuous on the resulting compact set of inputs $\bm\zeta_{a,i}$, so $\hat{\mathbf d}_{\mathrm{static},a}$ is bounded. Neighbors entering or leaving $\mathcal N_a(t)$ make the prior discontinuous in the fleet state, but each of the finitely many neighbor counts gives a continuous map on a compact set, so the bound holds across all of them. Finally $\lVert\bm\phi_a\rVert_2\le1$ and every admissible $\bm\Theta^\star$ has bounded entries. Therefore
\[
\bar\varepsilon_{\mathcal L}(\bm\Theta^\star)\triangleq
\sup_{\mathcal L^\varpi}\big\lVert\mathbf d_a-\hat{\mathbf d}_{\mathrm{static},a}-\bm\Theta^\star\bm\phi_a\big\rVert_2<\infty .
\]
By Steps~1 and~2, the local configuration of agent $a$ at any fleet state in $\mathcal K^\varpi$ lies in $\mathcal L^\varpi$, so $\bar\varepsilon_a^{\varpi}(\bm\Theta^\star)\le\bar\varepsilon_{\mathcal L}(\bm\Theta^\star)$ for every fleet size $M$. Since $\bar V_a(0)$ and $c_a$ are finite for every admissible $\bm\Theta^\star$, so is $\bar d_a(\bar\varepsilon_a^{\varpi}(\bm\Theta^\star),\bm\Theta^\star)$, and hence $\bar d_a^{\,\varpi}<\infty$.

\emph{Step 4: estimation bound before exit.} Let $\tau\triangleq\inf\{t\ge0:x(t)\notin\mathcal K^\varpi\}$, with $\inf\emptyset=\infty$. By (vi), $x(0)\in\mathcal K^0\subset\operatorname{int}\mathcal K^\varpi$, so continuity gives $\tau>0$, and $x(t)\in\mathcal K^\varpi$ on $[0,\tau)$. Fix an admissible $\bm\Theta^\star$. On $[0,\tau)$ the representation error satisfies $\lVert\bm\varepsilon_a(t)\rVert_2\le\bar\varepsilon_a^{\varpi}(\bm\Theta^\star)$, which is Assumption~1 in the paper along the trajectory with $\bar\varepsilon_a=\bar\varepsilon_a^{\varpi}(\bm\Theta^\star)$. The proof of Lemma~4.2 in the paper uses Assumption~1 in the paper only through this pointwise bound, so it gives $\dot V_a\le-\alpha_aV_a+c_a$ on $[0,\tau)$, and Corollary~\ref{cor:global_bound}, whose initial conditions hold by (vi), gives $\lVert\mathbf d_a(t)-\hat{\mathbf d}_a(t)\rVert_2\le \bar d_a(\bar\varepsilon_a^{\varpi}(\bm\Theta^\star),\bm\Theta^\star)$ on $[0,\tau)$. The left side does not depend on $\bm\Theta^\star$, so taking the infimum over admissible $\bm\Theta^\star$ gives $\lVert\mathbf d_a(t)-\hat{\mathbf d}_a(t)\rVert_2\le\bar d_a^{\,\varpi}$ on $[0,\tau)$, for every agent.

\emph{Step 5: barrier functions before exit.} On $[0,\tau)$ every disturbance bound therefore holds with exactly the tightening of (iii). Together with feasibility (i), the coverage condition (iv), the hypotheses (v), and the initial conditions (vi), the proof of Corollary~5.3 in the paper, given in Appendix~\ref{app:containment_proofs}, applies on every interval $[0,t^\ast]$ with $t^\ast<\tau$. It keeps every containment metric positive and every separation metric of a pair at or below its threshold non-negative, and pairs above their thresholds are positive by definition. The joint rows are single-agent rows of the same form as (21) in the paper and are always in the program. For the joint-position rows, of relative degree two, Steps~1 and~2 of that proof apply verbatim. For the joint-velocity rows, of relative degree one, the same dominance step gives $\dot h+\gamma_vh\ge0$ with the gain $\gamma_v$ of Appendix~\ref{app:parameters}, and one application of the comparison lemma gives $h(t)\ge e^{-\gamma_vt}h(0)\ge0$. Hence every barrier function is non-negative and $x(t)\in\mathcal K^0$ on $[0,\tau)$.

\emph{Step 6: no exit.} Suppose $\tau<\infty$. Since $\mathcal K^0$ is closed and $x$ is continuous, Step~5 gives $x(\tau)\in\mathcal K^0\subset\operatorname{int}\mathcal K^\varpi$, so $x(t)\in\mathcal K^\varpi$ on some $[\tau,\tau+\eta)$ with $\eta>0$. Then $x(t)\in\mathcal K^\varpi$ on $[0,\tau+\eta)$, contradicting the definition of $\tau$. Hence $\tau=\infty$, and Steps~4 and~5 hold for all $t\ge0$. The containment metrics stay positive, so (v) gives containment; the separation and joint-row functions stay non-negative, which is separation and the joint limits; and the estimation bound holds for all $t\ge0$.

\emph{Step 7: uniformity in $M$.} By Step~3, $\bar\varepsilon_a^{\varpi}\le\bar\varepsilon_{\mathcal L}$, and $\mathcal L^\varpi$ involves only agent $a$, at most $\bar N$ neighbors and bounds that do not depend on $M$. Replacing $\bar\varepsilon_a^{\varpi}$ by $\bar\varepsilon_{\mathcal L}$ in \eqref{eq:eps_K} therefore gives a bound $\bar d_{\mathcal L}\ge\bar d_a^{\,\varpi}$ that depends on the fleet only through $\bar N$. Using $\bar d_{\mathcal L}$ as the tightening in (iii) leaves Steps~4 to~6 unchanged, since a larger tightening still dominates the estimation error.
\end{proof}

\begin{remark}[What the fixed set costs]
\label{rem:fleet_conservatism}
Proposition~\ref{prop:fleet_closure} replaces the reachable set of Assumption~1 in the paper by a set fixed before deployment, which closes the loop between the estimation bound and the safety guarantee without any condition on gains. The price is that \eqref{eq:eps_K} is a worst case over every admissible fleet state rather than over the states the closed loop visits. For the arms of Sec.~6 in the paper, the joint-speed limit of $\SI{2}{rad/s}$ alone allows an end-effector speed of $\SI{6.49}{m/s}$ and hence a coupling term of about $\SI{110}{N.m}$ per neighbor at the minimum separation, $92\%$ of $\tau_{\max}=\SI{120}{N.m}$, and $\SI{202}{N.m}$ after the $t_{\mathrm{sw}}$ step. Two neighbors or the stepped disturbance therefore exceed $\tau_{\max}$, so the worst case in \eqref{eq:eps_K} can be of the same order as the torque limits. The packing bound is similarly loose: with $R_\Sigma=\SI{0.24}{m}$ and $r_{\mathrm{sense}}=\SI{2}{m}$, \eqref{eq:packing} allows about $5.5\times10^{3}$ neighbors as $\varpi\to0$. The activation condition in hypothesis (v) also fails in our runs: the data following Remark~\ref{rem:activation} show that $23\%$ of containment-row activations violate it. Hence $\bar d_a^{\,\varpi}$ certifies the logic of the argument, not the tightening used in Sec.~6 in the paper, which is the empirical quantile of Sec.~6.2 in the paper.
\end{remark}

\section{Reciprocal Weights as a KKT Stationarity Match}
\label{app:nu_star}

This appendix gives the full derivation behind Remark~3 in the paper: the precise sense in which the fixed split $\nu_{ab}+\nu_{ba}=1$ reproduces a centralized allocation, and the two conditions under which it does not. Appendix~\ref{app:nu_star_derivation} derives, from KKT stationarity, the weight $\nu^\star_{ab}$ that would reproduce the centralized optimum. Appendix~\ref{app:nu_star_conditions} explains why a weight fixed offline matches it only under two conditions, and Appendix~\ref{app:nu_star_data} reports where those conditions hold in the experiments of Sec.~6 in the paper.

\subsection{The Weight That Matches the Centralized Optimum}
\label{app:nu_star_derivation}

Sec.~5.3 in the paper takes $a$ and $b$'s copies of $\mathcal{B}_{ab,ij}^{\mathrm{req}}$ of (22) in the paper to agree exactly. In practice each is computed from that agent's own noisy measurement of the shared relative velocity, so the two copies differ by the measurement mismatch. The summation of the two rows that Theorem~5.2 in the paper relies on then leaves a residual of that mismatch, which Corollary~\ref{cor:mismatch} of Appendix~\ref{app:split_guarantees} bounds.

Suppose $(i,j)$ is the only active pairwise row for both $a$ and $b$, with no containment row (21) in the paper and no torque bound (28) in the paper active for either agent, and compare the decomposed pair (25)--(28) in the paper against a centralized program minimizing $\tfrac12\|\mathbf{u}_a-\mathbf{u}_{\mathrm{nom},a}\|_2^2+ \tfrac12\|\mathbf{u}_b-\mathbf{u}_{\mathrm{nom},b}\|_2^2$ jointly over $(\mathbf{u}_a,\mathbf{u}_b)$ subject to the single undecomposed row obtained by summing (23) in the paper and its mirror. Stationarity in $\mathbf{u}_a$ is
\[
\mathbf{u}_a-\mathbf{u}_{\mathrm{nom},a}
= \lambda\,\big(\mathbf{M}_a^{-1}\big)^{\!\top}\big(\mathbf{G}_{a,ij}^{\mathrm{inter}}\big)^{\!\top}
\]
under the centralized program with multiplier $\lambda$, and the same equation with $\lambda$ replaced by $\lambda_a$ under the decomposed one, since $\nu_{ab}$ scales only the right side of (23) in the paper, not the term in $\mathbf{u}_a$. The two optima coincide, $\mathbf{u}_a=\mathbf{u}_a^\star$, exactly when $\lambda_a=\lambda$, i.e.\ when the fixed weight used online equals the share of $\mathcal{B}_{ab,ij}^{\mathrm{req}}$ that $a$'s row actually consumes at the centralized optimum,
\begin{equation}
    \label{eq:nu_star}
    \nu_{ab}^\star \;\triangleq\;
    \frac{\Lambda_{a,ij}^{\mathrm{inter}}
    - \mathbf{G}_{a,ij}^{\mathrm{inter}}\big(\mathbf{M}_a^{-1}\mathbf{u}_a^\star+\mathbf{a}_{\mathrm{drift},a}\big)}
    {\mathcal{B}_{ab,ij}^{\mathrm{req}}},
\end{equation}
with $\nu_{ba}^\star$ the mirror at $b$ and $\nu_{ab}^\star+\nu_{ba}^\star=1$ following from the two stationarity conditions summing back to the undecomposed row. Two conditions have to hold, though, for $\nu_{ab}=\nu_{ab}^\star$ fixed offline to mean anything.

\subsection{Two Conditions for a Fixed Weight}
\label{app:nu_star_conditions}

First, the single-active-row hypothesis above is a real restriction, not a technicality. Torque bounds and containment rows can conflict with a separation row (Appendix~\ref{app:split_feasibility}), and under any such conflict both programs pick up extra multiplier terms that \eqref{eq:nu_star} does not account for, so matching $\nu_{ab}^\star$ no longer recovers the centralized solution. Second, $\nu_{ab}^\star$ need not lie in $[0,1]$. Writing $R_a(\mathbf u_a)$ for the left side of (23) in the paper, as in Appendix~\ref{app:split_guarantees}, \eqref{eq:nu_star} reads $\nu_{ab}^\star=-R_a(\mathbf u_a^\star)/\mathcal{B}_{ab,ij}^{\mathrm{req}}$, and the tight undecomposed row gives $R_a(\mathbf u_a^\star)+R_b(\mathbf u_b^\star)=-\mathcal{B}_{ab,ij}^{\mathrm{req}}$. Both shares therefore lie in $[0,1]$ exactly when $R_a(\mathbf u_a^\star)$ and $R_b(\mathbf u_b^\star)$ have the same sign. The weight $\nu_{ab}^\star$ leaves $[0,1]$ when one agent's motion at the optimum works against the row while the other's compensates by more than the whole recovery term. This needs no second active constraint, so a weight fixed offline in $[0,1]$ (Sec.~5.3 in the paper) can be structurally unable to match $\nu_{ab}^\star$ even when the single-active-row hypothesis holds. Note also that ``active'' here means the undecomposed row holds with equality at $(\mathbf{u}_a^\star,\mathbf{u}_b^\star)$, a property of the centralized optimum that neither agent observes, and not $\mathcal{A}_{ab}^{\mathrm{inter}}(t)$'s threshold membership. The two need not coincide.

The two limitations connect. Because the product of the two agents' private feasible sets is in general a strict subset of the centralized feasible set (Remark~4 in the paper), the decomposed pair can be infeasible at inputs where the centralized program, and so $\nu_{ab}^\star$ itself, is still well defined. This appendix names the price of decomposing when the joint feasible set survives the split. Remark~4 in the paper names what happens when it does not, and Proposition~\ref{prop:split_feasibility} of Appendix~\ref{app:split_guarantees} says exactly when, for one shared row.

\subsection{Where the Conditions Hold in the Experiments}
\label{app:nu_star_data}

Solving the centralized program on both configurations of Sec.~6 in the paper shows that both restrictions bind: the single-active-row hypothesis rarely holds, and where it does, $\nu_{ab}^\star$ often lies outside $[0,1]$. The analysis replays the ten runs behind each configuration's \textsc{gnn}/-- row of Table~1 in the paper (same trained estimator and plant-noise seeds, with the replay reproducing every run's logged separation and panel margins exactly) and, at each step, checks every agent's decomposed program for rows holding with equality (slack below $10^{-6}$) and torques off their bounds. On the Aperture Swap the hypothesis almost never holds: over the ten runs ($73{,}320$ per-agent solves) the separation row enters a program $83{,}204$ times, is one agent's sole active row $272$ times and both agents' $58$ times ($29$ independent instances, $2$ or $3$ per run), all within $\SI{10}{ms}$ of $t=\SI{3.5}{s}$ and for the one pair, with $\nu_{ab}^\star\in[1.79,2.08]$, outside $[0,1]$ at every instance. For the rest of each run the panel's containment rows are active whenever separation tightens. On the Hand-off, the ten runs comprise $120{,}000$ per-agent QP solves ($M=4$ agents, $3000$ steps each). The inter-agent row is active for some pair $117{,}291$ times. Requiring it to be one agent's sole active row narrows that to $8103$ candidates, and requiring both agents of the pair to agree leaves $2406$ directed solves of the centralized program, none failing to converge. Dropping the mirror duplicate ($\nu_{ab}^\star$ and $\nu_{ba}^\star$ come from the same event) leaves $1203$ independent instances, $119$ to $122$ per run, all within $t\in[1.21,1.79]\,\mathrm{s}$ of the hand-off, and spanning two of the six conflicting pairs. One pair ($869$ instances) keeps $\nu_{ab}^\star$ in $[0.46,0.63]$, close to the fixed $\tfrac12$. The other ($334$ instances) keeps it in $[-1.14,-0.50]$, outside $[0,1]$ at every instance, which is the structural mismatch predicted above rather than a tuning error. As a check on the implementation, $|\nu_{ab}^\star+\nu_{ba}^\star-1|\le2\times10^{-12}$ on every instance of either configuration. The two agents' copies of $\mathcal{B}_{ab,ij}^{\mathrm{req}}$ agree exactly in these runs, but only because the simulation hands both the same relative state. The measurement-mismatch residual noted at the start of this appendix is not exercised here. Separation held on every seed in both cases. What a fixed offline weight approximates in this workspace is therefore not $\nu_{ab}^\star$, since the centralized optimum is characterized by more than the separation row almost everywhere, and the right characterization for the co-active regime is open.

\section{Remaining Experimental Parameters}
\label{app:parameters}

This appendix collects the experimental details not given in Sec.~6 in the paper and the tables behind Secs.~6.2 and~6.3 in the paper. Appendix~\ref{app:scalar_params} lists the scalar parameters and how each method tightens its rows. Appendices~\ref{app:workspace} to~\ref{app:arm_gains} give the workspace, the plans, and the arm, gains, limits and thresholds. Appendices~\ref{app:correction_impl} and~\ref{app:infeasibility_impl} describe the online correction and the infeasibility fallback as implemented, and Appendices~\ref{app:training} and~\ref{app:fitting} give the training data and how each estimator is fitted. Appendix~\ref{app:margins} reports the ablation, calibration, margin and partial-participation tables.

\subsection{Scalar Parameters and Tightening}
\label{app:scalar_params}

The opening paragraph of Sec.~6 in the paper gives the arm geometry and the disturbance model (29) in the paper. The remaining parameters, moved here to stay within the page budget, are as follows. The arm has a base yaw joint carrying no link length, followed by a shoulder and an elbow with links of length $L_1=L_2$, so its three joints drive only two links of nonzero length. The other scalar parameters are $d_{\mathrm{safe}}=0$, $\tau_{\max}=\SI{120}{N.m}$, $\Delta t=\SI{3}{ms}$, $\sigma_v=\SI{0.002}{rad/s}$, $\gamma_1=\gamma_2=8$ for both barrier families, $\nu_{ab}=\tfrac12$, and $\bar d=1.5$, chosen by the calibration of Sec.~6.2 in the paper rather than assumed. The correction's feature width is $D=32$ per block, so $\bm{\phi}_a\in\mathbb{R}^{64}$, gated at the sensing radius $r_{\mathrm{sense}}=\SI{2.0}{m}$ (not the $\bar r$ of Proposition~4.1 in the paper, an unrelated torque-scale bound). The constants of (29) in the paper are $c_e=5$, $\kappa_w=6$, $\ell=\SI{1.2}{m}$ and $\bm{\epsilon}_a\sim\mathcal{N}(\mathbf{0},0.05^2\mathbf{I})$, with the transient step of Sec.~6.2 in the paper taking $c_e\to9$, $\kappa_w\to11$ at $t_{\mathrm{sw}}$. With $\mathbf{W}\triangleq\mathbf{G}\mathbf{M}_a^{-1}$ the row's input gain, each method tightens its rows on its own terms. \textsc{cheng} tightens by a Gaussian confidence bound ($\delta=0.05$, Appendix~\ref{app:fitting}), \textsc{gpcca} tightens elementwise by $k_\delta\lvert\mathbf{W}\rvert\bm{\sigma}$ ($k_\delta=1.8$), and the proposed method tightens by $\lVert\mathbf{W}\rVert\bar d$. Table~1 in the paper therefore compares each method's own notion of a safe margin, not a shared one. The estimator trains on closed-loop rollouts of the CBF-QP with no estimator (the \textsc{none} configuration of Table~1 in the paper) rather than nominal ones. Both $\bm{\epsilon}_a$ and the velocity noise are Gaussian and hence unbounded, so the bounded disturbance of Sec.~3 in the paper and the bound $\bar n_a$ of Assumption~1 in the paper hold here only with high probability over the horizon, not almost surely. Sec.~6.2 in the paper accordingly treats the adopted $\bar d$ as a quantile rather than a bound.

\subsection{Workspace}
\label{app:workspace}

Walls are the planes the capsule surfaces must stay inside: $x\in[-0.67,1.60]$, $y\in[-0.97,2.47]$, $z\in[-0.20,1.92]$ (all in \si{m}) on the Aperture Swap, and $x,y\in[-0.82,2.62]$, $z\in[-0.20,1.92]$ on the Hand-off. The bases sit at $z=\SI{0.5}{m}$. The aperture panel lies in $y=\SI{0.75}{m}$, from its free edge at $x=\SI{0.94}{m}$ to the wall at $x=\SI{1.60}{m}$ and from floor to ceiling, so the gap $x<\SI{0.94}{m}$ is the only passage. Containment is enforced with the gated metric of Appendix~\ref{app:containment_proofs} ($\alpha_\psi=30$, $c=0.8$, $s_{\mathrm{reg}}=0.02$, faces extended by $\SI{0.10}{m}$) on the centerline region $\mathcal{P}$ (walls moved in, panel inflated, both by $R_{\mathrm{link}}$). The $\epsilon_{\mathrm{sat}}$ of Proposition~5.1(i) in the paper is an analysis quantity with no value to set.

\subsection{Waypoint Staging}
\label{app:staging}

Each agent's reference $\mathbf{q}_{d,a}(t)$ in (3) in the paper depends on time alone: between consecutive waypoints it follows a quintic that starts and ends at rest, and after the last waypoint it holds the goal. The state never feeds back into it, so an agent the filter holds back falls behind its reference rather than re-planning. On the Aperture Swap each agent has four waypoints: the start, a pose that threads the aperture, a pose just past it, and the goal. Agent~$1$ threads in a high lane over segments $0$--$2.2$, $2.2$--$4.4$ and $4.4$--$\SI{7.0}{s}$, and agent~$2$ in a low lane over $2.4$--$4.6$, $4.6$--$6.8$ and $6.8$--$\SI{9.4}{s}$. The second arm starts $\SI{2.4}{s}$ after the first, so both are in motion at once and the pairwise term of (29) in the paper is active, while their forearms thread the aperture in separate lanes. Agent~$1$'s forearm enters the gap at $\SI{3.2}{s}$ and stays there, since its goal lies through the aperture, and agent~$2$'s passes at $\SI{5.5}{s}$ and again from $\SI{7.6}{s}$, the lanes keeping the reference clearance above $\SI{0.52}{m}$. On the Hand-off each agent has only its start and goal, one $\SI{3.0}{s}$ segment, with agents~$1$ and~$3$ moving over $0$--$\SI{3.0}{s}$ and agents~$2$ and~$4$ over $0.35$--$\SI{3.35}{s}$. The $\SI{0.35}{s}$ offset breaks the four-fold symmetry of the hand-off. The opposite pairs reach the center at $1.50$ and $\SI{1.85}{s}$, but neighboring arms still meet: at $\SI{1.675}{s}$ the reference clearance falls to $\SI{0.0123}{m}$ against the required $\SI{0.24}{m}$ (Sec.~6.1 in the paper). Every method, and the unfiltered reference, runs these plans. The new-path protocol of Fleet Scaling uses a different one (Appendix~\ref{app:scaling_protocols}). The staging is task knowledge supplied offline, not part of the allocation.

\subsection{Arm, Gains, Limits and Thresholds}
\label{app:arm_gains}

Link masses $1.8$ and $\SI{1.2}{kg}$ with centers of mass at mid-link ($\SI{0.45}{m}$), base-yaw inertia $\SI{0.5}{kg.m^2}$ and link inertias $0.2$ and $\SI{0.1}{kg.m^2}$, $g=\SI{9.81}{m/s^2}$. PD gains $\mathbf{K}_p=100\,\mathbf{I}$, $\mathbf{K}_d=20\,\mathbf{I}$, viscous friction $\mathbf{K}_v=2\,\mathbf{I}$, observer gain $\mathbf{K}_{\mathrm{obs}}=15\,\mathbf{I}$. Joint position limits $|\mathbf{q}_a|\le(4,3,3)\,\mathrm{rad}$ on the Aperture Swap and $(6,3,3)\,\mathrm{rad}$ on the Hand-off, imposed at relative degree two with $\gamma_1,\gamma_2$ above. Joint speed $|\dot{\mathbf{q}}_a|\le\SI{2}{rad/s}$, imposed at relative degree one with gain $15$. Activation thresholds $H_{\mathrm{ON}}=1.25$ for the (dimensionless) containment rows and $H_{\mathrm{ON,I}}=\SI{0.5}{m^2}$ for separation rows (the separation metric has units of area). Containment gradients are central differences of step $10^{-6}$. Time-derivative terms of every barrier gradient use a forward difference of step $10^{-5}$ along $\dot{\mathbf{q}}_a$. The QP is solved by SLSQP (at most $60$ iterations, tolerance $10^{-9}$), and a step is counted infeasible when the returned input violates a row by more than $10^{-5}$. Horizons are $\SI{11}{s}$ (Aperture Swap) and $\SI{9}{s}$ (Hand-off), with the step of Table~2 in the paper at $t_{\mathrm{sw}}=\SI{5}{s}$.

\subsection{The Correction as Implemented}
\label{app:correction_impl}

Leakage $\sigma_{\mathrm{ego}}= \sigma_{\mathrm{rel}}=0.5$ and saturation $\bar\Theta_{\mathrm{sat}}=50$. The adopted rates $\gamma_{\mathrm{ego}}=\gamma_{\mathrm{rel}}=60$ are those of the Proposed rows of Table~2 in the paper and of the partial-participation runs of Sec.~6.3 in the paper (Table~\ref{tab:partial_supp}). Two sets of rows use $\gamma_{\mathrm{rel}}=6$ instead: the 2-scale rows of Table~\ref{tab:ladder_supp} and the \textsc{none}/D$+$A rel rows of Table~2 in the paper. Table~1 in the paper runs with the observer and the correction inactive. Both feature blocks are random Fourier maps with $D/2=16$ frequencies $\bm{\omega}\sim\mathcal{N}(\mathbf{0},\mathbf{I})$ and phases uniform on $[0,2\pi)$, each frequency contributing a cosine and a sine scaled by $\sqrt{2/D}$, so each block has unit norm exactly and each entry is bounded by $(D/2)^{-1/2}$. Inputs are scaled before projection, $\mathbf{q}_a/1.5$ and $\dot{\mathbf{q}}_a/2$ for the ego block, and the edge descriptor by $(1,1,1,2,2,2,1)$ for the relational block, whose gate is $w_g(r)=(1-(r/r_{\mathrm{sense}})^2)^2$ for $r<r_{\mathrm{sense}}$ and $0$ beyond. The unilateral row of Remark~2 in the paper uses $\bar a_b=6$ unless swept.

\subsection{Infeasibility Handling as Implemented}
\label{app:infeasibility_impl}

No slack variables are used. When a step is infeasible, the agent applies $\mathbf{u}_a=\mathbf{H}_{\mathrm{nom},a}-30\,\dot{\mathbf{q}}_a$ for that step, which leaves $\mathbf{M}_a\ddot{\mathbf{q}}_a=-30\,\dot{\mathbf{q}}_a+\mathbf{d}_a$. Appendix~\ref{app:braking} bounds this variant as well. Every infeasible step reported in Sec.~6 in the paper and Tables~\ref{tab:gated_design} and~\ref{tab:ladder_margins} was handled this way.

\subsection{Training Data}
\label{app:training}

Each estimator (proposed, \textsc{cheng}, \textsc{gpcca}) is fit once per configuration, not once per seed, on closed-loop rollouts of the CBF-QP with no estimator in the loop (Appendix~\ref{app:scalar_params}). Training states are logged every sixth control step ($\SI{18}{ms}$). Two rollouts per closed-loop configuration, with plant-noise seeds $0$ and $1$, give $1{,}222$ states on the Aperture Swap and $1{,}000$ on the Hand-off, and one rollout per Fleet Scaling cell gives $500$ (Appendix~\ref{app:scaling_setup}). Each fit uses $n=160$ states spaced evenly in time. The labels are the noise-free disturbance (29) in the paper plus Gaussian label noise of standard deviation $0.05$ per joint.

The one trained instance per configuration is reused across all ten plant-noise seeds of Table~1 in the paper. The ten seeds therefore vary plant and measurement noise at those fixed weights. They do not resample the training run, so the reported mean$_{\pm\text{SE}}$ says nothing about sensitivity to retraining. Seeds $0$ and $1$ also generate the training rollouts and seed $0$ the calibration runs. On the held-out seeds $2$ to $9$ alone no Safe or goal entry changes, margins move by at most $\SI{2.1}{mm}$ and mean errors by at most $2\%$, and every ordering is unchanged.

\subsection{Estimator Fitting}
\label{app:fitting}

The same fitting code serves Tables~1 and~2 in the paper and the Fleet Scaling study.

\subsubsection{Network}
The maps $\mathcal F_{\mathrm{fwd}}$, $\mathcal F_{\mathrm{bwd}}$ and $\phi_{\mathrm{inter}}$ of (5)--(7) in the paper are two-layer perceptrons with $32$ ReLU units and $16$-dimensional outputs, $\phi_{\mathrm{pool}}$ is one linear layer with ReLU, the backward recursion starts from the tip map $\mathbf m_{\mathrm{bwd},a,N_a}=\mathbf W_{\mathrm{leaf}}\mathbf h_{a,N_a}+\mathbf b_{\mathrm{leaf}}$ ($64$ weights), and the regressor's hidden layer has $32$ units. The network has $7{,}281$ learned weights, $1{,}697$ of them in the regressor. Each link node carries $(q/1.5,\ \dot q/2,\ u/60)$, the last term the applied torque, and the edge descriptor is standardized by its training mean and standard deviation. The network outputs one disturbance estimate per joint and is trained on the mean squared error over all agents and joints. We use Adam (learning rate $4\times10^{-3}$, PyTorch seed $0$), one minibatch of $128$ of the $160$ states per iteration, and at most $4{,}000$ iterations. Every $10$ iterations the full-set RMSE is evaluated: the learning rate is halved when it has not improved for four evaluations, and training stops after at least $250$ iterations once its relative improvement stays below $2\times10^{-4}$ for six consecutive evaluations.

\subsubsection{\textsc{gpcca}}
For each agent and joint, an exact Gaussian process with an automatic-relevance-determination (ARD) squared-exponential kernel maps the standardized ego state $(\mathbf{q}_a,\dot{\mathbf{q}}_a)\in\mathbb{R}^6$ to that joint's standardized disturbance. Its length scales, signal amplitude and noise level (initialized at $1$, $1$ and $0.2$) maximize the marginal likelihood under Adam (learning rate $0.05$, at most $350$ iterations). Fitting stops once the relative change in the negative log likelihood stays below $10^{-4}$ for three checks five iterations apart, after at least $35$ iterations. The predictive standard deviations $\bm{\sigma}$ give the elementwise tightening $k_\delta\lvert\mathbf{W}\rvert\bm{\sigma}$ ($k_\delta=1.8$).

\subsubsection{\textsc{cheng}}
For each agent, a matrix-variate Gaussian process maps the standardized concatenation of all agents' joint positions and velocities ($\mathbb{R}^{6M}$, ego state first) to the agent's three-joint disturbance, with an ARD squared-exponential kernel over inputs and a full $3\times3$ output covariance $\bm{\Omega}$ (Cholesky parametrized). The kernel amplitude is fixed at $1$, because it and $\bm{\Omega}$ are not jointly identifiable. The length scales, the noise level (initialized at $0.3$) and $\bm{\Omega}$ maximize the matrix-normal marginal likelihood with the same optimizer and stopping rule as \textsc{gpcca}. The predictive covariance $\bm{\Sigma}$ gives the confidence-bound tightening $z_\delta\sqrt{\mathbf{W}\bm{\Sigma}\mathbf{W}^\top}$ with $z_\delta=\sqrt{\chi^2_1(1-\delta)}=1.96$ for $\delta=0.05$, the two-sided $95\%$ quantile, which is conservative for a one-sided row (one-sided risk $2.5\%$ under the Gaussian model).

\begin{table}[h]
\centering
\caption{The two ablation-ladder rows cut from Table~2 in the paper. Columns and units as in Table~2 in the paper, except that the last column counts safe seeds (their infeasible steps are in Table~\ref{tab:ladder_margins}). \emph{Ego} is the single-block correction of (10) in the paper, and \emph{2-scale} is the two-block correction at the unequal adaptation rates used before the choice made in Sec.~6.2 in the paper ($\gamma_{\mathrm{ego}}\ne\gamma_{\mathrm{rel}}$) reported as an ablation against the adopted equal-rate choice.}
\label{tab:ladder_supp}
\scriptsize
\setlength{\tabcolsep}{1.2pt}
\begin{tabular}{llccccc}
\toprule
& Base / wrapper & Mean & Fast & Peak & Recov. & Safe \\
\midrule
\multirow{2}{*}{Apert.}
 & \textsc{gnn} / D$+$A ego     & $0.0665_{\pm0.0001}$ & $0.2841$ & $3.244$ & $0.069_{\pm0.000}$ & $10/10$ \\
 & \textsc{gnn} / D$+$A 2-scale & $0.0664_{\pm0.0001}$ & $0.2812$ & $3.244$ & $0.085_{\pm0.017}$ & $10/10$ \\
\cmidrule(lr){1-7}
\multirow{2}{*}{H-off}
 & \textsc{gnn} / D$+$A ego     & $0.1191_{\pm0.0001}$ & $0.6031$ & $3.155$ & $0.070_{\pm0.000}$ & $10/10$ \\
 & \textsc{gnn} / D$+$A 2-scale & $0.1136_{\pm0.0001}$ & $0.5745$ & $3.155$ & $0.070_{\pm0.000}$ & $10/10$ \\
\bottomrule
\end{tabular}
\end{table}

\subsection{Margins behind Table 2 and Sec.~6.3}
\label{app:margins}

Tables~\ref{tab:dbar_supp} to~\ref{tab:partial_supp} give what the paper reports only in part. Table~\ref{tab:dbar_supp} is the full margin calibration, run on the feedforward configuration of Table~1 in the paper (\textsc{gnn}/--). Every swept $\bar d$ is safe on the calibration run, including $\bar d=0$: with the gated metric, the face extension and the standoff $d^\star$ of Appendix~\ref{app:containment_proofs} supply a geometric buffer that, with exact margins, the tightening would have to supply. That buffer is used: at $\bar d=0$ the gated metric itself falls to $-1.20$ while the exact panel margin stays $+\SI{0.0123}{m}$. Values below $c-1=-0.2$ need the centerline to straddle a face plane with the crossing point read as in-face, and since the exact margin rules out contact they can only arise in the face extension beyond the slab's free edge or through the crossing-point regularization. The choice of $\bar d$ is therefore made on coverage alone. Coverage is counted over rows with a nonzero gradient: $39\%$ of logged rows at $\bar d=1.5$ ($42\%$ at $\bar d=0$) have both $\tanh$ factors saturated and an exactly zero gradient, so every method covers them trivially, and counting them would inflate every entry alike. On that basis $\bar d=0.5$ and $1$ cover $89.0\%$ and $89.9\%$, and $\bar d=1.5$ is the smallest swept value reaching $1-\delta$ ($97.9\%$ for \textsc{gnn}/--, against $96.7\%$ for \textsc{cheng} and $89.6\%$ for \textsc{gpcca}). Table~\ref{tab:dbar_supp} also gives coverage over all rows, on which basis the ordering is the same. On the same nonzero-gradient rows, the ratio of required to applied tightening varies somewhat more than for \textsc{cheng} (CV $0.940$ against $0.809$) and less than for \textsc{gpcca} ($1.189$). The full method's mean residual (Table~2 in the paper) is $5.7\times$ (Aperture Swap) and $3.9\times$ (Hand-off) smaller than that of \textsc{gnn}/-- (Table~1 in the paper), although the runs of Table~2 include the $t_{\mathrm{sw}}$ step, so the same $\bar d$ is far more conservative for it: on the all-rows basis (the nonzero-gradient basis is not logged for these runs) its rows are uncovered on $0.13\%$ (Aperture Swap) and $0.23\%$ (Hand-off) of logged rows, against $1.3\%$ for \textsc{gnn}/--, and $0.14\%$ to $0.30\%$ for the other network rows of Table~\ref{tab:ladder_margins}. Table~\ref{tab:ladder_margins} gives the margins of every ladder row, including four not shown in Table~2 in the paper (\textsc{none}/--, \textsc{none}/D$+$A ego, and the two rows of Table~\ref{tab:ladder_supp}). Every row is safe on every seed, with three caveats. The three rows with an observer and no uncertainty model hold the panel by only $7$ to $\SI{16}{mm}$ and have $91$ to $123$ infeasible steps per run, and safety on those steps is empirical. \textsc{cheng}'s Hand-off agent stalls $\SI{2.49}{rad}$ from its goal. \textsc{gpcca}'s Hand-off runs have $14.5$ infeasible steps per run, and safety on those steps is also empirical. Table~\ref{tab:partial_supp} shows that the price of unilateral protection falls on containment margin as well as on the task. As $\bar a_b$ grows from $0$ to $22$, worst-case clearance rises from $0.300$ to $\SI{0.403}{m}$, and the worst body margin falls from $+0.472$ to $+\SI{0.129}{m}$. The two ends belong to different agents. Resolving the margin per agent on seed $0$ (whose worst-case margins match the table to within $\SI{0.6}{mm}$, the table's worst case coming from other seeds, such as seed $8$ at $\bar a_b=6$), the $+0.472$ at $\bar a_b=0$ is the defector's own, while from $\bar a_b=6$ on the worst margin is that of the one compliant agent whose path the defector cuts: its forearm climbs toward the ceiling, its margin falling from $+0.484$ (at $\bar a_b=0$) through $+0.251$ and $+0.203$ to $+\SI{0.129}{m}$, and at $\bar a_b=22$ it is the agent held $\SI{2.36}{rad}$ short of its goal. The other two compliant agents keep $+0.48$ to $+\SI{0.49}{m}$ throughout, and the defector $+\SI{0.47}{m}$. Both barriers stay non-negative in every run.

\begin{table}[h]
\centering
\caption{Calibration of the robust margin, one Aperture Swap run (plant-noise seed $0$) per setting. Coverage is the fraction of logged barrier rows whose applied tightening covers the realized $\lvert\mathbf{W}(\mathbf{d}-\hat{\mathbf{d}})\rvert$, over rows with $\mathbf{W}\neq\mathbf{0}$ (Cov.) and over all rows (all). CV is the coefficient of variation, across rows with $\mathbf{W}\neq\mathbf{0}$, of the ratio of required to applied tightening (undefined at $\bar d=0$, where nothing is applied). Ratio is mean applied over mean required. Margins in \si{m}. Only $\bar d=1.5$ is then run on all ten seeds (Table~1 in the paper).}
\label{tab:dbar_supp}
\scriptsize
\setlength{\tabcolsep}{1.9pt}
\begin{tabular}{lccccccc}
\toprule
Method & Cov. & all & CV & Ratio & Panel & Clear. & Safe \\
\midrule
 \textsc{gpcca}, $k_\delta=1.8$ & $89.6\%$ & $93.8\%$ & $1.189$ & $4.35$ & $+0.0428$ & $0.4359$ & yes \\
 \textsc{cheng}, $\delta=0.05$ & $96.7\%$ & $98.0\%$ & $0.809$ & $2.12$ & $+0.0238$ & $0.4778$ & yes \\
\midrule
 \textsc{gnn}/--, $\bar d=0$ & $0.0\%$ & $41.9\%$ & --- & $0.00$ & $+0.0123$ & $0.4551$ & yes \\
 \textsc{gnn}/--, $\bar d=0.25$ & $43.0\%$ & $65.1\%$ & $0.988$ & $0.80$ & $+0.0136$ & $0.5043$ & yes \\
 \textsc{gnn}/--, $\bar d=0.5$ & $89.0\%$ & $93.5\%$ & $1.562$ & $1.65$ & $+0.0173$ & $0.4382$ & yes \\
 \textsc{gnn}/--, $\bar d=1$ & $89.9\%$ & $93.8\%$ & $0.962$ & $2.95$ & $+0.0250$ & $0.5035$ & yes \\
 \textsc{gnn}/--, $\bar d=1.5$ & $97.9\%$ & $98.7\%$ & $0.940$ & $4.45$ & $+0.0299$ & $0.5034$ & yes \\
 \textsc{gnn}/--, $\bar d=2$ & $99.3\%$ & $99.6\%$ & $0.925$ & $5.90$ & $+0.0338$ & $0.4995$ & yes \\
\bottomrule
\end{tabular}
\end{table}

\begin{table}[h]
\centering
\caption{Safety margins and task outcome for every row of the estimation ablation (Table~2 in the paper, Table~\ref{tab:ladder_supp}, and the \textsc{none}/-- and \textsc{none}/D$+$A ego rows), with the $t_{\mathrm{sw}}$ step of Table~2 in the paper (so the \textsc{none}/-- row differs from the \textsc{none} row of Table~1 in the paper only by that step), worst case over ten seeds. Margins in \si{m}, goal the worst agent's terminal error in \si{rad}. Inf.\ is the mean number of infeasible QP steps per run, each handled by the fallback described in this appendix.}
\label{tab:ladder_margins}
\scriptsize
\setlength{\tabcolsep}{1.3pt}
\begin{tabular}{llcccccc}
\toprule
& Base / wrapper & Clear. & Body & Panel & Safe & Inf. & Goal \\
\midrule
\multirow{10}{*}{Apert.}
 & \textsc{none} / -- & $0.4367$ & $+0.1495$ & $+0.0558$ & $10/10$ & $10.4$ & $1.169$ \\
 & \textsc{none} / D & $0.4881$ & $+0.1475$ & $+0.0158$ & $10/10$ & $120.7$ & $0.051$ \\
 & \textsc{none} / D$+$A ego & $0.4888$ & $+0.1487$ & $+0.0073$ & $10/10$ & $91.0$ & $0.051$ \\
 & \textsc{none} / D$+$A rel & $0.4887$ & $+0.1484$ & $+0.0151$ & $10/10$ & $123.4$ & $0.051$ \\
 & \textsc{gpcca} / D$+$A & $0.4298$ & $+0.1487$ & $+0.0413$ & $10/10$ & $14.6$ & $0.444$ \\
 & \textsc{cheng} / D$+$A & $0.4821$ & $+0.1491$ & $+0.0257$ & $10/10$ & $9.6$ & $0.052$ \\
 & \textsc{gnn} / D & $0.4713$ & $+0.1493$ & $+0.0298$ & $10/10$ & $5.1$ & $0.052$ \\
 & \textsc{gnn} / D$+$A ego & $0.4703$ & $+0.1493$ & $+0.0290$ & $10/10$ & $7.7$ & $0.052$ \\
 & \textsc{gnn} / D$+$A 2-scale & $0.4701$ & $+0.1493$ & $+0.0290$ & $10/10$ & $5.7$ & $0.052$ \\
 & Proposed & $0.4682$ & $+0.1493$ & $+0.0296$ & $10/10$ & $1.3$ & $0.052$ \\
\cmidrule(lr){1-8}
\multirow{6}{*}{H-off}
 & \textsc{none} / D$+$A rel & $0.2421$ & $+0.4460$ & --- & $10/10$ & $0.0$ & $0.000$ \\
 & \textsc{gpcca} / D$+$A & $0.5919$ & $+0.4015$ & --- & $10/10$ & $14.5$ & $0.000$ \\
 & \textsc{cheng} / D$+$A & $0.4502$ & $+0.0569$ & --- & $10/10$ & $1.0$ & $2.490$ \\
 & \textsc{gnn} / D$+$A ego & $0.3635$ & $+0.4832$ & --- & $10/10$ & $0.0$ & $0.000$ \\
 & \textsc{gnn} / D$+$A 2-scale & $0.3633$ & $+0.4833$ & --- & $10/10$ & $0.0$ & $0.000$ \\
 & Proposed & $0.3668$ & $+0.4833$ & --- & $10/10$ & $0.0$ & $0.000$ \\
\bottomrule
\end{tabular}
\end{table}

\begin{table}[h]
\centering
\caption{Partial participation on the Hand-off, agent $4$ running the nominal law with no estimate and no filter, its neighbors enforcing (24) in the paper with the stated $\bar a_b$. Results use ten seeds and the full method (equal rates, $\gamma_{\mathrm{rel}}=60$), without the $t_{\mathrm{sw}}$ step of Table~2 in the paper, so the error column is not comparable with Table~2 in the paper and Table~\ref{tab:ladder_supp}. Clearance and body margin are the worst case in \si{m}, the body margin taken over all four agents, the defector included (its own is the $+0.472$ of the $\bar a_b=0$ row). Goal is the worst terminal error over all four agents in \si{rad}, the defector included, whose uncompensated offset is the $0.170$ of the Hand-off \textsc{none} row of Table~1 in the paper. Error is the per-joint error of Table~1 mean$_{\pm\text{SE}}$ in \si{N.m}.}
\label{tab:partial_supp}
\scriptsize
\setlength{\tabcolsep}{2.6pt}
\begin{tabular}{lccccc}
\toprule
Configuration & Clear. & Body & Goal & $|\mathbf{d}-\hat{\mathbf{d}}|$ & Safe \\
\midrule
 all compliant & $0.3668$ & $+0.4833$ & $0.000$ & $0.0855_{\pm0.0001}$ & $10/10$ \\
 defector, $\bar a_b=0$ & $0.2999$ & $+0.4721$ & $0.170$ & $0.0834_{\pm0.0001}$ & $10/10$ \\
 defector, $\bar a_b=6$ & $0.3554$ & $+0.2503$ & $0.170$ & $0.1141_{\pm0.0001}$ & $10/10$ \\
 defector, $\bar a_b=12$ & $0.3872$ & $+0.2031$ & $0.170$ & $0.1233_{\pm0.0001}$ & $10/10$ \\
 defector, $\bar a_b=22$ & $0.4028$ & $+0.1286$ & $2.365$ & $0.1127_{\pm0.0001}$ & $10/10$ \\
\bottomrule
\end{tabular}
\end{table}

\section{Timing Instrumentation and the Fleet Scaling Protocol}
\label{app:timing}

This appendix documents how the timings of Sec.~6.4 in the paper were measured and how the Fleet Scaling study was run. Appendices~\ref{app:machine} to~\ref{app:timing_obs} describe the machine and software, what is timed, how the timed runs reproduce Tables~1 and~2 in the paper, and what the timings show (Table~\ref{tab:timing_supp}). Appendices~\ref{app:scaling_setup} to~\ref{app:scaling_reuse} describe the Fleet Scaling setup, its two evaluation protocols, and the reuse of a network without refitting (Table~\ref{tab:scaling_supp}).

\subsection{Machine and Software}
\label{app:machine}

All timings in the paper come from one run, reported in Table~\ref{tab:timing_supp}. It used one vCPU of a two-vCPU KVM virtual machine whose processor reports as an Intel Xeon at $\SI{2.1}{GHz}$ (CPUID family~$6$, model~$207$, stepping~$2$, a fifth-generation Xeon Scalable part; $\SI{2}{MiB}$ L2 per core, $\SI{260}{MiB}$ shared L3), with $\SI{8}{GB}$ of memory under Linux~6.18. The process was pinned to that vCPU, and OpenBLAS, OpenMP and PyTorch were each limited to one thread, which we confirmed at run time. Nothing else ran during the measurement. The software was Python~3.11, NumPy~2.4, SciPy~1.17 (whose SLSQP solves the QP) and PyTorch~2.14. Because the vCPU is shared with other tenants of the host, absolute times are indicative; ratios between methods measured in the same run are more reliable.

\subsection{What Is Timed}
\label{app:what_timed}

The run covers seeds $0$ to $2$ of each configuration under the settings of Table~1 in the paper (observer and correction inactive) and under the Proposed setting of Table~2 in the paper (observer and correction active, with the $t_{\mathrm{sw}}$ step). Every cost is per control step for the whole fleet, computed serially, so an agent running its own stack carries roughly a $1/M$ share. Query is the estimator evaluation, Corr.\ the online correction (feature evaluation and update), and QP the solve of every agent's program. Contain.\ and Sep.\ are the construction of the containment and separation rows: each metric, its finite-difference gradient and the time-derivative term, timed by wrapping the metric functions. Step is the wall time of the whole control step, from the start of the step to the plant update, and so also includes $0.1$ to $\SI{0.6}{ms}$ of simulator bookkeeping (logging the true disturbance) beyond the timed components. We report its mean and 95th percentile; the largest single steps ($29$ to $\SI{114}{ms}$) are scheduling interruptions of the shared vCPU, not properties of the controller.

\subsection{Reproduction of the Tables}
\label{app:timing_repro}

The timed runs are the same experiments as Tables~1 and~2 in the paper. \textsc{cheng} and \textsc{gpcca} reproduce their margins to $10^{-8}\,\mathrm{m}$. Single-threaded PyTorch rounds the network slightly differently from the multi-threaded runs behind the tables, so the network rows move by at most $\SI{2.2}{mm}$ in clearance and $\SI{0.07}{mm}$ in panel margin, and their infeasible-step counts by at most one step per run on average ($0.3$ against $0.2$ for \textsc{gnn}/--, $2.0$ against $1.3$ for Proposed, Aperture Swap). No safety outcome changes.

\subsection{Observations}
\label{app:timing_obs}

Four readings follow from Table~\ref{tab:timing_supp}.
\begin{itemize}
\item \emph{Estimator queries.} The network and \textsc{cheng} cost about the same, within $26\%$, but in opposite orders at the two fleet sizes: $0.65$ to $0.69$ against $\SI{0.55}{ms}$ at $M=2$, and $0.99$ to $1.00$ against $\SI{1.08}{ms}$ at $M=4$. An earlier multi-threaded measurement favored the network, so the ordering also depends on threading. We therefore claim no latency advantage over \textsc{cheng}. \textsc{gpcca} costs $1.5$ to $2.1\times$ the network.
\item \emph{QP.} The program costs about $\SI{0.6}{ms}$ at $M=2$ and $\SI{1.05}{ms}$ at $M=4$, whichever estimator feeds it, with a mean of $18$ to $21$ rows per agent.
\item \emph{Barrier rows.} Building the rows by finite differences dominates the step. The containment rows cost $\SI{4.7}{ms}$ at $M=2$ and $5.8$ to $\SI{8.2}{ms}$ at $M=4$, most of it the twelve metric evaluations that each active row's central-difference gradient and time-derivative term require. The separation rows cost $\SI{0.8}{ms}$ at $M=2$ and $\SI{3.8}{ms}$ at $M=4$, where each agent has three neighbors and up to twelve link pairs. The online correction adds $\SI{0.3}{ms}$ at $M=2$ and $\SI{1.1}{ms}$ at $M=4$.
\item \emph{Whole step.} A control step for the fleet costs $7.3$ to $\SI{7.7}{ms}$ at $M=2$ and $12.5$ to $\SI{15.6}{ms}$ at $M=4$ (95th percentile up to $\SI{9.6}{ms}$ and $\SI{19.6}{ms}$). That is $3.1$ to $\SI{3.9}{ms}$ per agent, $1.0$ to $1.3\times$ the $\SI{3}{ms}$ control period, in Python. Analytic gradients of (17) in the paper and of the separation metric would remove most of the row cost without changing the method or any result.
\end{itemize}

\begin{table}[h]
\centering
\caption{Per-step cost in \si{ms}, whole fleet on one vCPU, mean over seeds $0$ to $2$. Contain./Sep.: construction of the containment and separation rows (metric and finite-difference derivatives). Step: wall time of the whole control step, mean and 95th percentile (p95). Rows: mean QP row count per agent (maximum).}
\label{tab:timing_supp}
\scriptsize
\setlength{\tabcolsep}{1.1pt}
\begin{tabular}{llcccccccc}
\toprule
& Estimator & Query & Corr. & QP & Contain. & Sep. & Step & p95 & Rows \\
\midrule
\multirow{4}{*}{$M\!=\!2$} & \textsc{gnn}/-- & $0.69$ & --- & $0.63$ & $4.68$ & $0.83$ & $7.34$ & $8.8$ & $20$ (27) \\
  & \textsc{cheng} & $0.55$ & --- & $0.62$ & $4.77$ & $0.83$ & $7.25$ & $8.6$ & $21$ (27) \\
  & \textsc{gpcca} & $1.07$ & --- & $0.67$ & $4.75$ & $0.77$ & $7.73$ & $9.6$ & $20$ (27) \\
  & Proposed & $0.65$ & $0.30$ & $0.60$ & $4.66$ & $0.81$ & $7.60$ & $9.1$ & $21$ (27) \\
\cmidrule(lr){1-10}
\multirow{4}{*}{$M\!=\!4$} & \textsc{gnn}/-- & $1.00$ & --- & $1.05$ & $6.97$ & $3.78$ & $13.05$ & $15.7$ & $19$ (22) \\
  & \textsc{cheng} & $1.08$ & --- & $1.10$ & $6.27$ & $3.90$ & $12.53$ & $15.5$ & $19$ (22) \\
  & \textsc{gpcca} & $2.11$ & --- & $1.07$ & $5.83$ & $3.81$ & $12.94$ & $15.8$ & $18$ (22) \\
  & Proposed & $0.99$ & $1.10$ & $1.03$ & $8.24$ & $3.76$ & $15.61$ & $19.6$ & $21$ (22) \\
\bottomrule
\end{tabular}
\end{table}

\subsection{Fleet Scaling Setup}
\label{app:scaling_setup}

Fleet Scaling tests the estimators on the estimation problem alone, in free space, at $M\in\{2,4,6\}$. The bases sit on a line at $\SI{0.85}{m}$ pitch, and each agent tracks a sinusoidal joint reference (amplitudes $0.3$ to $\SI{0.5}{rad}$, frequencies $0.15$ to $\SI{0.30}{Hz}$, random phases and offsets) under the nominal law, with no barrier rows and no estimator in the loop, for $\SI{9}{s}$. The disturbance is (29) in the paper, coupling term included. Each estimator is fit once per $M$ on $n=160$ states subsampled from one training rollout (plant-noise seed $0$, label noise $0.05$). It is then scored on one held-out rollout (seed $11$) by the mean absolute error against the true disturbance. Since no estimator acts in that rollout, every method is scored on the same states.

\subsection{Two Protocols}
\label{app:scaling_protocols}

Under \emph{same-path}, the test rollout uses the training reference and differs only in plant noise. Under \emph{new-path}, reported in Sec.~6.4 in the paper, it uses a different reference plan. The distinction reverses the ordering (Table~\ref{tab:scaling_supp}).
\begin{itemize}
\item \emph{Same-path.} Both Gaussian processes stay nearly flat in $M$, while the network degrades $2.9\times$. Along one interpolation path, growing \textsc{cheng}'s concatenated input to $6M$ costs it little, and \textsc{gpcca}'s ego-state input does not grow with $M$ at all.
\item \emph{New-path.} The ordering inverts. Leaving the training path multiplies the Gaussian processes' errors by $86$ to $122\times$, but the network's by only $49$, $19$ and $14\times$ at $M=2,4,6$. The network's error falls as the fleet grows, while both Gaussian processes stay between $1.79$ and $3.26$. With one fit per cell this is an observed trend, not an estimated rate.
\end{itemize}

\subsection{Reuse without Refitting}
\label{app:scaling_reuse}

We also froze the $M=2$ network and evaluated it at $M=4$ and $6$ on the same test rollouts, changing only the base positions, which describe the scene rather than any weight. Neither Gaussian process can be evaluated this way: \textsc{cheng}'s input grows with $M$, and \textsc{gpcca} keeps one model per agent index. On new-path the frozen network's error degrades from $1.26$ to $2.10$ at $M=4$, still below both refit Gaussian processes, and to $6.98$ at $M=6$, against $1.03$ refit. A likely cause, not tested, is that each agent saw exactly one neighbor in training, while at $M=6$ it receives up to five messages in the sum of (7) in the paper. That sum is defined for any number of neighbors but is not invariant to it. The weight count is independent of $M$, but in our experiments generalizing across fleet sizes still requires refitting.

\begin{table}[h]
\centering
\caption{Fleet Scaling, held-out mean absolute error in \si{N.m}, one fit per cell. Frozen: the $M=2$ network reused without refitting; at $M=4,6$ its same-path plan is not its training plan, since the added agents have new references.}
\label{tab:scaling_supp}
\scriptsize
\setlength{\tabcolsep}{2.4pt}
\begin{tabular}{llccc}
\toprule
Protocol & Estimator & $M=2$ & $M=4$ & $M=6$ \\
\midrule
\multirow{4}{*}{Same-path} & \textsc{gpcca} & $0.021$ & $0.028$ & $0.030$ \\
 & \textsc{cheng} & $0.021$ & $0.025$ & $0.032$ \\
 & Network, refit & $0.026$ & $0.060$ & $0.074$ \\
 & Network, frozen & $0.026$ & $3.278$ & $5.725$ \\
\cmidrule(lr){1-5}
\multirow{4}{*}{New-path} & \textsc{gpcca} & $1.793$ & $3.256$ & $2.704$ \\
 & \textsc{cheng} & $2.576$ & $2.456$ & $2.878$ \\
 & Network, refit & $1.258$ & $1.148$ & $1.031$ \\
 & Network, frozen & $1.258$ & $2.103$ & $6.985$ \\
\bottomrule
\end{tabular}
\end{table}

\section{The Braking Bound}
\label{app:braking}

This appendix supports Remark~4 in the paper, which states that an infeasible step falls back to a damping law that bounds joint velocity but certifies no safety: a velocity bound does not keep any barrier function non-negative. Slack variables under a large quadratic penalty would instead turn Corollary~5.3 in the paper into a bound proportional to the accumulated slack, which enters Lemma~\ref{lem:shortfall} as the shortfall $\chi$; our experiments use none. Appendix~\ref{app:brake_limits} checks the braking torque against the torque limits, and Appendices~\ref{app:brake_compensated} and~\ref{app:brake_implemented} bound the joint velocity under a compensated damping law and under the uncompensated variant the simulations implement (Appendix~\ref{app:infeasibility_impl}).

\subsection{Braking Torque and the Torque Limits}
\label{app:brake_limits}

Both bounds below assume the braking torque is applied unsaturated, as it is in the simulations: the braking torque is not clipped to the torque limits (28) in the paper. Within the joint-speed limit $|\dot q_{a,i}|\le\SI{2}{rad/s}$ it never exceeds $\SI{83.9}{N.m}$ in any configuration, below $\tau_{\max}=\SI{120}{N.m}$, and it can reach $\tau_{\max}$ only above about $\SI{3}{rad/s}$. The speed rows keep every joint within the limit, up to sampling, at each feasible step, so the first braking step of an episode respects (28) in the paper. Within a longer episode the disturbance can raise joint speeds, by the bounds below only while the speed is under their ultimate bound, and the runs do not log joint speeds at infeasible steps, so we cannot confirm that the brake stayed within (28) in the paper there.

\subsection{A Compensated Damping Law}
\label{app:brake_compensated}

Let $\mathbf{u}_{\mathrm{brake},a} = \mathbf{H}_{\mathrm{nom},a}(\mathbf{q}_a,\mathbf{0})-\hat{\mathbf{d}}_a(t)-\mathbf{K}_{\mathrm{brake},a}\dot{\mathbf{q}}_a$. Since $\mathbf{H}_{\mathrm{nom},a}(\mathbf{q}_a,\dot{\mathbf{q}}_a)-\mathbf{H}_{\mathrm{nom},a}(\mathbf{q}_a,\mathbf{0})=\mathbf{C}_a\dot{\mathbf{q}}_a+\mathbf{K}_{v,a}\dot{\mathbf{q}}_a$, substituting into (1) in the paper leaves
\[
\mathbf{M}_a\ddot{\mathbf{q}}_a
= -\mathbf{C}_a\dot{\mathbf{q}}_a
- \big(\mathbf{K}_{\mathrm{brake},a}+\mathbf{K}_{v,a}\big)\dot{\mathbf{q}}_a
+ \big(\mathbf{d}_a-\hat{\mathbf{d}}_a\big) .
\]
With $V \triangleq \tfrac12\dot{\mathbf{q}}_a^\top\mathbf{M}_a\dot{\mathbf{q}}_a$, the term $\dot{\mathbf{q}}_a^\top(\tfrac12\dot{\mathbf{M}}_a-\mathbf{C}_a)\dot{\mathbf{q}}_a$ vanishes because $\dot{\mathbf{M}}_a-2\mathbf{C}_a$ is skew-symmetric, so, with $\lambda_K\triangleq\lambda_{\min}(\mathbf{K}_{\mathrm{brake},a}+\mathbf{K}_{v,a})$ and $\|\mathbf{d}_a-\hat{\mathbf{d}}_a\|_2\le\bar{d}_a$ (Lemma~4.2 in the paper), $\dot V \le -\lambda_K\|\dot{\mathbf{q}}_a\|_2^2 + \bar{d}_a\|\dot{\mathbf{q}}_a\|_2$, negative whenever $\|\dot{\mathbf{q}}_a\|_2 > \bar{d}_a/\lambda_K$. Write $\underline{m}_a$ and $\overline{m}_a$ for the smallest and largest eigenvalues of $\mathbf{M}_a$ over the workspace. On any interval $[t_0,t]$ of braking, $V$ cannot rise above $\max\{V(t_0),\tfrac12\overline{m}_a(\bar d_a/\lambda_K)^2\}$, so
\[
\|\dot{\mathbf{q}}_a(t)\|_2\;\le\;\sqrt{\overline{m}_a/\underline{m}_a}\,
\max\big\{\|\dot{\mathbf{q}}_a(t_0)\|_2,\;\bar{d}_a/\lambda_K\big\},
\]
and if braking persists,
\[
\limsup_{t\to\infty}\|\dot{\mathbf{q}}_a\|_2 \;\le\;
\sqrt{\overline{m}_a/\underline{m}_a}\;\bar{d}_a/\lambda_K .
\]
The conditioning factor depends on the arm's inertia, not on the braking law, and equals $1$ only when $\mathbf{M}_a$ is a multiple of the identity.

\subsection{The Implemented Variant}
\label{app:brake_implemented}

The simulations apply $\mathbf{u}_a=\mathbf{H}_{\mathrm{nom},a}-k_b\dot{\mathbf{q}}_a$ with $k_b=30$ on each infeasible step. This cancels $\mathbf{H}_{\mathrm{nom},a}$, including $\mathbf{C}_a\dot{\mathbf{q}}_a$, and does not subtract $\hat{\mathbf{d}}_a$, leaving $\mathbf{M}_a\ddot{\mathbf{q}}_a=-k_b\dot{\mathbf{q}}_a+\mathbf{d}_a$. The skew-symmetry argument above no longer applies, because $\mathbf{C}_a$ is no longer in the loop to cancel $\tfrac12\dot{\mathbf{M}}_a$, so we use $W\triangleq\tfrac12\|\dot{\mathbf{q}}_a\|_2^2$ instead:
\[
\begin{aligned}
\dot W&=\dot{\mathbf{q}}_a^\top\mathbf{M}_a^{-1}(-k_b\dot{\mathbf{q}}_a+\mathbf{d}_a)\\
&\le -\frac{k_b}{\overline{m}_a}\|\dot{\mathbf{q}}_a\|_2^2+\frac{\|\mathbf{d}_a\|_2\|\dot{\mathbf{q}}_a\|_2}{\underline{m}_a}.
\end{aligned}
\]
With $r_b\triangleq(\overline{m}_a/\underline{m}_a)\sup_t\|\mathbf{d}_a\|_2/k_b$, $\dot W<0$ whenever $\|\dot{\mathbf{q}}_a\|_2>r_b$, so on any interval of braking $\|\dot{\mathbf{q}}_a(t)\|_2\le\max\{\|\dot{\mathbf{q}}_a(t_0)\|_2,\,r_b\}$, and if braking persists,
\[
\limsup_{t\to\infty}\|\dot{\mathbf{q}}_a\|_2 \;\le\; r_b ,
\]
with the full disturbance in place of $\bar d_a$, since nothing is compensated. The interval bound is the relevant one in our runs, because braking acts on short episodes rather than persistently. In the runs of Table~1 in the paper it acts on a mean of $0.2$ steps per run for \textsc{gnn}/-- and of $171.7$ of $3666$ steps per run ($4.7\%$) for \textsc{gpcca} on the Aperture Swap. The other counts are in Tables~1 and~2 in the paper and Table~\ref{tab:ladder_margins}.

\section{Degradation, Equilibrium and Feasibility of the Reciprocal Split}
\label{app:split_guarantees}

This appendix states three properties of the barrier rows and the fixed split that the paper uses informally: how far a barrier can be violated when its condition holds only up to a shortfall, including the mismatch between the two agents' copies of the recovery term and why a containment row can enter its active set within one cycle (Sec.~\ref{app:degradation}), when the decomposed pair is an equilibrium of the game the shared constraint defines (Sec.~\ref{app:equilibrium}), and exactly when decomposing costs feasibility (Sec.~\ref{app:split_feasibility}). Each subsection ends with the corresponding counts from the experiments of Sec.~6 in the paper. Throughout, for one pair $(a,b)$ and link pair $(i,j)$, write
\[
R_a(\mathbf{u}_a)\triangleq
\mathbf{G}_{a,ij}^{\mathrm{inter}}\big(\mathbf{M}_a^{-1}\mathbf{u}_a+\mathbf{a}_{\mathrm{drift},a}\big)
-\Lambda_{a,ij}^{\mathrm{inter}},
\qquad
B\triangleq\mathcal{B}_{ab,ij}^{\mathrm{req}},
\]
so that agent $a$'s row (23) in the paper reads $R_a(\mathbf{u}_a)\ge-\nu_{ab}B$, its mirror $R_b(\mathbf{u}_b)\ge-\nu_{ba}B$, and their sum $R_a+R_b+B\ge0$ is the undecomposed row.

\subsection{Graceful Degradation under a Shortfall}
\label{app:degradation}

\begin{lemma}[Shortfall bound]
\label{lem:shortfall}
Let $h$ be twice differentiable along a trajectory on $[t_0,t]$, let $\gamma_1,\gamma_2>0$, and suppose
\begin{equation}
\ddot h+\gamma_{12}\dot h+\gamma_\Pi h\;\ge\;-\chi(s),\qquad s\in[t_0,t],
\label{eq:shortfall_ineq}
\end{equation}
for a locally integrable $\chi\ge0$. With $g(s)\triangleq(e^{-\gamma_1s}-e^{-\gamma_2s})/(\gamma_2-\gamma_1)$, and $g(s)=s\,e^{-\gamma s}$ when $\gamma_1=\gamma_2=\gamma$,
\begin{equation}
\begin{split}
h(t)\;\ge\;{}&e^{-\gamma_1(t-t_0)}h(t_0)
+g(t-t_0)\big(\dot h(t_0)+\gamma_1h(t_0)\big)\\
&-\int_{t_0}^{t}g(t-s)\,\chi(s)\,ds .
\end{split}
\label{eq:shortfall_bound}
\end{equation}
Consequently, under the initial conditions of Theorem~5.2 in the paper, $h(t)\ge-\sup\chi/\gamma_\Pi$. If moreover $\chi\le\bar\chi$ and $\chi$ is nonzero on a set of total measure at most $T$ within $[t_0,t]$, then $h(t)\ge-\bar\chi\,\min\{T\,\sup_s g(s),\,1/\gamma_\Pi\}$, with $\sup_s g=1/(e\gamma)$ when $\gamma_1=\gamma_2=\gamma$.
\end{lemma}

\begin{proof}
With $\phi_1=\dot h+\gamma_1h$, \eqref{eq:shortfall_ineq} reads $\dot\phi_1+\gamma_2\phi_1\ge-\chi$, so the comparison lemma gives $\phi_1(s)\ge e^{-\gamma_2(s-t_0)}\phi_1(t_0)-\int_{t_0}^{s}e^{-\gamma_2(s-r)}\chi(r)\,dr$. Applying it again to $\dot h+\gamma_1h=\phi_1$ and using $\int_0^{\tau}e^{-\gamma_1(\tau-s)}e^{-\gamma_2s}\,ds=g(\tau)$ gives \eqref{eq:shortfall_bound}. Under the initial conditions of Theorem~5.2 in the paper the first two terms are non-negative, and $\int_0^\infty g=1/(\gamma_1\gamma_2)$ gives the sup bound. The last bound follows from $g\le\sup g$ on the support of $\chi$ and from $\int g\le1/\gamma_\Pi$.
\end{proof}

With the gains of Appendix~\ref{app:parameters}, $\gamma_1=\gamma_2=8$, so $1/\gamma_\Pi=1/64$ and $\sup g=1/(8e)\approx0.046$: a shortfall that lasts a few control steps moves $h$ by a small fraction of its size. Three shortfalls the paper leaves unbounded fit \eqref{eq:shortfall_ineq}.

\begin{corollary}[Uncovered disturbance]
\label{cor:uncovered}
On an active row of either family, the realized $\ddot h+\gamma_{12}\dot h+\gamma_\Pi h$ exceeds the enforced left side minus $|\mathbf{G}\mathbf{M}_a^{-1}(\mathbf{d}_a-\hat{\mathbf{d}}_a)|$, so Lemma~\ref{lem:shortfall} holds with $\chi=\big(|\mathbf{G}\mathbf{M}_a^{-1}(\mathbf{d}_a-\hat{\mathbf{d}}_a)|-\Lambda\big)^+$ for a containment row, and with the sum of the two agents' terms for a separation row. This is exactly the quantity whose sign defines row coverage in Sec.~6.2 in the paper, so Lemma~\ref{lem:shortfall} bounds the penetration that incomplete coverage can cause.
\end{corollary}

On the \textsc{gnn}/-- calibration run at $\bar d=1.5$ the realized $h$ never fell below the bound on any row, with a worst predicted dip $(g*\chi)(t)$ of $0.093$ against a realized gated minimum of $+0.040$. On the $\bar d=0$ run the shortfall drives the gated metric to $-1.20$, while the exact panel margin stays $+\SI{0.0123}{m}$, and the bound tracks it to within the Euler step: the realized metric falls below the bound by at most $7\times10^{-5}$ on the rows that cross zero, and by $6.6\times10^{-3}$ on the first step of two episodes entered with $\dot h+\gamma_1 h\approx-50$.

\begin{corollary}[Mismatched recovery quantities]
\label{cor:mismatch}
Let agents $a$ and $b$ evaluate $B$ with errors $e_a,e_b$, $|e_a|,|e_b|\le\bar\beta$, and otherwise satisfy the hypotheses of Theorem~5.2 in the paper. Then the summed rows give \eqref{eq:shortfall_ineq} with $\chi=|\nu_{ab}e_a+\nu_{ba}e_b|\le\bar\beta$, so $h_{ab,ij}^{\mathrm{inter}}\ge-\bar\beta/\gamma_\Pi$, i.e.\ the witness distance stays at least $\sqrt{r_{ab,ij}^2-\bar\beta/\gamma_\Pi}$. If instead each agent subtracts $\nu_{ab}\bar\beta$ (resp.\ $\nu_{ba}\bar\beta$) from the left side of its row, the shortfall is non-positive and Theorem~5.2 in the paper holds exactly.
\end{corollary}

\begin{proof}
Summing $R_a\ge-\nu_{ab}(B+e_a)$ and $R_b\ge-\nu_{ba}(B+e_b)$, with the dominance step of Theorem~5.2 in the paper, gives $\ddot h+\gamma_{12}\dot h+\gamma_\Pi h\ge-(\nu_{ab}e_a+\nu_{ba}e_b)$, and $\nu_{ab}+\nu_{ba}=1$ makes the right side a convex combination. The extra margins add $(\nu_{ab}+\nu_{ba})\bar\beta=\bar\beta$ to the left of the sum.
\end{proof}

This bounds the residual left open at the start of Appendix~\ref{app:nu_star}. The errors $e_a,e_b$ come from each agent's own velocity measurement entering $\dot h$ and $g_{\mathrm{geom}}$, which are respectively linear and quadratic in the relative velocities, so $\bar\beta$ is of order $\sigma_v$ times the local Lipschitz constant of $B$ on the bounded velocity set.

\begin{corollary}[Sampling]
\label{cor:sampling}
If each row is enforced at sampling instants $t_k$ with the input held on $[t_k,t_k+\Delta t)$, and the realized $\ddot h+\gamma_{12}\dot h+\gamma_\Pi h$ under a held input varies at rate at most $L_{\mathrm{row}}$, then \eqref{eq:shortfall_ineq} holds with $\chi\le L_{\mathrm{row}}\Delta t$, so $h\ge-L_{\mathrm{row}}\Delta t/\gamma_\Pi$.
\end{corollary}

\begin{remark}[Activation]
\label{rem:activation}
Bound \eqref{eq:shortfall_bound} also shows what a row needs when it enters the active set. Its second term is negative when $\dot h(t_0)<-\gamma_1h(t_0)$, and with $\chi=0$ and $\gamma_1=\gamma_2$ the worst case $h(t)=e^{-\gamma(t-t_0)}\big(h(t_0)+(\dot h(t_0)+\gamma h(t_0))(t-t_0)\big)$ then crosses zero. The re-entry step of Corollary~5.3 in the paper therefore needs $\dot h\ge-\gamma_1H$ at every activation, $H$ the row's threshold, a condition on the approach rate at the threshold that the threshold choice of Sec.~5.4 in the paper does not by itself ensure. With $\gamma_1=8$ and the thresholds of Appendix~\ref{app:parameters}, this is $\dot h^{\mathrm{wall}}\ge-\SI{10}{s^{-1}}$ for the dimensionless containment rows ($H_{\mathrm{ON}}=1.25$) and $\dot h^{\mathrm{inter}}\ge-\SI{4}{m^2/s}$ for separation rows ($H_{\mathrm{ON,I}}=\SI{0.5}{m^2}$).
\end{remark}

Over every run of Table~1 in the paper and Table~\ref{tab:ladder_margins}, all $14{,}184$ separation-row activations have $\dot h+\gamma_1 h\ge1.17$, so the activation hypothesis never limits Theorem~5.2 in the paper. Of the $15{,}750$ containment-row activations after $t=0$, $3{,}630$ ($23\%$) have $\dot h+\gamma_1 h<0$, with median $-48$ (every activation at $t=0$ has $\dot{\mathbf{q}}=\mathbf{0}$ and is non-negative). The gated metric sits near $c+2$ when a link does not point at a face and near $c$ when it does. It jumps between the two when a link swings across a face's edge line or crosses the plane of a slab face away from the slab, and on the Aperture Swap \textsc{gnn}/-- runs of Table~1 in the paper its gradient reaches $4\times10^3$ there. A row can therefore enter its active set in one step with a large negative $\dot h$, even with the link $\SI{0.26}{m}$ (median, same runs) from the face. Lemma~\ref{lem:shortfall} then gives no protection: after a median failure ($h=0.94$, $\dot h+\gamma_1h=-48$) it admits a dip to $-1.9$. What protected these runs is that the jumps happen far from contact. The realized metric stays above $+0.040$ on the \textsc{gnn}/-- runs of Table~1 in the paper and $+0.378$ under the full method, and no exact margin was violated. Raising $H_{\mathrm{ON}}$ above $c+2$ would make the hypothesis hold trivially, because no row would activate after $t=0$. On one Aperture Swap seed this costs $100$ infeasible steps and a terminal error of $\SI{0.65}{rad}$, so we keep $H_{\mathrm{ON}}=1.25$.

\subsection{When the Fixed Split is an Equilibrium}
\label{app:equilibrium}

Let $\mathcal{U}_a$ be agent $a$'s private feasible set: its torque bounds, containment rows and joint rows, all in $\mathbf{u}_a$ alone. The \emph{shared-constraint game} gives agent $a$ the problem
\[
\begin{aligned}
&\min_{\mathbf{u}_a\in\mathcal{U}_a}\ \tfrac12\lVert\mathbf{u}_a-\mathbf{u}_{\mathrm{nom},a}\rVert_2^2\\
&\ \text{s.t.}\ \ R_a(\mathbf{u}_a)+R_b(\mathbf{u}_b)+B\ge0\ \text{ for every shared row,}
\end{aligned}
\]
with the neighbors' inputs fixed. A generalized Nash equilibrium (GNE) is a profile in which each input solves this problem given the others. Since the constraints are jointly convex and the costs separable, the variational equilibrium (reference~[9] in the paper) is the minimizer of the summed cost under all constraints, i.e.\ the centralized program of Appendix~\ref{app:nu_star} extended to every private and shared row. Let $(\mathbf{u}_a^{\mathrm{d}})_a$ be the decomposed profile, each $\mathbf{u}_a^{\mathrm{d}}$ solving (25)--(28) in the paper, and write $\varsigma_b\triangleq R_b(\mathbf{u}_b^{\mathrm{d}})+\nu_{ba}B\ge0$ for the slack of $b$'s split row.

\begin{proposition}[Equilibrium characterization]
\label{prop:gne}
Suppose every agent's program satisfies the linear independence constraint qualification at $\mathbf{u}_a^{\mathrm{d}}$, and let $\lambda_a\ge0$ be the multiplier of agent $a$'s split row. Then the following hold. (i) The decomposed profile is a GNE if and only if, on every shared row, $\lambda_a>0\Rightarrow\varsigma_b=0$ and $\lambda_b>0\Rightarrow\varsigma_a=0$. (ii) It is the variational equilibrium if and only if, in addition, $\lambda_a=\lambda_b$ on every shared row. (iii) When (i) fails on a row with $\lambda_a>0$, agent $a$ has a deviation that strictly lowers its cost and keeps every undecomposed row satisfied at that instant.
\end{proposition}

\begin{proof}
Given $\mathbf{u}_b^{\mathrm{d}}$, agent $a$'s game constraint on a shared row is $R_a(\mathbf{u}_a)\ge-B-R_b(\mathbf{u}_b^{\mathrm{d}})=-\nu_{ab}B-\varsigma_b$, its split row relaxed by $\varsigma_b$. Its game problem is therefore its decomposed problem with some rows relaxed. If every relaxed row has $\lambda_a=0$, the decomposed KKT point satisfies the KKT conditions of the relaxed problem with the same multipliers, and convexity makes it optimal, which gives the ``if'' of (i). If some row has $\lambda_a>0$ and $\varsigma_b>0$, that row is slack at $\mathbf{u}_a^{\mathrm{d}}$ in the relaxed problem, so any KKT multiplier for it there is zero. The constraint qualification makes the decomposed multipliers unique, so no such representation of the stationarity condition exists, and $\mathbf{u}_a^{\mathrm{d}}$ is not optimal for the relaxed problem. This is the ``only if'' of (i) and, since the relaxed feasible set is the set of inputs keeping every undecomposed row satisfied, it is (iii). For (ii), a variational equilibrium is a GNE whose shared-constraint multipliers coincide across players (reference~[9] in the paper), and at a GNE of the form (i) the game multiplier of a shared row is $\lambda_a$ for $a$ and $\lambda_b$ for $b$.
\end{proof}

Part (ii) recovers Remark~3 in the paper: with a single active row it holds exactly when $\nu_{ab}=\nu_{ab}^\star$, which holds exactly on no instance Appendix~\ref{app:nu_star} finds, and only approximately for one Hand-off pair, where $\nu^\star_{ab}$ stays in $[0.46,0.63]$. On the Aperture Swap and for the other Hand-off pair it lies outside $[0,1]$. Rosen's normalized equilibria (reference~[25] in the paper) fix the \emph{ratio} $\lambda_a/\lambda_b$ in advance. A fixed $\nu_{ab}$ instead fixes the division of $B$, and the multiplier ratio it induces varies with the state, so the decomposed profile is not in general a normalized equilibrium for any fixed weights. Part (iii) complements Remark~2 in the paper: defection is survivable (Sec.~6.3 in the paper), but whenever the neighbor's share is slack it is also locally profitable, which is why a split fixed offline carries no incentive guarantee.

Over the ten \textsc{gnn}/-- runs of Table~1 in the paper in each configuration, one agent's share binds (positive multiplier) while its neighbor's is slack ($\varsigma>10^{-6}$) on $289$ of $83{,}198$ active shared rows on the Aperture Swap ($0.35\%$, omitting six rows at steps where one agent's program was infeasible, hence the difference from the $83{,}204$ of Appendix~\ref{app:nu_star}) and $5{,}767$ of $117{,}291$ on the Hand-off ($4.9\%$). Most active shared rows are slack on both sides. Among rows where at least one share binds, the fractions are $91\%$ and $82\%$ ($82.5\%$ pooled).

\subsection{When Decomposing Costs Feasibility}
\label{app:split_feasibility}

Suppose each agent of the pair has exactly one shared row, and $\mathcal{U}_a,\mathcal{U}_b$ are nonempty, compact and convex. Define each agent's \emph{authority} on the row, $s_a\triangleq\max_{\mathbf{u}_a\in\mathcal{U}_a}R_a(\mathbf{u}_a)$, a linear program over agent $a$'s own constraints, and $B^+\triangleq\max\{B,0\}$.

\begin{proposition}[Feasibility of the split]
\label{prop:split_feasibility}
Under these conditions the following hold. (i) The centralized row is feasible iff $s_a+s_b+B\ge0$. (ii) The decomposed pair with weight $\nu_{ab}=\nu$, $\nu_{ba}=1-\nu$, is feasible iff $s_a+\nu B\ge0$ and $s_b+(1-\nu)B\ge0$, and some $\nu\in[0,1]$ achieves this iff $s_a+s_b+B\ge0$ and $\min\{s_a,s_b\}+B^+\ge0$. (iii) The fixed split $\nu=\tfrac12$ is feasible iff $\min\{s_a,s_b\}\ge-B/2$. (iv) If $s_a,s_b\ge0$ with $s_a+s_b>0$, the authority-proportional split $\nu=s_a/(s_a+s_b)$ is feasible whenever the centralized row is.
\end{proposition}

\begin{proof}
(i) The summed row is separable, so its largest value over $\mathcal{U}_a\times\mathcal{U}_b$ is $s_a+s_b$. (ii) Each split row is feasible iff its largest value meets its right side. Both conditions are affine in $\nu$, one increasing and one decreasing when $B\ne0$. For $B>0$ the feasible $\nu\in[0,1]$ form $[\max\{0,-s_a/B\},\min\{1,1+s_b/B\}]$, which is nonempty iff $s_a+B\ge0$, $s_b+B\ge0$ and $s_a+s_b+B\ge0$. For $B<0$ they form $[\max\{0,1-s_b/|B|\},\min\{1,s_a/|B|\}]$, which is nonempty iff $s_a\ge0$, $s_b\ge0$ and $s_a+s_b\ge|B|$. When $B=0$, feasibility needs $s_a,s_b\ge0$. (iii) is (ii) at $\nu=\tfrac12$. (iv) For $B\ge0$ both conditions hold since $s_a,s_b\ge0$. For $B<0$, $\nu|B|\le s_a$ and $(1-\nu)|B|\le s_b$ each reduce to $|B|\le s_a+s_b$, which is (i).
\end{proof}

The gap between (i) and (ii) is the price of decomposition that Remark~4 in the paper names: the centralized row is feasible but no split in $[0,1]$ is exactly when $s_a+s_b+B\ge0$ while $\min\{s_a,s_b\}<-B^+$, i.e.\ when one agent's private constraints leave it negative authority, as when a wall row pushes it toward the neighbor. Part (iv) justifies, in this setting, the actuation-proportional split of reference~[34] in the paper. It needs $s_b$, one scalar the neighbor would have to send, so it is not available to the scheme of the paper. With offline lower bounds $\underline s_a,\underline s_b>0$ on the authorities, the offline weight $\underline s_a/(\underline s_a+\underline s_b)$ is feasible whenever $|B|\le\underline s_a+\underline s_b$ and the true authorities dominate their bounds. The characterization is exact only for one shared row per agent. With several, the authorities couple through $\mathcal{U}_a$.

Of the $6{,}109$ infeasible agent-steps in Table~1 in the paper and Table~\ref{tab:ladder_margins}, every one is a genuinely infeasible program, not a solver failure. $2{,}071$ would have been feasible centrally. These are almost all \textsc{gpcca}'s: $1{,}947$ of the $2{,}071$, including $1{,}697$ of its $1{,}717$ infeasible steps on the Aperture Swap of Table~1 in the paper and $79$ of $80$ on the Hand-off. $4{,}034$ are private, containment or joint limits against the torque bounds, including every infeasible step of every network-based row and of the \textsc{none}/D rows. The remaining $4$ are infeasible even for the centralized program.

\end{document}